\documentclass{article} %
\usepackage[T1]{fontenc}
\usepackage{iclr2027_conference,times}

\usepackage{amsmath,amsfonts,bm}

\def\eqref#1{equation~\ref{#1}}

\def\1{\bm{1}}

\DeclareMathAlphabet{\mathsfit}{\encodingdefault}{\sfdefault}{m}{sl}
\SetMathAlphabet{\mathsfit}{bold}{\encodingdefault}{\sfdefault}{bx}{n}

\newcommand{\Brep}{\mathcal{B}}           %
\newcommand{\Bpred}{\hat{\mathcal{B}}}    %
\newcommand{\PC}{\mathcal{P}}             %
\newcommand{\Sample}{\texttt{Sample}}     %
\newcommand{\Investigator}{\textsc{Investigator}}            %
\newcommand{\Generator}{\textsc{Generator}}                  %
\newcommand{\Verifier}{\textsc{Verifier}}                    %
\newcommand{\Exec}{\texttt{Exec}}         %

\usepackage{hyperref}
\usepackage{url}
\usepackage{graphicx}
\usepackage{placeins}
\usepackage{float}
\usepackage[ruled,vlined]{algorithm2e}  
\usepackage{footmisc}
\usepackage{booktabs, colortbl, xcolor}
\usepackage{tabularx, array}
\usepackage{adjustbox}

\usepackage{pgfplots}
\pgfplotsset{compat=1.18}
\usepgfplotslibrary{groupplots}
\usetikzlibrary{calc}

\usepackage{fvextra} 
\usepackage{xcolor}
\usepackage{booktabs}
\usepackage{graphicx}
\usepackage{fontawesome5}
\usepackage{listings}
\usepackage{upquote}
\usepackage{tcolorbox}
\tcbuselibrary{breakable, skins}

\definecolor{clrBlueBg}{HTML}{eaf3fa} %
\definecolor{clrBlueFr}{HTML}{4d83b3}  %
\providecolor{clrGreenBg}{HTML}{edf7ef} %
\providecolor{clrGreenFr}{HTML}{509562} %
\definecolor{clrOrangeBg}{HTML}{fbf1e9} %
\definecolor{clrOrangeFr}{HTML}{df7920} %

\title{CADre: Agentic CAD Reverse Engineering via Programmatic Geometry Inspection}

\author{%
Chung-Shien Brian Wang$^{1,2*}$, Ruyu Wang$^{2}$, Jonas K\"alble$^{2}$, Dan Zhang$^{2}$, Jiayi Wang$^{2}$ \\
\normalfont $^{1}$RWTH Aachen University \quad $^{2}$Bosch Center for Artificial Intelligence (BCAI)
}

\iclrfinalcopy %
\begin{document}

\maketitle
\lhead{} %
\renewcommand{\headrulewidth}{0pt} %
{\renewcommand\thefootnote{\fnsymbol{footnote}}\footnotetext[1]{Work done during an internship at Bosch Center for Artificial Intelligence.}}

\begin{abstract}
Reverse engineering 3D Computer-Aided Design (CAD) shapes is a fundamental challenge in modern engineering workflows, which aims to recover editable construction sequences from static geometry. 
Large language models are a natural fit for this task because they can synthesize procedural CAD programs, which can be represented as Python code. 
However, they cannot natively support 3D CAD as a modality, since there are no pretraining data comparable in scale and diversity to image and text data. 
Prior work bridges this modality gap by training 3D encoders to align geometry with the language model. Yet the alignment is itself a difficult task due to data scarcity, and these approaches tie the encoder to a fine-tuned model, precluding the use of frozen frontier LLMs. 
We observe that CAD geometry need not be learned as a new modality. An LLM can write programs to read or estimate its structures and dimensions, and render it to grasp the overall shape, so the input arrives entirely as text and images. 
Building on this observation, we propose \textbf{CADre}, a multi-agent framework for CAD reverse engineering that equips frontier LLMs with a Python environment and a renderer, allowing them to look at and query CAD shapes directly without training a 3D encoder. 
In our system, a cadre of specialized agents investigate the target geometry, generate CAD programs, and verify the resulting reconstructions collaboratively.
Experiments on three CAD datasets show that our system substantially outperforms prior state-of-the-art methods by up to 39 IoU points on the hardest shapes.
\end{abstract}

\section{Introduction}

Computer-Aided Design (CAD) is the central component in engineering and manufacturing, allowing engineers to create precise 3D models for production. However, editing a CAD model usually requires modifying the construction sequence that produced the shape, rather than directly editing the shape itself at the geometric level. This is analogous to software engineers editing source code rather than a compiled binary. In practice, this construction history is often lost when models are exchanged as STEP files, which preserve geometry in a form of Boundary Representations (B-rep)~\citep{weiler1986brep}, but discard the original modeling operations. CAD reverse engineering addresses this gap by recovering editable code from static geometry.

Traditionally, CAD reverse engineering is a time-consuming process that requires engineers to iteratively inspect the shape, modify the code, and verify the result. This has motivated recent work on using LLMs for CAD reverse engineering since the problem can be cast as code generation. However, standard models do not natively accept 3D CAD geometry as input. 
Previous work addresses this limitation by training a 3D encoder to map the geometry to a representation that an LLM can use to predict the construction sequence.
This use of trained encoders is common in point-cloud-to-CAD reconstruction~\citep{rukhovich2025cadrecode,kolodiazhnyi2025cadrille,liu2025partcad,ding2026react,nehme2026stepcad}.
For B-reps, many existing methods similarly train B-rep encoders to recover construction sequences~\citep{liang2025cadcl,kim2026brepcoderunifiedmultimodallarge} or use depth renders and point clouds derived B-rep to generate and refine CAD programs~\citep{kabisov2026cadreasoneriterativeprogramediting}.
More broadly, B-rep encoders are also used for tasks such as question answering and part classification~\citep{deng2026brepllm,hao2026ppbrep}, even though computer programs can read many geometric properties directly from the B-rep.

For LLM-based reconstruction methods, aligning geometric features with the language model is itself a hard problem.
Even with billions of image-text pairs, vision-language models still fail at perceiving simple geometric details and hallucinate content absent from the input~\citep{tong2024eyes,rahmanzadehgervi2024blind,li2023pope}.
For 3D CAD, where paired data are orders of magnitude scarcer~\citep{xu2024pointllm}, the challenge is only harsher. Moreover, an aligned encoder is tied to the model with which it was tuned, precluding the use of frozen frontier LLMs.

In this work, we ask: 
\begin{center}
\textbf{Can frontier LLMs directly understand CAD geometry without a 3D encoder?}
\end{center}

Our key observation is that CAD geometry does not need to be learned as a new modality since it is already a structured, queryable object. For instance, a B-rep file stores analytic geometry, so we can directly read structural quantities such as the number of faces or the radius of a cylindrical face by writing programs. Even when we are given a point cloud, a plain N-by-3 array, we can use computer programs to estimate its structure (see Figure~\ref{fig:investigator}). Rendering can also complement these queries with a global view to reveal the overall form and semantics of the shape. All of this information can be consumed by the LLM as text and images. No new modality is needed.

We therefore replace the 3D encoder with a Python environment and a renderer, reformulating 3D perception as an active querying process rather than a learned encoding. Concretely, we build an agentic system with three roles. An \textit{investigator} agent inspects the target shape over multiple turns and summarizes its findings into a structured text description and a plan for reconstruction. A \textit{generator} agent takes this description and writes programs in CadQuery~\citep{cadquery_contributors_2026}, a Python library for procedural CAD modeling, to reconstruct the shape. A \textit{verifier} agent then checks the reconstructed shape against the target through the same tools and returns feedback that guides the next revision. Together, the three agents automate the inspect, modify, and verify loop that human engineers traditionally perform by hand. Since nothing in our pipeline is fine-tuned, we can use frozen frontier LLMs directly. Meanwhile, the multi-turn refinement loop steadily improves reconstruction quality, as shown in our experiments.

Our system substantially outperforms prior methods on all three datasets (DeepCAD, Fusion 360 and ABC) on 3D IoU and Chamfer Distance. Unlike previous approaches that require task-specific fine-tuning and custom model architecture, our framework leverages an off-the-shelf frontier LLM and works out of the box. Moreover, since the method inherits the reasoning and code-generation capabilities of whatever base model it uses, its performance improves automatically as frontier models advance. Notably, the same agentic loop remains effective even when the input is given as a point cloud rather than B-rep, where exact geometry can no longer be queried directly and must be estimated from sampled points.

In summary, our contributions are as follows:
\begin{itemize}
\item We bypass the modality alignment problem in CAD reverse engineering by treating CAD geometry as a queryable object rather than a new modality, allowing an LLM to inspect it directly through program execution and rendering.
\item Building on this idea, we propose CADre, a multi-agent framework for CAD reverse engineering in which a cadre of specialized agents investigate the target geometry, generate CAD programs, and verify the resulting reconstructions. Because it is training-free, our method runs on frozen frontier LLMs without any fine-tuning or custom 3D architecture.
\item We conducted extensive experiments on three standard CAD benchmarks under both B-rep and point-cloud inputs, showing that our approach substantially outperforms prior fine-tuned methods. 
\end{itemize}

\begin{figure}[t]
    \centering
    \includegraphics[width=0.95\linewidth]{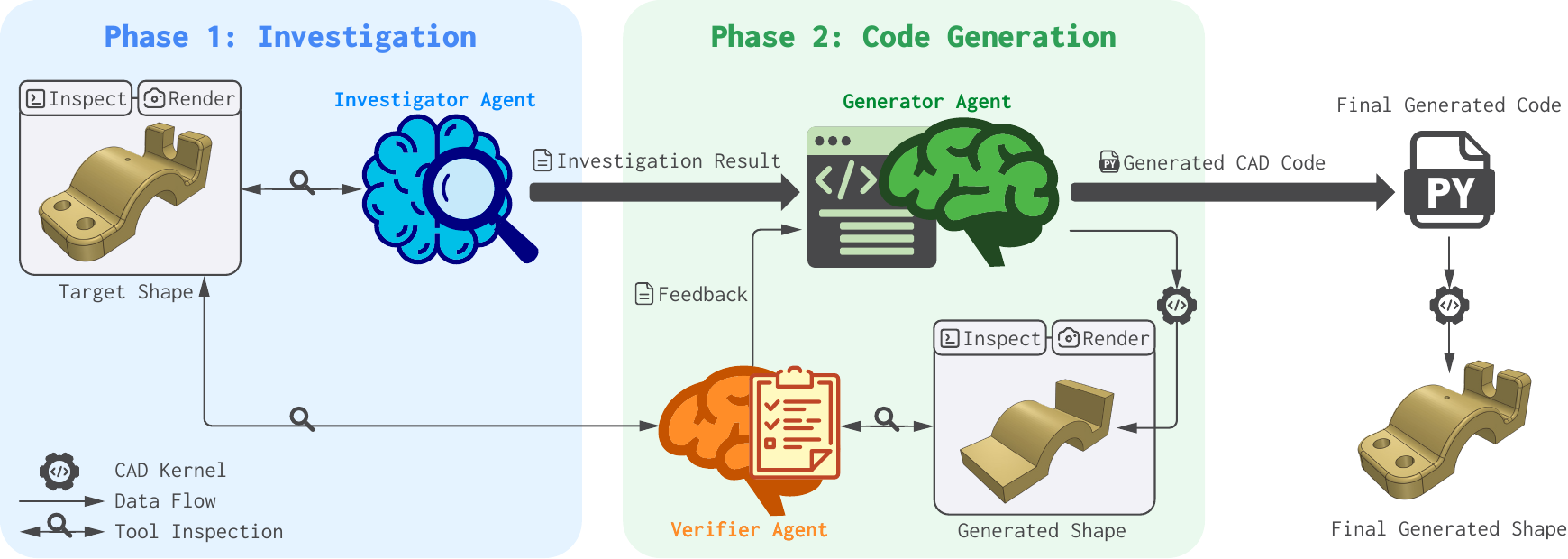}
    \caption{Overview of our agentic CAD reverse engineering system. In the first phase, the investigator inspects the target geometry over multiple turns through Python queries and rendering, then summarizes its findings as a structured description and reconstruction plan. In the second phase, the generator synthesizes CAD code over multiple refinement turns using this description and text feedback and comparison renders from the verifier, which inspects the target and predicted shapes to identify discrepancies.}
    \label{fig:system-diagram}
\end{figure}

\section{Related Work}

\paragraph{CAD Reverse Engineering.}
CAD reverse engineering recovers a parametric construction sequence from a 3D shape. Early methods represent models as Constructive Solid Geometry (CSG) trees composed of Boolean operations over geometric primitives~\citep{sharma2018csgnet, du2018inversecsg, kania2020ucsgnetunsuperviseddiscovering, yu2024d}. While CSG enables reconstruction, it diverges from how engineers actually build CAD models in practice. More recent approaches adopt the sketch-extrude representation, which better aligns with modern CAD workflows. \citet{Wu_2021_ICCV} introduced a transformer-based autoregressive model for generating sketch-extrude sequences from point clouds and released a large-scale dataset of 180k CAD models. Subsequent works explored various architectural improvements for sketch-extrude prediction from point clouds or voxels~\citep{Lambourne_2022, uy2022point2cylreverseengineering3d, ren2022extrudenetunsupervisedinversesketchandextrude, li2023secadnetselfsupervisedcadreconstruction, ma2024caddiffuser, khan2024cadsignetcadlanguageinference, dupont2024transcadhierarchicaltransformercad}. Recent point-cloud-to-CAD methods use learned encoders to extract geometric features for construction sequence prediction~\citep{liu2025partcad,ding2026react,nehme2026stepcad}. A separate line of work uses learned encoders to recover construction sequences directly from B-rep inputs~\citep{10.1093/jcde/qwae005,liang2025cadcl,kim2026brepcoderunifiedmultimodallarge}.

\paragraph{LLM-Based CAD Reverse Engineering.}
A recent line of work applies LLMs to CAD reverse engineering by representing sketch-extrude sequences as executable Python code rather than custom token formats. \citet{rukhovich2025cadrecode} fine-tunes a lightweight LLM (Qwen2-1.5B) with a point cloud projector to generate CadQuery~\citep{cadquery_contributors_2026} code from point clouds. \citet{kolodiazhnyi2025cadrille} extends this setting to point clouds, images, and text within a single model, and applies reinforcement learning fine-tuning with geometric feedback to improve reconstruction quality. \citet{kabisov2026cadreasoneriterativeprogramediting} fine-tunes a VLM via a curriculum of on-policy rollouts to iteratively rewrite CadQuery code conditioned on multi-view depth renderings. These methods constitute the most direct baselines for our task.
A broader body of work generates CAD code from images~\citep{chen2025cadcraftergeneratingcomputeraideddesign, you2025img2cadreverseengineering3d, elistratov2026cadevolvecreatingrealisticcad} or text descriptions~\citep{khan2024text2cadgeneratingsequentialcad, wang2025texttocadgenerationinfusingvisual, guan2025cadcodertexttocadgenerationchainofthought, xie2025texttocadquerynewparadigmcad, govindarajan2026cadmiumfinetuningcodelanguage}, or unifies multiple input modalities within a single model~\citep{xu2025cadmllmunifyingmultimodalityconditionedcad, Wang_2025, li2025cadllamaleveraginglargelanguage}. However, these address prompt-conditioned generation rather than recovering the construction sequence of a given 3D geometry, and are therefore not directly comparable to our setting. Although the reverse engineering methods above successfully leverage pre-trained LLMs and code-based representations, they all require end-to-end fine-tuning, which prevents the use of frozen frontier LLMs whose weights cannot be modified. 

\paragraph{Agentic CAD Systems.}
Recent works have begun exploring LLM agents for CAD tasks. \citet{alrashedy2024cadcodeverify} iteratively verifies and refines VLM-generated CAD code by rendering the generated object and prompting the VLM with visual validation questions, \citet{Panta2025MEDA} employs a multi-agent system with specialized roles for text-to-CAD generation, and \citet{li2026seekcadselfrefinedgenerativemodeling} uses DeepSeek-R1 with visual and chain-of-thought feedback for self-refined CAD generation. In all three systems, the target shape is specified only through text, with no channel for ingesting a target 3D shape, so these frameworks do not extend to reverse engineering where the ground-truth geometry itself must be perceived and matched. 
CAD-Assistant~\citep{Mallis2024CADAssistantTV} is a conceptual precedent for using frozen LLMs with programmatic access to CAD geometry. 
However, CAD-Assistant primarily focuses on CAD question answering, sketch autoconstraining and sketch parameterization. 
Its reverse-engineering demonstration relies on a user-specified modeling procedure, including the slicing plane, extrusion operation, and extrusion length. 
ViperGPT~\citep{suris2023vipergptvisualinferencepython} is another conceptual precedent. It answers visual questions by generating Python programs and call pretrained vision models such as MiDaS~\citep{ranftl2020midas} for depth estimation and GLIP~\citep{li2022glip} for object detection.

Our work builds on the codebase of \citet{yin2026visionasinversegraphicsagentinterleavedmultimodal}, a dual-agent framework that reconstructs input images as editable Blender~\citep{blender} scene programs through an iterative code-render-inspect loop, and we adopt their sliding-window memory scheme for our own agents. However, their agent is conditioned on images and perceives geometry purely through renderings of its own generated scene. 
We adapt this loop to autonomous CAD reverse engineering by adding a dedicated investigation stage that investigates the input shape and infers a sequence of modeling operations without a user-specified procedure. 
We also equip both the investigator and verifier with Python execution so that they can formulate and run custom queries directly on B-rep geometry or point clouds without a learned 3D encoder.

\section{Method}
\subsection{Problem Formulation}
CAD reverse engineering may start from different forms of 3D data. In some engineering workflows, the exact B-rep is available from a STEP file, while in others only scanned points or sampled geometry are accessible. We therefore consider two input settings. We denote the target CAD geometry by $\Brep$. The available input $\mathcal{X}$ for our system is either the B-rep itself, $\mathcal{X}=\Brep$, or a point cloud sampled from the surface of the shape, $\mathcal{X}=\PC=\Sample(\Brep) \in \mathbb{R}^{N \times 3}$. The goal is to recover Python code $c$ such that
\begin{equation}
    \Bpred = \Exec(c) \approx \Brep,
\end{equation}
where $\Exec$ denotes the CadQuery kernel that compiles $c$ into a predicted shape $\Bpred$.

\subsection{System Overview}
As shown in Figure~\ref{fig:system-diagram}, our system adapts the generate--verify agent loop of \citet{yin2026visionasinversegraphicsagentinterleavedmultimodal} to CAD reverse engineering with a dedicated investigation stage and a CAD-specific tool environment (Section~\ref{sec:tools}). The investigator first analyzes the target B-rep $\Brep$ by writing and executing Python code against the CadQuery API to measure exact geometric properties (e.g., radii and axial extents of cylindrical faces, as in Figure~\ref{fig:investigator}), and by rendering the shape from chosen viewpoints. It then summarizes its findings into a structured text description
\begin{equation}
    d = \Investigator(\Brep),
    \label{eq:investigator}
\end{equation}
which persists through the rest of the run. The generator and verifier then alternate for up to $T$ rounds: at each round $t = 1, \dots, T$,
\begin{equation}
\begin{aligned}
    c^{(t)} &= \Generator(d, c^{(<t)}, f^{(<t)}), \\
    \Bpred^{(t)} &= \Exec(c^{(t)}), \\
    f^{(t)} &= \Verifier(\Brep, \Bpred^{(t)}, c^{(t)}),
\end{aligned}
\label{eq:loop}
\end{equation}
where $c^{(t)}$ is CadQuery code, $\Bpred^{(t)}$ is the resulting predicted shape, and $f^{(t)}$ is verifier feedback, including text and comparison renders. We write $c^{(<t)} = \{c^{(s)}\}_{s<t}$ and $f^{(<t)} = \{f^{(s)}\}_{s<t}$ for the history of prior codes and feedback, with $c^{(<1)} = f^{(<1)} = \emptyset$. The loop terminates when the verifier thinks $\Bpred^{(t)} \approx \Brep$ or when the budget $T$ is exhausted. To bound context length, we follow the sliding-window memory scheme of \citet{yin2026visionasinversegraphicsagentinterleavedmultimodal} where the generator is conditioned on the most recent $K$ messages of its history, and the verifier is reset between rounds and conditioned only on the inputs shown in Eq.~\ref{eq:loop}.

\subsection{Agent Roles}

\tcbset{
  invbox/.style={
    breakable=false,
    fonttitle=\bfseries\scriptsize\sffamily,
    boxrule=0.6pt,
    arc=2pt,
    left=3pt, right=3pt, top=1pt, bottom=1pt, boxsep=2pt,
    before skip=1pt, after skip=1pt,
  },
  breptoolbox/.style={invbox, colback=clrBlueBg, colframe=clrBlueFr},
  brepoutbox/.style={invbox, colback=clrBlueBg, colframe=clrBlueFr,
    title={\faTerminal~Output}},
  pctoolbox/.style={invbox, colback=clrGreenBg, colframe=clrGreenFr},
  pcoutbox/.style={invbox, colback=clrGreenBg, colframe=clrGreenFr,
    title={\faTerminal~Output}},
  invplanbox/.style={invbox, colback=clrOrangeBg, colframe=clrOrangeFr},
}

\begin{figure}[t]
\centering

\begin{minipage}[t]{0.485\linewidth}
  \centering
  {\footnotesize\sffamily\bfseries\color{clrBlueFr} B-rep Input}

  \vspace{2pt}

  \begin{tikzpicture}[baseline=(img.base)]
    \node[inner sep=0] (img) {%
      \includegraphics[width=0.80\linewidth]{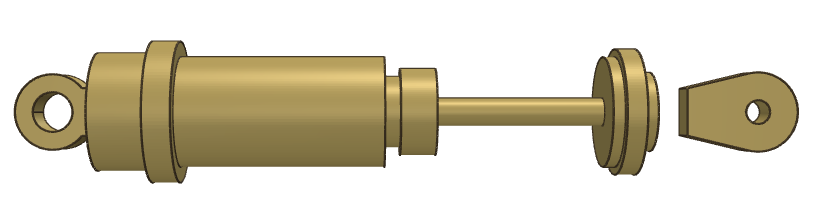}%
    };
    \useasboundingbox (img.south west) rectangle (img.north east);
    \begin{scope}[
      shift={($(img.south west) + (0.00cm, 0.05cm)$)},
      line width=0.8pt,
      gray,
    ]
      \draw[->] (-0.5,0) -- (0,0) node[right, font=\scriptsize] {$X$};
      \draw[->] (-0.5,0) -- (-0.5,0.5) node[above, font=\scriptsize] {$Z$};
    \end{scope}
  \end{tikzpicture}

  \par\vspace{4pt}

  \begin{tcolorbox}[breptoolbox, title={Extract Cylinder Parameters}]
  \begin{lstlisting}[language=Python]
for f in shape.Faces():
  if f.geomType() != 'CYLINDER': continue
  adp = f._geomAdaptor()
  r   = adp.Cylinder().Radius()
  bb  = f.BoundingBox()
...
  \end{lstlisting}
  \end{tcolorbox}

  \vspace{4pt}

  \begin{tcolorbox}[brepoutbox]
  \begin{lstlisting}
R=7.50  x=[ 5.25, 12.25] 
R=9.00  x=[12.25, 15.75] 
R=7.00  x=[15.75, 41.75] 
R=1.75  x=[48.25, 69.65] 
  \end{lstlisting}
  \end{tcolorbox}

  \vspace{4pt}

\end{minipage}%
\hfill%
\begin{minipage}[t]{0.485\linewidth}
  \centering
  {\footnotesize\sffamily\bfseries\color{clrGreenFr} Point Cloud Input}

  \vspace{2pt}

  \includegraphics[width=0.80\linewidth]{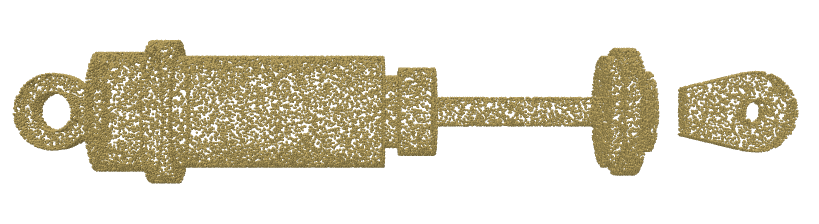}

  \par\vspace{4pt}

  \begin{tcolorbox}[pctoolbox, title={Estimate Cylinder Parameters}]
  \begin{lstlisting}[language=Python]
r  = np.sqrt(pts[:,1]**2 + pts[:,2]**2)
xs = np.linspace(5, 76, 200)
for xv in xs:
  m = np.abs(pts[:, 0] - xv) < 0.2
  seg_r.append(np.max(r[m]))  
...
  \end{lstlisting}
  \end{tcolorbox}

  \vspace{4pt}

  \begin{tcolorbox}[pcoutbox]
  \begin{lstlisting}
X[ 5.25, 12.25]: max_R = 7.5
X[12.25, 15.75]: max_R = 9.0
X[15.75, 41.75]: max_R = 7.0
X[48.25, 69.65]: max_R = 1.75 
  \end{lstlisting}
  \end{tcolorbox}

\end{minipage}

\vspace{1pt}

\begin{tcolorbox}[invplanbox, title={Shape Description \& Reconstruction Plan}]
{\scriptsize\sffamily
\textit{Two-body linear actuator along $X$: a main body (eyelet,
stepped housing, piston rod) and a separate clevis tab 4.35 units right.}\par\smallskip
\textbf{1.} Eyelet at $X\!=\!0$: extrude $Y$ (t\,=\,5),
$R_\text{out}\!=\!4.75$, $R_\text{bore}\!=\!2.5$, flats at $Z\!=\!\pm3$.\par\smallskip
\textbf{2.} Stepped shaft, revolve along $X$:\par
\hspace*{1em}$5.25\text{--}12.25$:\;$R\!=\!7.5$\enskip
$12.25\text{--}15.75$:\;$R\!=\!9.0$ (collar)\enskip
$15.75\text{--}41.75$:\;$R\!=\!7.0$ (barrel)\par
\hspace*{1em}$41.75\text{--}48.25$:\;$R\!=\!4.5/5.5$ (neck)\enskip
$48.25\text{--}69.65$:\;$R\!=\!1.75$ (rod)\enskip
$69.65\text{--}75.65$:\;$R\!=\!7/8/5$ (caps)\par\smallskip
\textbf{3.} Clevis tab: extrude $Y$ (t\,=\,4),
flat front at $X\!=\!80$, arc $R\!=\!5$, bore $R\!=\!1.5$, tangent walls.\par\smallskip
\textbf{4.} Boolean union per body; no fillets.
}
\end{tcolorbox}

\caption{%
  The investigator agent inspects 3D geometry through tool use rather than a learned encoder. With \textbf{B-rep} input, it extracts exact cylinder parameters from analytic faces; with \textbf{point cloud} input, it estimates the same parameters by sweeping along the axis and measuring the radial profile. These measurements are converted into a structured shape description and reconstruction plan for the generator.
}
\label{fig:investigator}
\end{figure}

\paragraph{Investigator.}
The investigator implements $\Investigator$ in Eq.~\ref{eq:investigator}, performing the initial 3D encoding that converts the target shape into a text description usable by any frontier LLM. Operationally, it is a multi-turn agent that executes custom Python inspection code to probe specific details, renders the input shape from arbitrary viewpoints, and queries its geometric statistics. It then organizes its findings into $d$, which has two parts: an \emph{overall description} covering appearance, geometric details, and notable features (e.g., holes, fillets, chamfers), and a \emph{detailed reconstruction plan} to guide later reconstruction steps. Figure~\ref{fig:investigator} illustrates this process on a representative example, contrasting how the agent adapts its inspection strategy to the input modality: directly querying face geometry for B-rep, and recovering the same quantities statistically from point clouds.

\paragraph{Generator.}
The generator initially receives the investigator's text description and reconstruction plan. It submits CadQuery code for execution and evaluation and receives the verifier's text feedback and comparison renders during refinement. If $\Exec(c^{(t)})$ raises a runtime error, the traceback is appended to the context and the generator is re-invoked within the same round to fix the failure before proceeding to verification.

\paragraph{Verifier.}
The verifier implements $\Verifier$ in Eq.~\ref{eq:loop} as a multi-turn agent: it inspects $\Brep$ and $\Bpred^{(t)}$ using the same tool suite as the investigator, now applied to both shapes, and is also shown the current code $c^{(t)}$ so it can reason about which lines to modify. It runs custom comparison code, renders $\Brep$ and $\Bpred^{(t)}$ side by side from matching viewpoints, and queries the statistics of both to detect numerical discrepancies (e.g., mismatched face counts or volume differences). The resulting feedback $f^{(t)}$ identifies specific geometric discrepancies and suggests how the code should be modified.

\subsection{Tool Environment}
\label{sec:tools}
The investigator and verifier share a set of read-only inspection tools. Only these two agents can call the renderer and select viewpoints. The generator submits code for execution and evaluation.

\paragraph{Code execution.}
Both the investigator and verifier can execute arbitrary Python code against the shape via the CadQuery API. Code execution lets agents formulate targeted geometric queries based on the current target shape, beyond the bulk summaries provided by the global statistics tool.

\paragraph{Renderer.}
For visual inspection, the rendering tool uses an object-centric orbit camera parameterized by polar angle $\theta$, azimuth $\phi$, and radius multiplier $r$, which auto-scales to the object's size when $r=1$. This spherical parameterization gives the agent an intuitive way to request canonical or arbitrary viewpoints using three parameters instead of the six needed for Cartesian camera placement~\citep{yin2026visionasinversegraphicsagentinterleavedmultimodal}. The investigator renders only $\Brep$, while the verifier renders $\Brep$ and $\Bpred$ side by side from matched viewpoints.

\paragraph{Global statistics.}
For quick bulk summaries, the statistics tool returns a structured overview of a shape's geometry: bounding box extents and dimensions, volume, surface area, center of mass, and number of solids. When the input is a point cloud $\PC$, it reports the point count, centroid, and bounding box instead. The verifier can query both $\Brep$ and $\Bpred$ in a single call, making it easy to spot bulk discrepancies such as a volume mismatch or a shifted bounding box. It can also compute the IoU between the two shapes to track reconstruction progress numerically. 

\section{Experiments}
\subsection{Experimental Setup}

\paragraph{Models.} 
Our method utilizes off-the-shelf LLMs without fine-tuning. We evaluate two configurations: the open-source Qwen3.6-27B~\citep{qwen3.6-27b} and the proprietary Gemini-3.1-Pro~\citep{gemini31pro}, referred to as \textit{Ours-Qwen} and \textit{Ours-Gemini} respectively.

\paragraph{Datasets.} 
We evaluate on the test splits of DeepCAD~\citep{Wu_2021_ICCV} and Fusion 360~\citep{willis2021fusion360gallerydataset}, as well as the ABC dataset~\citep{Koch_2019_CVPR}. DeepCAD and Fusion 360 are dominated by geometrically simple shapes, such as plain boxes. Consequently, averaging metrics over the full test set can obscure performance differences on harder shapes. Following \citet{sun2026brep2shapeboundaryshaperepresentation}, we use B-rep face count as a complexity proxy and partition shapes into \textsc{Easy} with fewer than 10 faces, \textsc{Medium} with 10--30 faces, and \textsc{Hard} with 30--60 faces. We randomly sample 50 shapes per group and report metrics separately. We cap the \textsc{Hard} group at 60 faces because shapes beyond this threshold are vanishingly rare in the standard benchmarks (e.g., only 9 of 8{,}009 DeepCAD test shapes exceed it). Appendix~\ref{app:face-dist} shows the corresponding face-count distributions.

\paragraph{Metrics.} 
We report two complementary metrics. Volumetric Intersection over Union (IoU) measures the intersection over union of the predicted and target B-rep, computed directly on the B-rep geometry via Boolean intersection and union in CadQuery. Chamfer Distance (CD)~\citep{fan2016pointsetgenerationnetwork} measures the symmetric mean nearest-neighbor distance between point clouds sampled from the surfaces of the shapes (8,192 points each). Before evaluation, both shapes are centered at the origin and scaled so that the longest bounding-box side equals a fixed reference length, ensuring scale- and translation-invariant comparison. 
To account for invalid predictions, we set their IoU to 0 and compute the average over all samples. For Chamfer distance, we exclude invalid samples and compute the median over the remaining valid samples. The valid output rates for each split and method can be found in Table~\ref{tab:valid-output-rates}.

\paragraph{Baselines.} 
We compare against three state-of-the-art CAD reverse engineering methods that take point clouds as input and output CadQuery code. \textit{CAD-Recode}~\citep{rukhovich2025cadrecode} fine-tunes a 1.5B-parameter language model with a custom point cloud encoder to generate CadQuery programs in a single inference pass. \textit{Cadrille}~\citep{kolodiazhnyi2025cadrille} extends this approach to fine-tune a 2B-parameter model with multi-modal conditioning and online reinforcement learning. While these two methods perform reconstruction via a single inference pass, \textit{CAD-Reasoner}~\citep{kabisov2026cadreasoneriterativeprogramediting} fine-tunes a VLM to iteratively rewrite CadQuery code over multiple refinement steps, conditioned on multi-view depth renderings and point cloud input. All three methods require task-specific training, whereas our approach uses off-the-shelf LLMs without fine-tuning.

\paragraph{Implementation Details.}
We reproduced all baseline results using a unified evaluation pipeline. 
For CAD-Recode, we follow the official code demo and generate one candidate per shape with point cloud input as it is the only supported modality. 
For Cadrille, we use point-cloud mode as well, with the official greedy decoding setting. 
For CAD-Reasoner, we use multi-view depth renders from B-rep and follow its official beam search, with 5 candidates in the first iteration and up to 25 in each subsequent iteration. 
We extend the default budget from 5 to 30 iterations.
Note that CAD-Reasoner renders the B-rep into multi-view depth images as model input, but the underlying source data is solid geometry, so we label it as \textit{Solid} in Table~\ref{tab:main-results}

For our system, the investigator is allowed at most 50 tool-use turns. We set the maximum generator step to $T{=}30$, and after each generator step, the verifier can perform up to 30 verification rounds. Notice that all these numbers are hard upper bounds where every agent can decide to terminate early.

\subsection{Main Results}
\begin{table}[t]
\centering
\small
\resizebox{\textwidth}{!}{%
\begin{tabular}{llccccccccc}
\toprule
 & & \multicolumn{3}{c}{DeepCAD} & \multicolumn{3}{c}{Fusion 360} & \multicolumn{3}{c}{ABC} \\
\cmidrule(lr){3-5} \cmidrule(lr){6-8} \cmidrule(lr){9-11}
Method & Input & Easy & Med. & Hard & Easy & Med. & Hard & Easy & Med. & Hard \\
\midrule
\multicolumn{11}{c}{\textit{Volumetric IoU} $\uparrow$} \\
\midrule
Cadrille & PC & 0.936 & 0.865 & 0.637 & 0.901 & 0.726 & 0.610 & 0.843 & 0.711 & 0.500 \\
CAD-Recode & PC & 0.916 & 0.887 & 0.633 & 0.884 & 0.734 & 0.566 & 0.814 & 0.702 & 0.489 \\
Ours (Qwen) & PC & 0.866 & 0.921 & 0.797 & 0.970 & 0.797 & 0.664 & 0.907 & 0.804 & 0.650 \\
Ours (Gemini) & PC & \textbf{0.998} & \textbf{0.990} & \textbf{0.905} & \textbf{0.998} & \textbf{0.955} & \textbf{0.843} & \textbf{0.967} & \textbf{0.961} & \textbf{0.805} \\
\midrule
CAD-Reasoner & Solid & 0.972 & 0.892 & 0.730 & 0.900 & 0.747 & 0.709 & 0.821 & 0.714 & 0.556 \\
Ours (Qwen) & Solid & \textbf{1.000} & 0.981 & 0.942 & 0.995 & 0.937 & 0.793 & 0.991 & 0.881 & 0.770 \\
Ours (Gemini) & Solid & 1.000 & \textbf{1.000} & \textbf{0.980} & \textbf{1.000} & \textbf{0.968} & \textbf{0.967} & \textbf{0.997} & \textbf{0.981} & \textbf{0.950} \\
\midrule
\multicolumn{11}{c}{\textit{Chamfer Distance} $\downarrow$} \\
\midrule
Cadrille & PC & 0.015 & 0.015 & 0.028 & 0.015 & 0.020 & 0.033 & 0.016 & 0.023 & 0.038 \\
CAD-Recode & PC & 0.015 & 0.015 & 0.022 & 0.015 & 0.019 & 0.033 & 0.016 & 0.022 & 0.037 \\
Ours (Qwen) & PC & \textbf{0.014} & 0.015 & 0.016 & 0.014 & 0.019 & 0.031 & 0.015 & 0.024 & 0.028 \\
Ours (Gemini) & PC & 0.014 & \textbf{0.014} & \textbf{0.015} & \textbf{0.014} & \textbf{0.014} & \textbf{0.018} & \textbf{0.015} & \textbf{0.016} & \textbf{0.017} \\
\midrule
CAD-Reasoner & Solid & 0.014 & 0.015 & 0.016 & 0.015 & 0.023 & 0.022 & 0.015 & 0.033 & 0.040 \\
Ours (Qwen) & Solid & \textbf{0.014} & 0.014 & 0.015 & 0.014 & 0.014 & 0.018 & 0.014 & 0.017 & 0.018 \\
Ours (Gemini) & Solid & 0.014 & \textbf{0.014} & \textbf{0.014} & \textbf{0.014} & \textbf{0.014} & \textbf{0.015} & \textbf{0.014} & \textbf{0.015} & \textbf{0.014} \\\bottomrule
\end{tabular}%
}
\caption{
    Quantitative results on DeepCAD, Fusion 360, and ABC across three complexity groups.
    We report mean volumetric IoU ($\uparrow$) per split,
    assigning zero IoU to invalid outputs, and median Chamfer distance ($\downarrow$) over valid outputs.
    Input denotes the representation given to each method:
    PC = point cloud,
    Solid = closed watertight solid (B-rep or mesh).
    CAD-Reasoner converts B-rep to mesh and renders
    multi-view depth images as model input,
    but the source data is nonetheless solid geometry.
    Best results are in \textbf{bold}.
}
\label{tab:main-results}
\end{table}

Table~\ref{tab:main-results} compares our method against baselines on all three datasets and three complexity levels. 

\begin{figure}[t]
\centering
\setlength{\tabcolsep}{2pt}
\renewcommand{\arraystretch}{1}
\begin{tabular}{ccccc}
  \small\textbf{Cadrille} & \small\textbf{CAD-Recode} & \small\textbf{CAD-Reasoner} & \small\textbf{Ours} & \small\textbf{GT} \\[2pt]
  \includegraphics[width=0.15\linewidth]{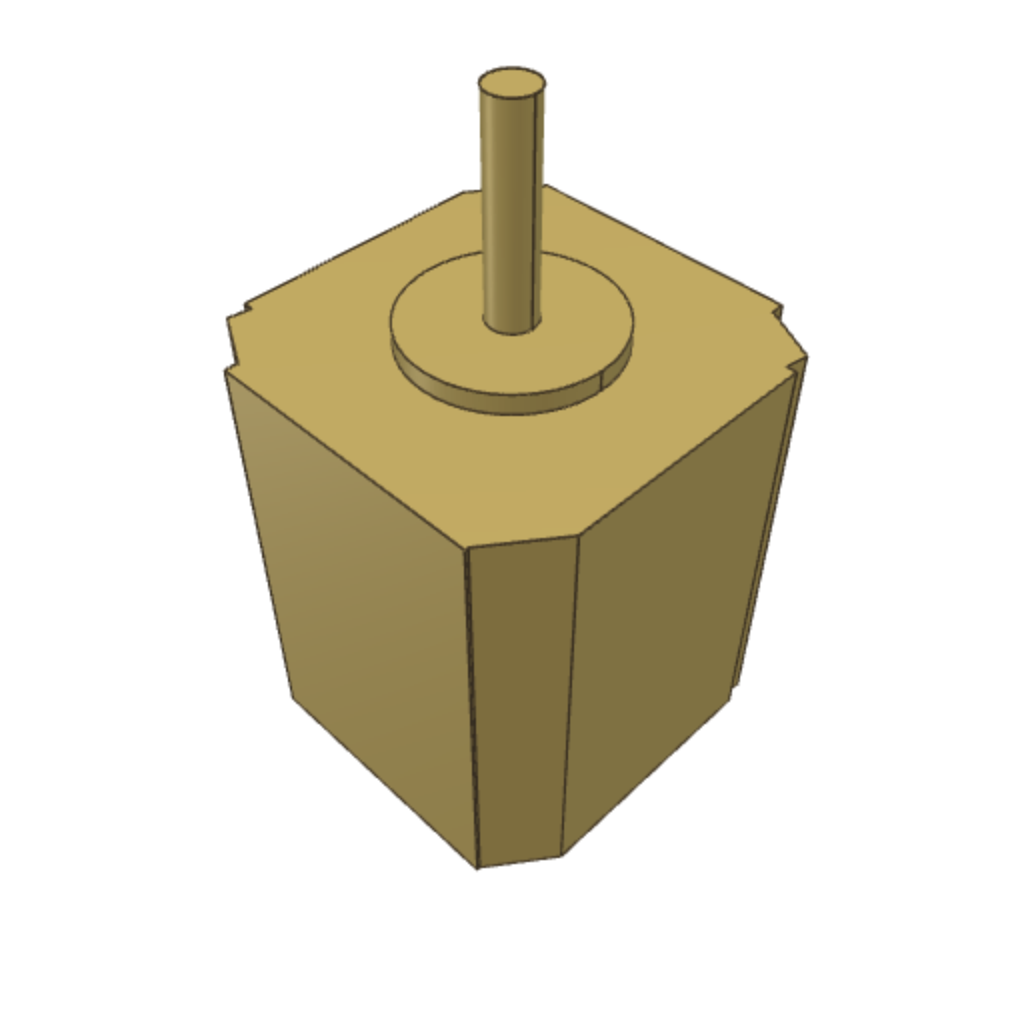} &
  \includegraphics[width=0.15\linewidth]{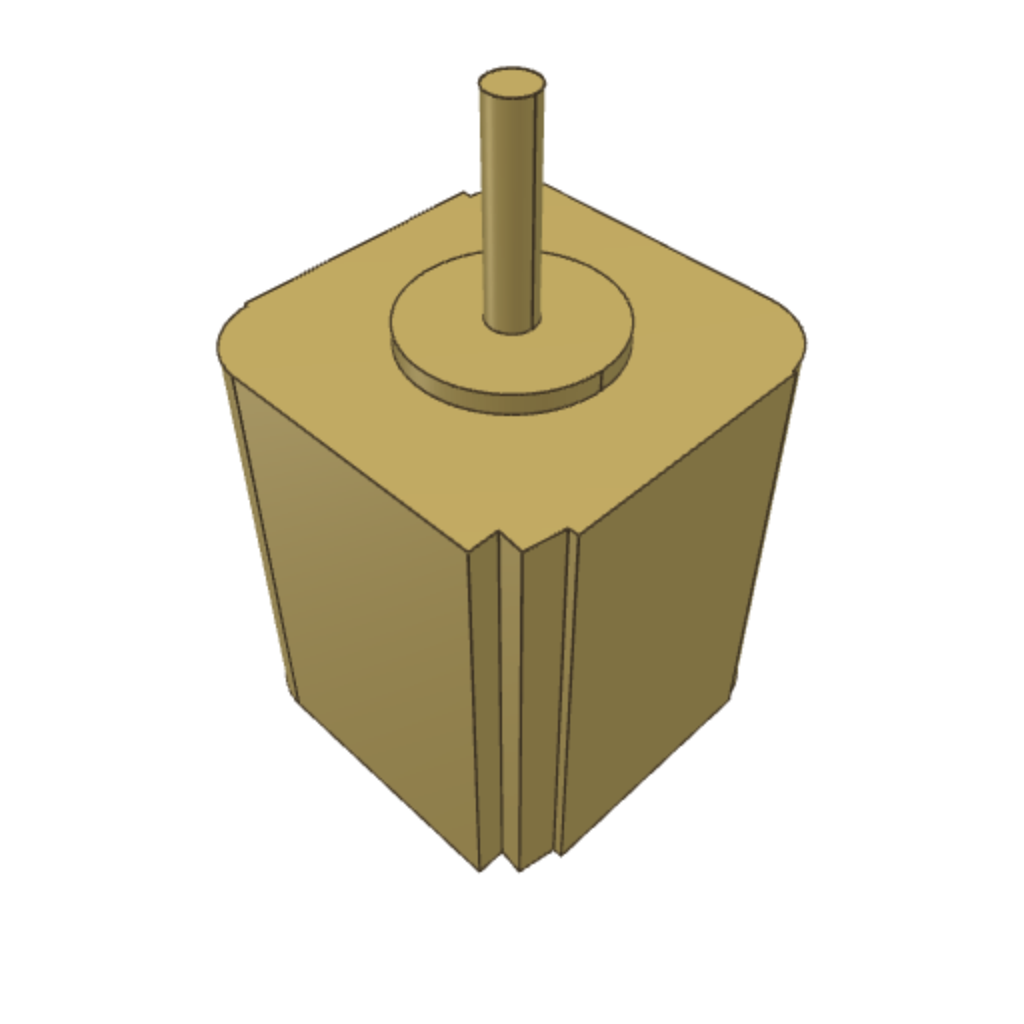} &
  \includegraphics[width=0.15\linewidth]{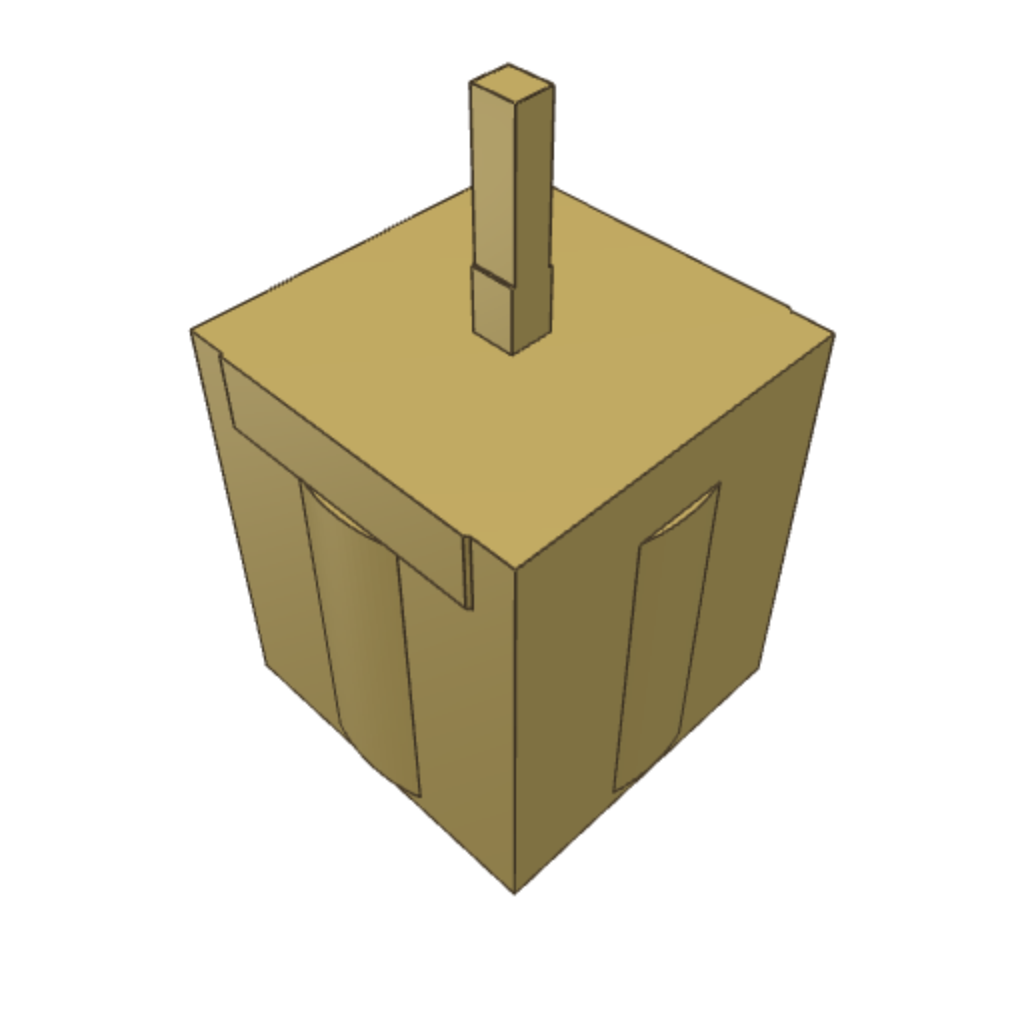} &
  \includegraphics[width=0.15\linewidth]{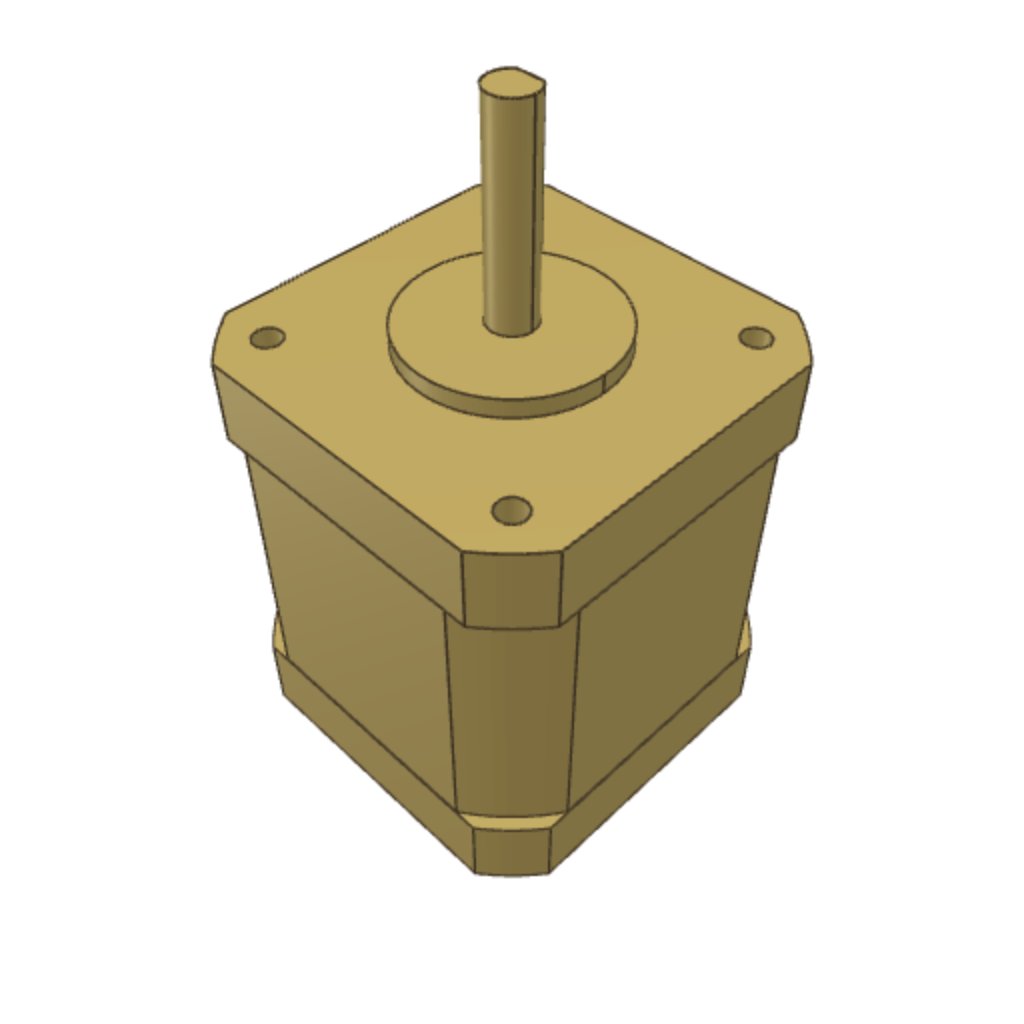} &
  \includegraphics[width=0.15\linewidth]{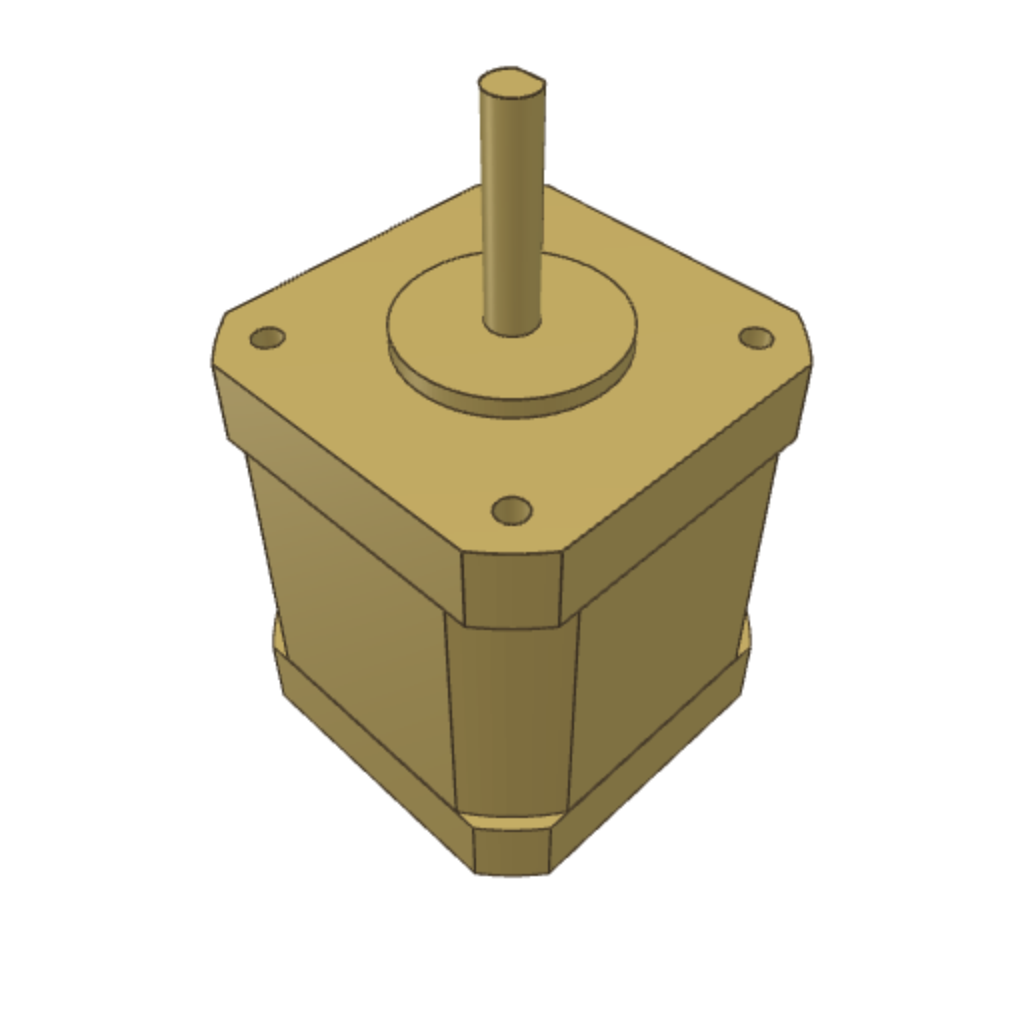} \\[-10pt]
  \includegraphics[width=0.15\linewidth]{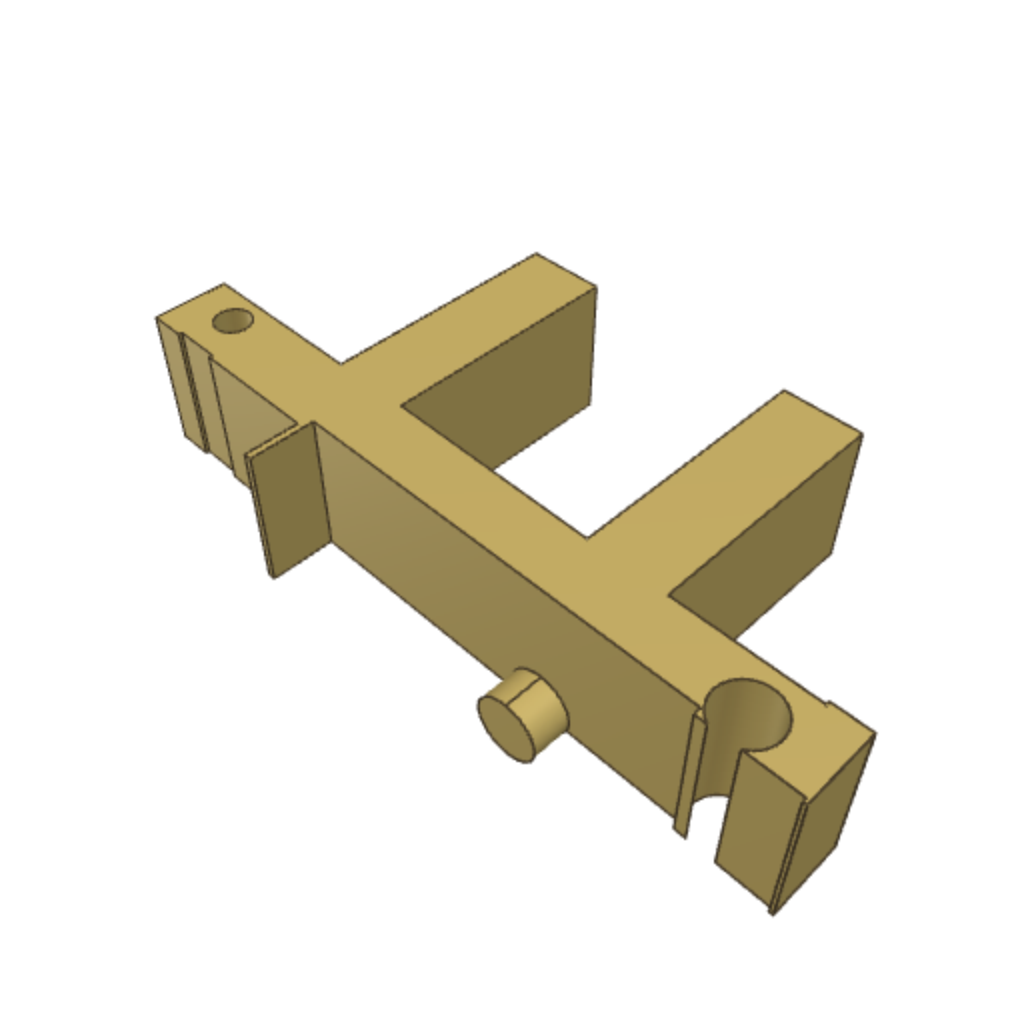} &
  \includegraphics[width=0.15\linewidth]{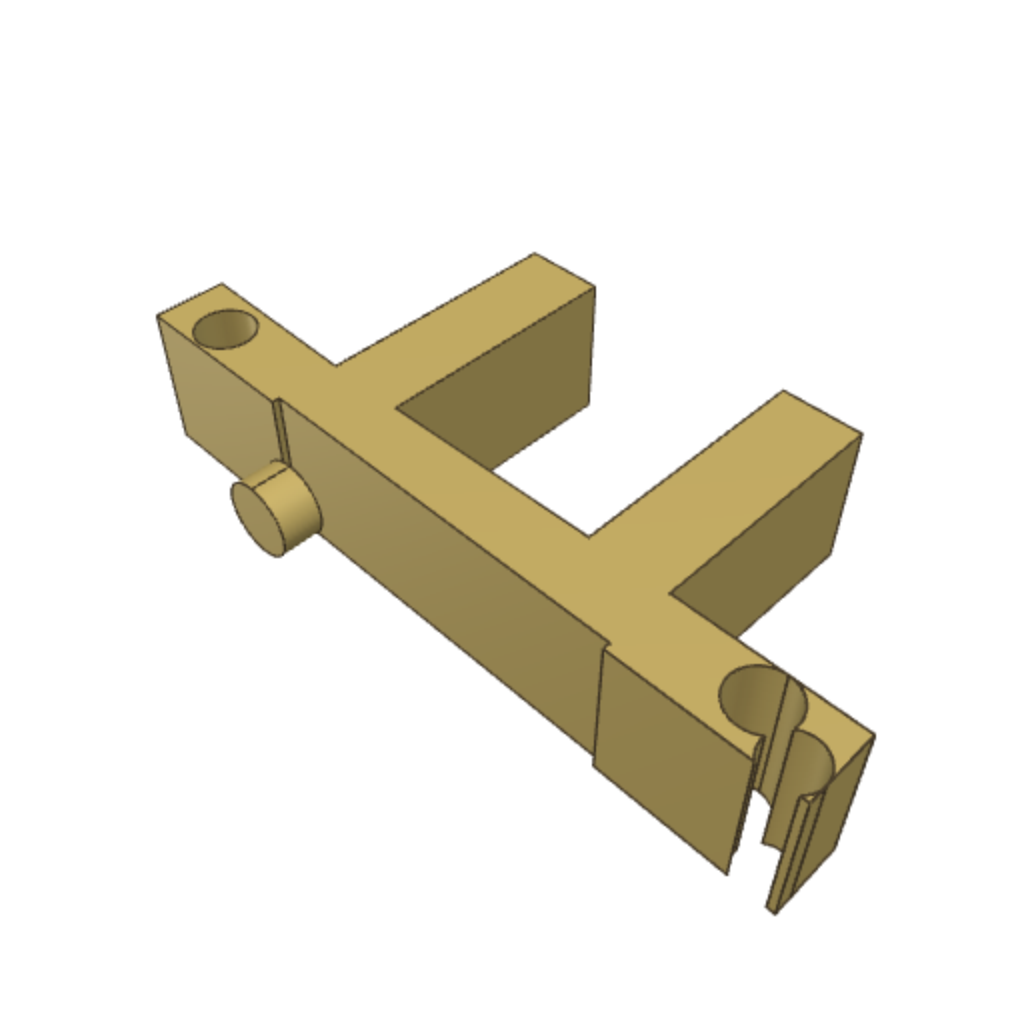} &
  \includegraphics[width=0.15\linewidth]{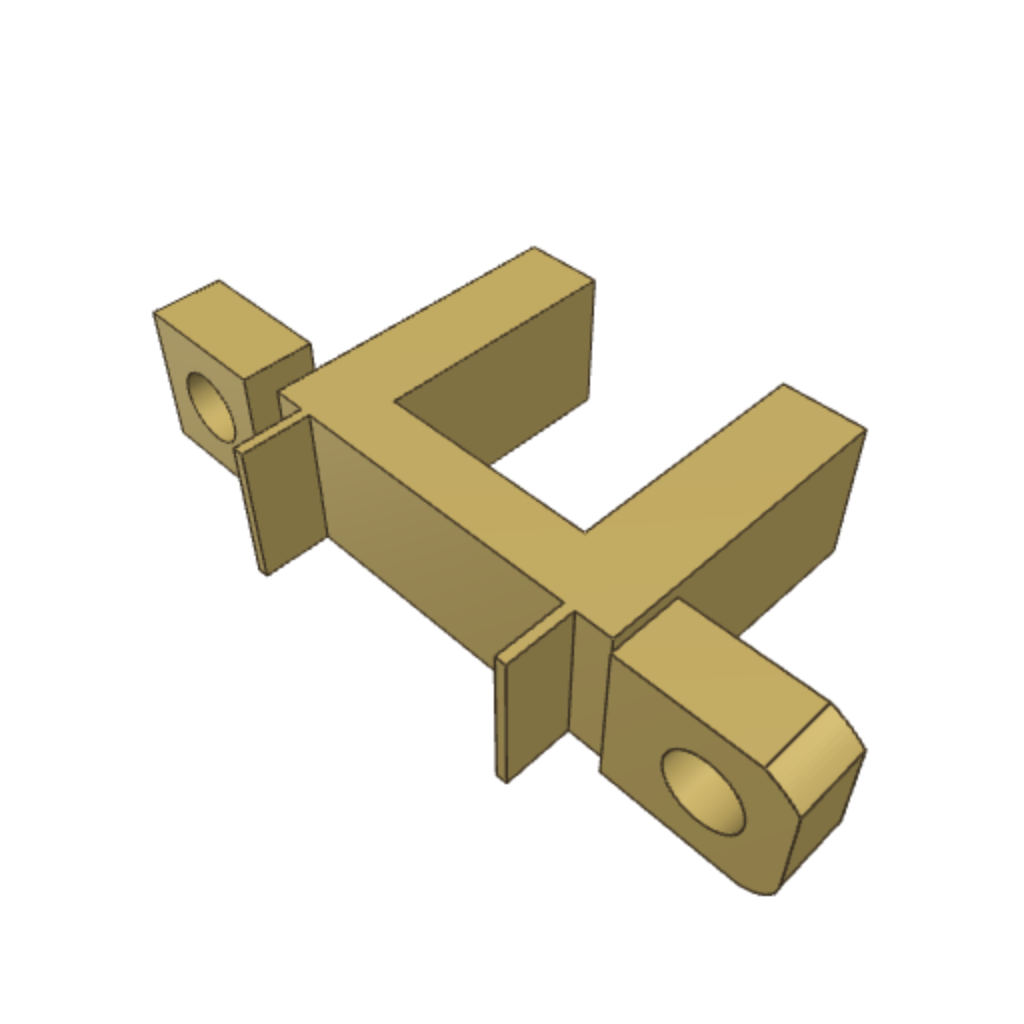} &
  \includegraphics[width=0.15\linewidth]{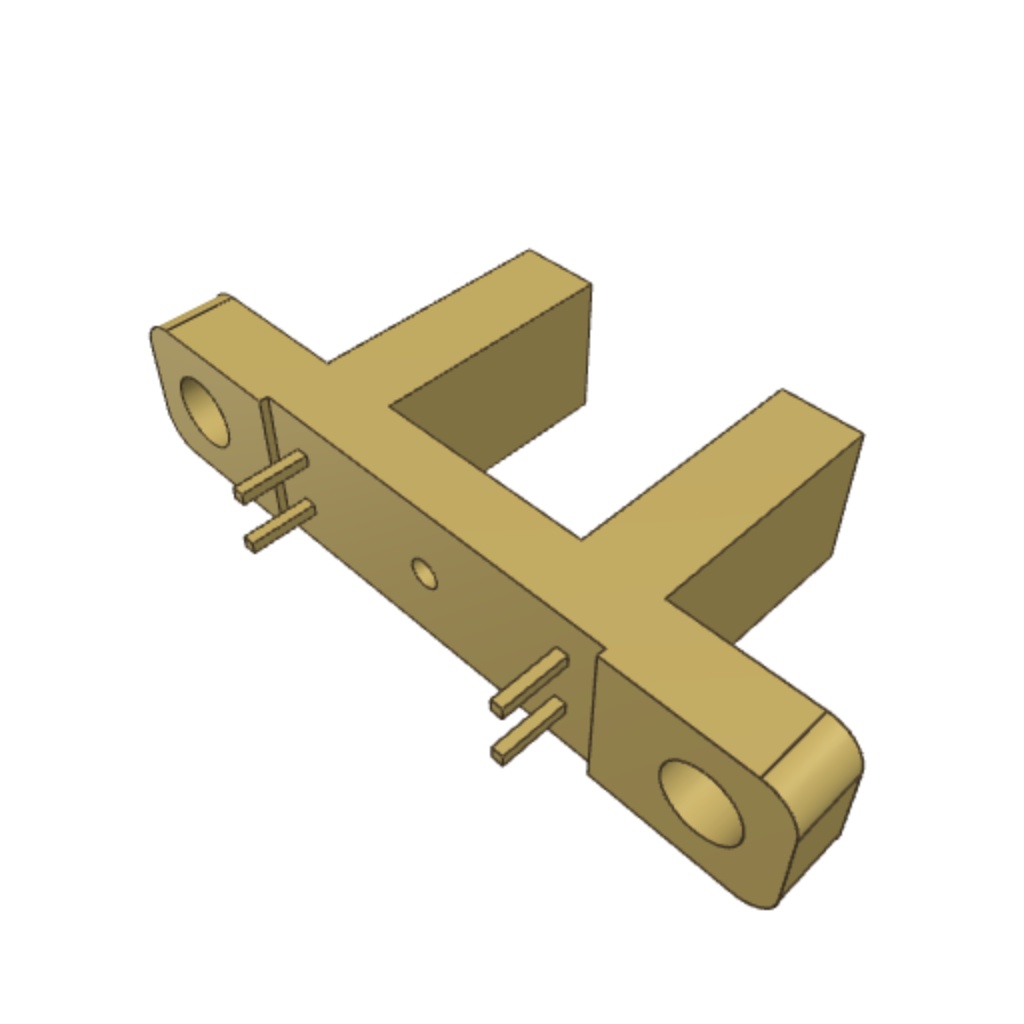} &
  \includegraphics[width=0.15\linewidth]{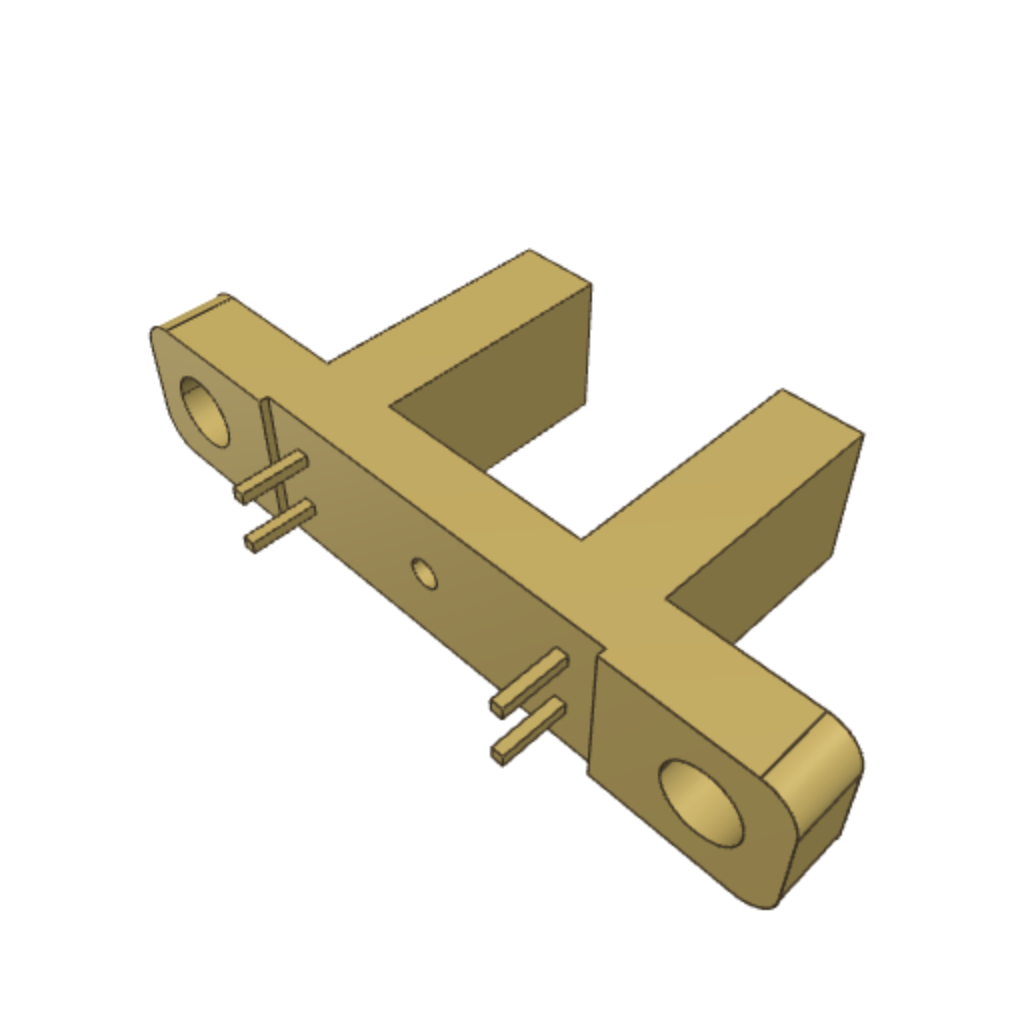} \\[-9pt]
  \includegraphics[width=0.15\linewidth]{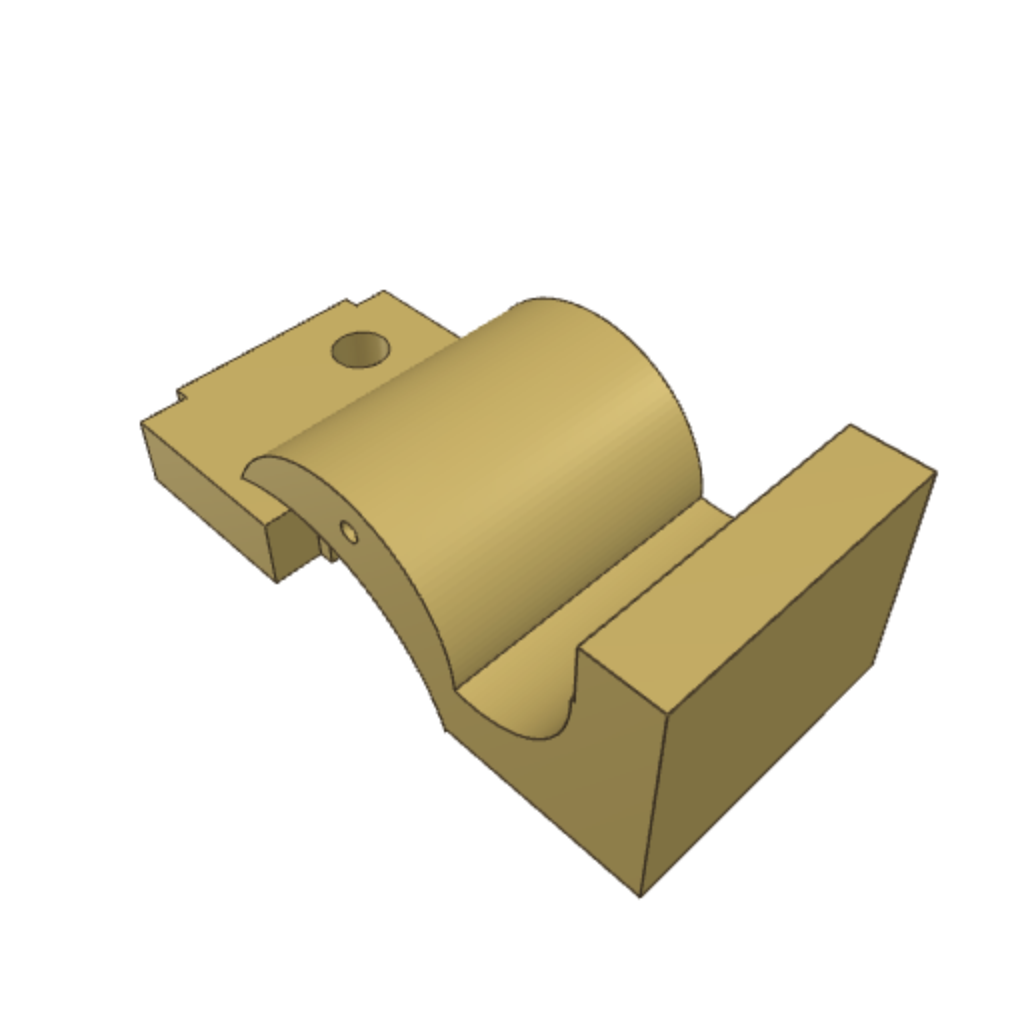} &
  \includegraphics[width=0.15\linewidth]{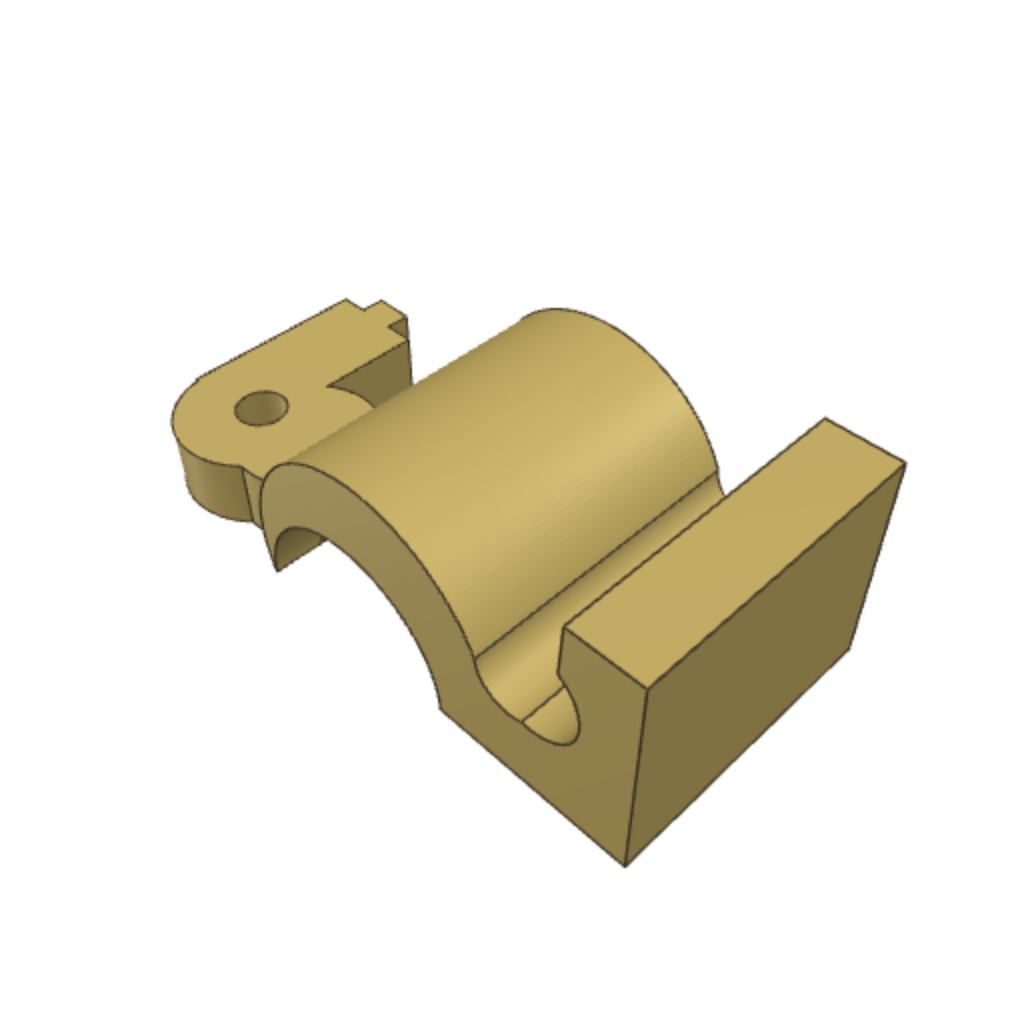} &
  \includegraphics[width=0.15\linewidth]{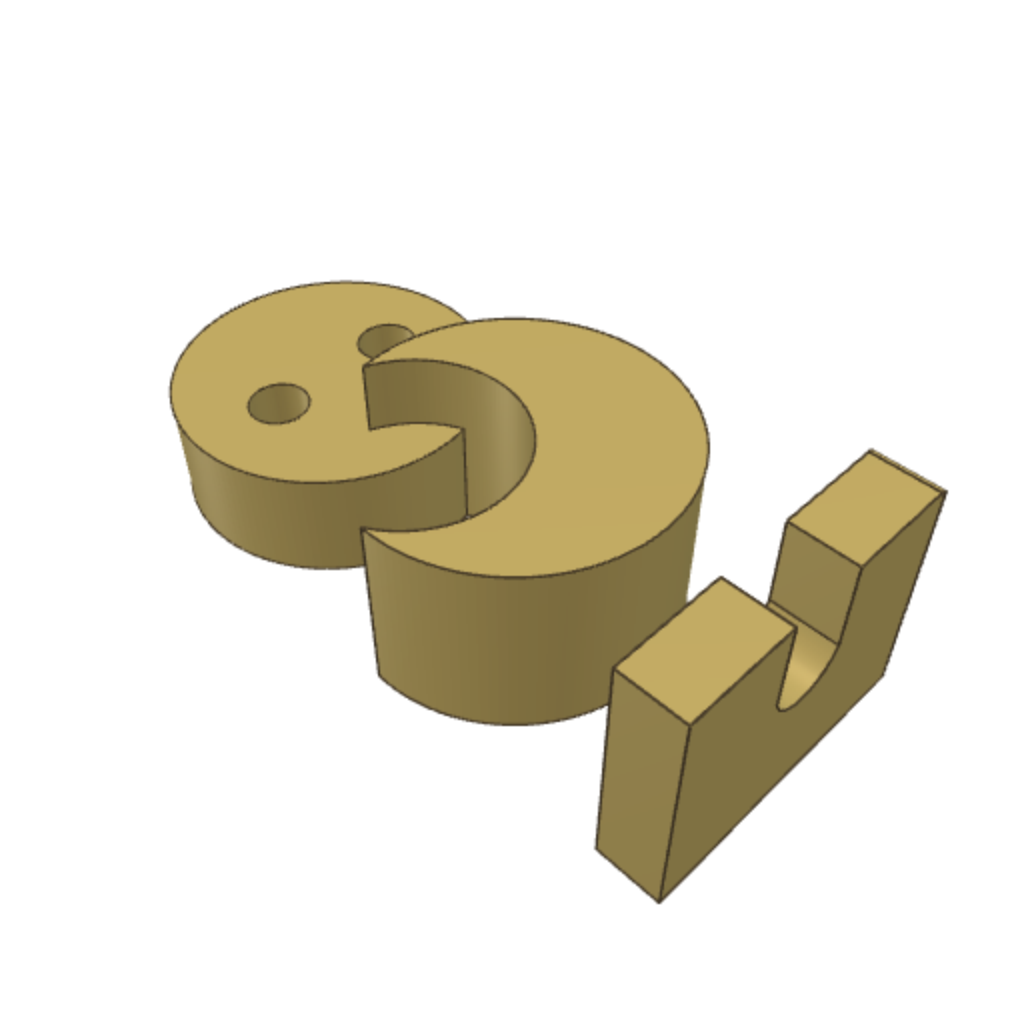} &
  \includegraphics[width=0.15\linewidth]{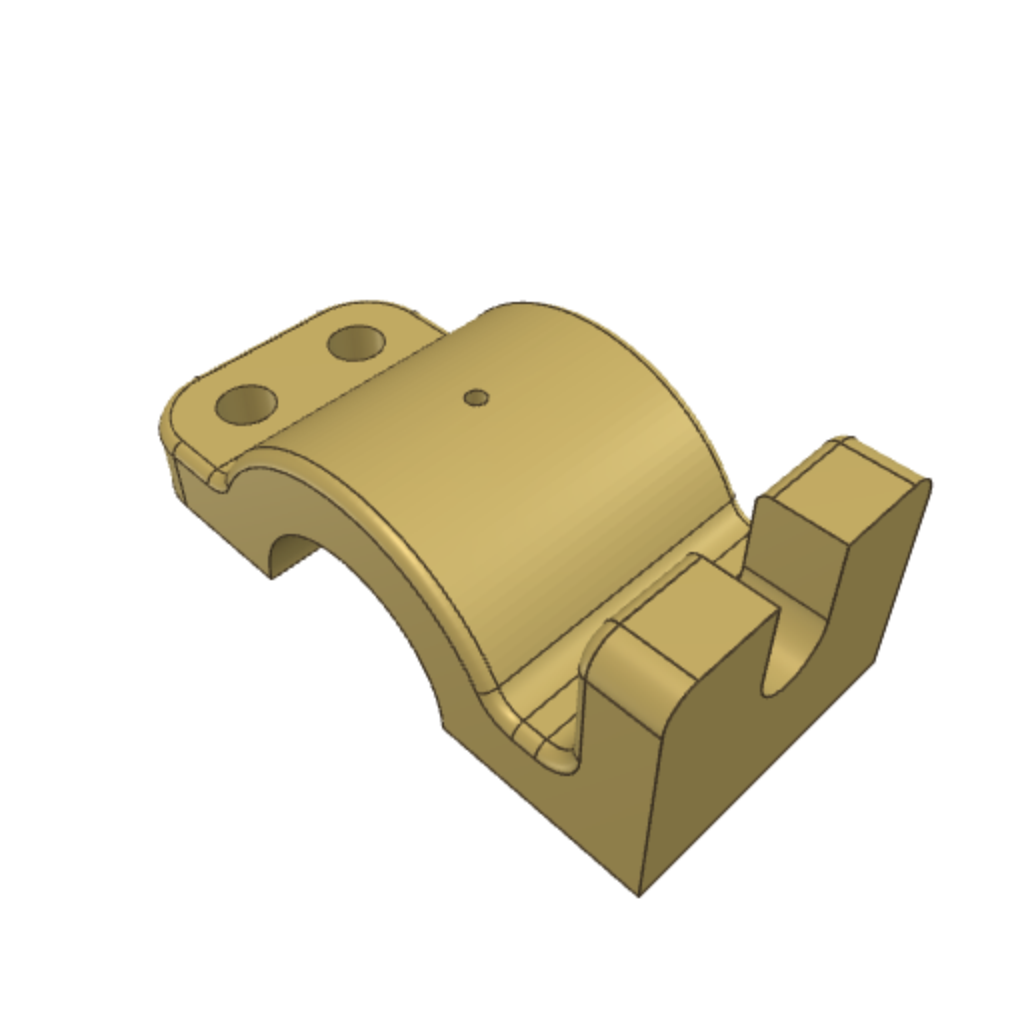} &
  \includegraphics[width=0.15\linewidth]{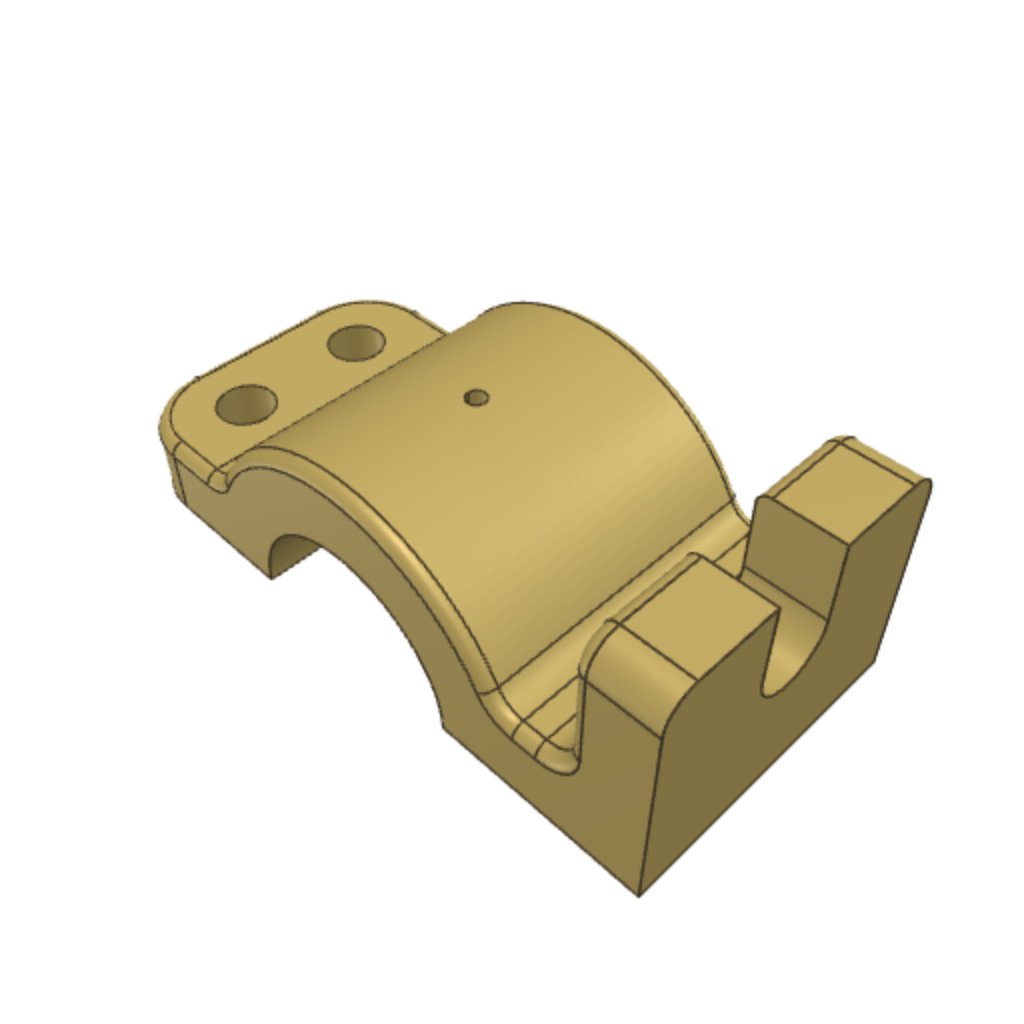} \\[-6pt]
\end{tabular}
\caption{Qualitative comparison. From left to right: Cadrille, CAD-Recode, CAD-Reasoner, Ours, Ground Truth.}
\label{fig:qualitative}
\end{figure}

\paragraph{B-rep input.}
With B-rep as input, both configurations of our method (\textit{Ours-Qwen} and \textit{Ours-Gemini}) substantially outperform the baselines on all splits. On the DeepCAD hard split, \textit{Ours-Gemini} achieves an IoU of 0.980, surpassing the best baseline by 25 points, and attains perfect reconstruction (IoU = 1.0) on both the Easy and Medium splits. The trend is equally observable on Fusion 360, where \textit{Ours-Gemini} reaches 0.967 IoU on the hard split compared to 0.709 (CAD-Reasoner) and 0.610 (Cadrille). On ABC, our method also maintains a large advantage across all difficulty levels. Even with the open-source Qwen3.6-27B, our method outperforms all baselines across all splits, demonstrating that the framework generalizes across LLMs, though stronger models yield better results. Chamfer Distance follows the same trend, confirming that the improvement is consistent across both volumetric and surface-level metrics. Figure~\ref{fig:qualitative} shows qualitative examples where baselines miss fine-grained details that our method recovers faithfully.

\paragraph{Point cloud input.}
Point-cloud input reduces performance because it discards exact geometry that the investigator and verifier can query from B-reps. Nevertheless, \textit{Ours-Gemini} (PC) still outperforms all baselines on every Hard split, reaching 0.905 IoU on DeepCAD, 0.843 on Fusion 360, and 0.805 on ABC. \textit{Ours-Qwen} (PC) surpasses the point-cloud baselines on most splits and exceeds CAD-Reasoner on most Hard splits despite CAD-Reasoner's richer solid-derived input, falling slightly behind only on Fusion 360 Hard (0.664 vs.\ 0.709). These results show that the agentic loop remains effective even with a less precise representation.

\paragraph{CAD function diversity.}
Across the benchmark, our four configurations use between 76 and 95 distinct CadQuery functions, while all three baselines use the same set of 18.
This broader range includes operations such as filleting and lofting (Appendix~\ref{app:cadquery-operations}).

\subsection{Multi-Turn Refinement}
\definecolor{palblue}{HTML}{007AFF}      %
\definecolor{palred}{HTML}{FF3B30}       %
\definecolor{palgreen}{HTML}{34C759}     %
\definecolor{palorange}{HTML}{FF9500}    %
\definecolor{palpurple}{HTML}{AF52DE}    %
\definecolor{palcyan}{HTML}{32ADE6}      %
\definecolor{palteal}{HTML}{30B0C7}      %
\definecolor{palmint}{HTML}{00C7BE}      %
\definecolor{palindigo}{HTML}{5856D6}    %
\definecolor{palpink}{HTML}{FF2D55}      %
\definecolor{palbrown}{HTML}{A2845E}     %
\definecolor{palgray}{HTML}{8E8E93}      %

\begin{figure}[t]
\centering
\begin{tikzpicture}
\begin{groupplot}[
    group style={
        group size=3 by 1,
        horizontal sep=0.8cm,
        ylabels at=edge left,
        yticklabels at=edge left,
        xlabels at=edge bottom,
    },
    width=0.36\textwidth,
    height=3.8cm,
    xlabel={Step},
    ylabel={IoU},
    xmin=-0.5, xmax=30.5,
    ymin=0.35, ymax=1.00,
    grid=major,
    grid style={dashed, gray!30},
    every axis plot/.append style={mark size=1pt, mark options={solid, thin, scale=1.0}},
]

\nextgroupplot[title={DeepCAD}]
\addplot[palblue, thick, mark=o]
    table[col sep=comma, x=step, y=iou]{data/output/multiturn_refinement/ours_gemini_brep_deepcad_hard.csv};
\addplot[palcyan, thick, mark=square]
    table[col sep=comma, x=step, y=iou]{data/output/multiturn_refinement/ours_gemini_pc_deepcad_hard.csv};
\addplot[palgreen, thick, mark=o]
    table[col sep=comma, x=step, y=iou]{data/output/multiturn_refinement/ours_qwen_brep_deepcad_hard.csv};
\addplot[palmint, thick, mark=square]
    table[col sep=comma, x=step, y=iou]{data/output/multiturn_refinement/ours_qwen_pc_deepcad_hard.csv};
\addplot[palpurple, thick, mark=diamond]
    table[col sep=comma, x=step, y=iou]{data/output/multiturn_refinement/cad_reasoner_deepcad_hard.csv};
\addplot[palred, dashed, thick, no markers]
    table[col sep=comma, x=step, y=iou]{data/output/multiturn_refinement/cadrille_deepcad_hard.csv};
\addplot[palorange, dashed, thick, no markers]
    table[col sep=comma, x=step, y=iou]{data/output/multiturn_refinement/cad_recode_deepcad_hard.csv};

\nextgroupplot[title={Fusion 360}]
\addplot[palblue, thick, mark=o]
    table[col sep=comma, x=step, y=iou]{data/output/multiturn_refinement/ours_gemini_brep_fusion360_hard.csv};
\addplot[palcyan, thick, mark=square]
    table[col sep=comma, x=step, y=iou]{data/output/multiturn_refinement/ours_gemini_pc_fusion360_hard.csv};
\addplot[palgreen, thick, mark=o]
    table[col sep=comma, x=step, y=iou]{data/output/multiturn_refinement/ours_qwen_brep_fusion360_hard.csv};
\addplot[palmint, thick, mark=square]
    table[col sep=comma, x=step, y=iou]{data/output/multiturn_refinement/ours_qwen_pc_fusion360_hard.csv};
\addplot[palpurple, thick, mark=diamond]
    table[col sep=comma, x=step, y=iou]{data/output/multiturn_refinement/cad_reasoner_fusion360_hard.csv};
\addplot[palred, dashed, thick, no markers]
    table[col sep=comma, x=step, y=iou]{data/output/multiturn_refinement/cadrille_fusion360_hard.csv};
\addplot[palorange, dashed, thick, no markers]
    table[col sep=comma, x=step, y=iou]{data/output/multiturn_refinement/cad_recode_fusion360_hard.csv};

\nextgroupplot[title={ABC}]
\addplot[palblue, thick, mark=o]
    table[col sep=comma, x=step, y=iou]{data/output/multiturn_refinement/ours_gemini_brep_abc_hard.csv};
\addplot[palcyan, thick, mark=square]
    table[col sep=comma, x=step, y=iou]{data/output/multiturn_refinement/ours_gemini_pc_abc_hard.csv};
\addplot[palgreen, thick, mark=o]
    table[col sep=comma, x=step, y=iou]{data/output/multiturn_refinement/ours_qwen_brep_abc_hard.csv};
\addplot[palmint, thick, mark=square]
    table[col sep=comma, x=step, y=iou]{data/output/multiturn_refinement/ours_qwen_pc_abc_hard.csv};
\addplot[palpurple, thick, mark=diamond]
    table[col sep=comma, x=step, y=iou]{data/output/multiturn_refinement/cad_reasoner_abc_hard.csv};
\addplot[palred, dashed, thick, no markers]
    table[col sep=comma, x=step, y=iou]{data/output/multiturn_refinement/cadrille_abc_hard.csv};
\addplot[palorange, dashed, thick, no markers]
    table[col sep=comma, x=step, y=iou]{data/output/multiturn_refinement/cad_recode_abc_hard.csv};

\end{groupplot}
\end{tikzpicture}

\vspace{2pt}
{\scriptsize
\begin{tikzpicture}
\begin{axis}[
    hide axis, xmin=0, xmax=1, ymin=0, ymax=1,
    legend columns=4,
    legend style={
        draw=none, fill=none,
        /tikz/every even column/.append style={column sep=6pt},
        at={(0.5,0.5)}, anchor=center,
    },
]
\addlegendimage{palblue, thick, mark=o}       \addlegendentry{Ours-Gemini (B-rep)}
\addlegendimage{palcyan, thick, mark=square}   \addlegendentry{Ours-Gemini (PC)}
\addlegendimage{palgreen, thick, mark=o}       \addlegendentry{Ours-Qwen (B-rep)}
\addlegendimage{palmint, thick, mark=square}   \addlegendentry{Ours-Qwen (PC)}
\addlegendimage{palpurple, thick, mark=diamond}\addlegendentry{CAD-Reasoner}
\addlegendimage{palred, dashed, thick}         \addlegendentry{Cadrille}
\addlegendimage{palorange, dashed, thick}      \addlegendentry{CAD-Recode}
\end{axis}
\end{tikzpicture}
}

\caption{Mean IoU vs.\ refinement step on the Hard splits. Dashed lines indicate single-pass baselines (Cadrille, CAD-Recode). For samples that converge early, their final IoU is held constant for the remaining steps when computing the group mean. Some curves end before step 30 because every run in that group terminated in fewer than 30 steps. For CAD-Reasoner, we plot the mean IoU of the lowest-Chamfer candidates from each step.}
\label{fig:multiturn-refinement}
\end{figure}
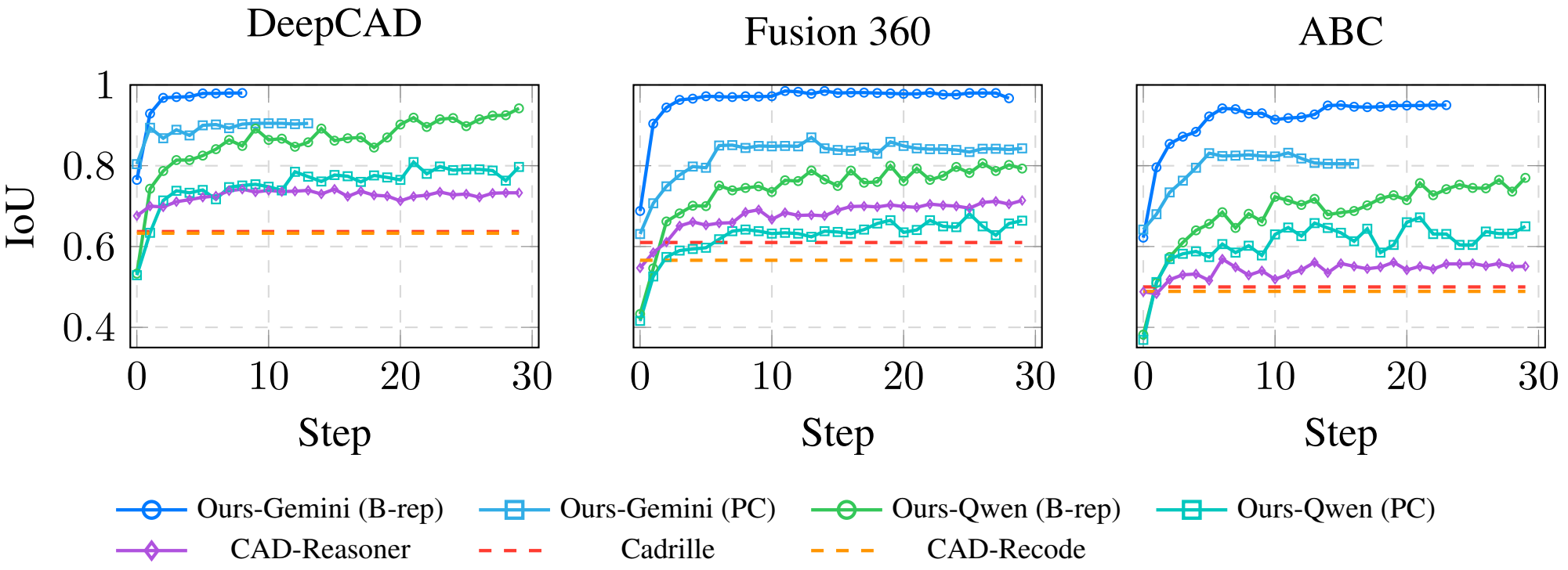

CAD reverse engineering benefits from multi-turn refinement. Figure~\ref{fig:multiturn-refinement} shows how mean IoU evolves over refinement steps on the Hard splits of all three datasets.

Our method refines more effectively per step than CAD-Reasoner. On Fusion 360 Hard, \textit{Ours-Gemini} (B-rep) jumps from 0.68 IoU on the first attempt to 0.90 on the second, whereas CAD-Reasoner shows only modest improvement across its five steps and plateaus near the single-pass baselines. \textit{Ours-Qwen} (B-rep) surpasses the single-pass baselines within five steps on every Hard split and overtakes CAD-Reasoner on DeepCAD and ABC Hard within that budget, reaching CAD-Reasoner's Fusion 360 performance by step~6, suggesting that programmatic inspection provides a much richer error signal than the visual feedback CAD-Reasoner conditions on.

The convergence profile also differs by input modality. B-rep input yields smooth, fast convergence, while point cloud input produces slower improvement with some oscillation, as point clouds discard the exact geometry that LLMs can query programmatically. Despite this, \textit{Ours-Gemini} (PC) eventually outperforms all baselines on every Hard split.

Finally, refinement steps can partially compensate for model capability. \textit{Ours-Gemini} (B-rep) converges within a few steps on DeepCAD Hard, whereas \textit{Ours-Qwen} (B-rep) improves overall from 0.53 to 0.94 IoU over the full budget despite some oscillation. On ABC Hard, Qwen continues gaining through the later steps, suggesting that additional iterations can partially offset the difference in base model capability.

\subsection{Ablation Studies}
\begin{table}[t]
\centering
\small
\resizebox{\textwidth}{!}{%
\begin{tabular}{lcccccccccccc}
\toprule
 & \multicolumn{6}{c}{\textit{B-rep input}} & \multicolumn{6}{c}{\textit{Point-cloud input}} \\
\cmidrule(lr){2-7} \cmidrule(lr){8-13}
 & \multicolumn{2}{c}{DeepCAD} & \multicolumn{2}{c}{Fusion 360} & \multicolumn{2}{c}{ABC} & \multicolumn{2}{c}{DeepCAD} & \multicolumn{2}{c}{Fusion 360} & \multicolumn{2}{c}{ABC} \\
\cmidrule(lr){2-3} \cmidrule(lr){4-5} \cmidrule(lr){6-7} \cmidrule(lr){8-9} \cmidrule(lr){10-11} \cmidrule(lr){12-13}
Method & IoU$\uparrow$ & CD$\downarrow$ & IoU$\uparrow$ & CD$\downarrow$ & IoU$\uparrow$ & CD$\downarrow$ & IoU$\uparrow$ & CD$\downarrow$ & IoU$\uparrow$ & CD$\downarrow$ & IoU$\uparrow$ & CD$\downarrow$ \\
\midrule
Image-only & 0.339 & 0.087 & 0.303 & 0.087 & 0.338 & 0.068 & 0.323 & 0.081 & 0.282 & 0.086 & 0.291 & 0.092 \\
w/o Code inspection & 0.736 & 0.022 & 0.573 & 0.041 & 0.629 & 0.040 & 0.606 & 0.038 & 0.550 & 0.051 & 0.531 & 0.051 \\
w/o Global statistics & 0.965 & 0.014 & 0.929 & 0.016 & 0.864 & 0.015 & 0.899 & 0.015 & 0.793 & 0.019 & \textbf{0.854} & 0.018 \\
w/o Renderer & \textbf{0.999} & 0.014 & 0.934 & 0.015 & 0.882 & 0.015 & 0.898 & \textbf{0.015} & 0.788 & 0.018 & 0.825 & 0.018 \\
\midrule
Ours (full) & 0.980 & \textbf{0.014} & \textbf{0.967} & \textbf{0.015} & \textbf{0.950} & \textbf{0.014} & \textbf{0.905} & 0.015 & \textbf{0.843} & \textbf{0.018} & 0.805 & \textbf{0.017} \\
\bottomrule
\end{tabular}%
}
\caption{Ablation study on the Hard split with Gemini under B-rep and point-cloud inputs. 
The two input modalities are shown side by side, and each row removes one component from the full system.
\textit{Image-only} denotes that the investigator is dropped and the verifier has no access to ground-truth geometry.}
\label{tab:ablation}
\end{table}

Table~\ref{tab:ablation} reports ablation results on the Hard split of all three datasets using \textit{Ours-Gemini} with both input modalities. We test an \textit{Image-only} baseline and three tool-removal configurations. The \textit{w/o Global statistics} configuration removes both the bulk statistics tool and the verifier's IoU comparison tool.

Our \textit{Image-only} ablation is designed to answer the question of whether a powerful frontier VLM with visual feedback and iterative refinement is sufficient for accurate CAD reconstruction. We remove both the investigator and programmatic access to geometry, so the system represents a generic generate--verify refinement loop. We use the same model and refinement budget, with renders from six canonical viewpoints as visual input. The substantial performance drop shows that a powerful VLM with visual feedback and iterative refinement alone cannot account for CADre's reconstruction performance.

The \textit{w/o Code inspection} ablation tests the importance of custom geometric queries for CAD reconstruction. This configuration keeps the investigator and the other tools and removes the ability to execute custom geometric queries. Reconstruction accuracy again decreases substantially, demonstrating that programmatic inspection is a key contributor to CADre's performance.

We also find that both the investigator and verifier make more code inspection calls on harder shapes and with point-cloud inputs (Appendix~\ref{app:tool-usage}).
Removing global statistics or the renderer has a much smaller effect, indicating these tools provide complementary but less essential signal once code-based inspection is available. The renderer is the exception under point-cloud input, where its removal hurts more than under B-rep. We attribute this to the fact that B-rep allows exact geometric queries whereas point clouds do not, so rendered views provide a useful visual signal of the input, to complement the noisier programmatic queries. The contribution of the renderer thus scales with how much information is lost in the input representation.

\section{Conclusion}
We presented CADre, an agentic workflow that enables frozen frontier LLMs to inspect CAD geometry, infer a reconstruction plan, and iteratively refine an editable CAD program without a learned 3D encoder or task-specific fine-tuning.
Across three datasets, our results show that CADre can outperform specialized baselines on challenging shapes with both B-rep and point-cloud inputs.

The primary limitation of our method is inference cost. Each reconstruction requires multiple LLM calls over many refinement steps, averaging \$0.2 per shape on Easy cases and \$1.9 on Hard cases with Gemini-3.1-Pro, exceeding the cost of single-pass baselines. However, this cost differs in kind from fine-tuned approaches: those methods front-load a large one-time training cost that is amortized over many inference runs, whereas our method requires no training and pays only per shape. 
This tradeoff is well suited to settings that prioritize reconstruction quality over throughput, such as reverse engineering a modest number of complex parts, where there may be too few target parts to amortize the training cost of a dedicated model, and where the resulting model may still fall short of the required reconstruction quality.
Our method is also not tied to proprietary models. The locally hostable Qwen model already performs strongly, offering a self-contained path for cost-sensitive or privacy-conscious settings. We expect inference cost to decrease through better termination criteria, improved tool design, and more capable or efficient LLMs, and hope this work encourages further exploration of agentic approaches for tasks requiring precise 3D reasoning.

\subsection*{AI use statement}
In this work, we used generative AI tools to assist with implementing and debugging research code and to improve the clarity and readability of the manuscript.
We have reviewed all AI-assisted work. 
We take responsibility for the final content of this work, including text, claims or artifacts produced with the aid of generative AI.

\bibliographystyle{iclr2027_conference}
\bibliography{reference}

\newpage
\appendix
\section{Appendix}
\tcbset{
  agentbase/.style={
    breakable,
    fonttitle=\bfseries\footnotesize\sffamily,
    left=4pt, right=4pt, top=3pt, bottom=3pt,
    boxrule=0.6pt,
    arc=2pt,
  },
  toolbox/.style={
    agentbase,
    colback=clrBlueBg, colframe=clrBlueFr,
    title={\faCode~\texttt{execute\_inspection\_code\_gt}},
  },
  outbox/.style={
    agentbase,
    colback=clrGreenBg, colframe=clrGreenFr,
    title={\faTerminal~Output},
  },
  planbox/.style={
    agentbase,
    colback=clrOrangeBg, colframe=clrOrangeFr,
    title={\faCubes~Reconstruction Plan},
  },
  investigatorprompt/.style={
    agentbase,
    colback=clrBlueBg, colframe=clrBlueFr,
    title={\textbf{Investigator} System Prompt},
  },
  generatorprompt/.style={
    agentbase,
    colback=clrGreenBg, colframe=clrGreenFr,
    title={\textbf{Generator} System Prompt},
  },
  verifierprompt/.style={
    agentbase,
    colback=clrOrangeBg, colframe=clrOrangeFr,
    title={\textbf{Verifier} System Prompt},
  },
  toolentry/.style={
    agentbase,
    colback=white,
    colframe=gray!50,
    fonttitle=\small\ttfamily,
    top=3pt, bottom=3pt,
  },
}

This appendix supplements the main paper with implementation details and additional results.
\ref{app:face-dist} shows the face-count distributions that motivate our stratified evaluation.
\ref{sec:valid-output-rates} reports the fraction of valid outputs in each split.
\ref{app:cadquery-operations} compares the CAD operations used in the generated CadQuery programs.
\ref{app:tool-usage} reports how often the investigator and verifier use each inspection tool.
\ref{app:agent-costs} reports per-task agent turns and API costs across models, input modalities, and difficulty levels.
\ref{app:prompts-tools} documents the system prompts and tool schemas given to each agent.
\ref{app:investigator-transcripts} provides full investigator interaction logs for the example in Figure~\ref{fig:investigator}.
\ref{app:qualitative} shows additional qualitative comparisons with the final CadQuery programs produced by our system.

\subsection{Face-Count Distribution}
\label{app:face-dist}
Figure~\ref{fig:face-dist} shows the distribution of B-rep face counts across the evaluation datasets. DeepCAD and Fusion~360 concentrate at low face counts, whereas ABC covers a broader range of geometric complexity. We therefore report results separately across face-count groups. 
\definecolor{palblue}{HTML}{007AFF}
\definecolor{palred}{HTML}{FF3B30}
\definecolor{palorange}{HTML}{FF9500}
\definecolor{palgray}{HTML}{8E8E93}

\begin{figure}[htbp]
\centering
\begin{tikzpicture}
\begin{groupplot}[
    group style={
        group size=3 by 1,
        horizontal sep=0.8cm,
        ylabels at=edge left,
        yticklabels at=edge left,
        xlabels at=edge bottom,
    },
    width=0.36\textwidth,
    height=3.6cm,
    xlabel={Number of faces},
    ylabel={Percentage of shapes},
    xmin=0, xmax=100,
    ymin=0, ymax=45,
    xtick={0,25,50,75,100},
    ytick={0,10,20,30,40},
    grid=major,
    grid style={dashed, gray!30},
    tick label style={font=\scriptsize},
    label style={font=\small},
    title style={font=\small},
]

\nextgroupplot[title={DeepCAD}]
\addplot[
    ybar interval,
    fill=palblue,
    draw=white,
    line width=0.3pt,
] table[col sep=comma, x=x, y=pct]{data/output/face_count/deepcad.csv};
\draw[palred, dashed, thick] (axis cs:10,\pgfkeysvalueof{/pgfplots/ymin}) -- (axis cs:10,\pgfkeysvalueof{/pgfplots/ymax});
\draw[palorange, dashed, thick] (axis cs:30,\pgfkeysvalueof{/pgfplots/ymin}) -- (axis cs:30,\pgfkeysvalueof{/pgfplots/ymax});
\draw[palgray, dashed, thick] (axis cs:60,\pgfkeysvalueof{/pgfplots/ymin}) -- (axis cs:60,\pgfkeysvalueof{/pgfplots/ymax});

\nextgroupplot[title={Fusion 360}]
\addplot[
    ybar interval,
    fill=palblue,
    draw=white,
    line width=0.3pt,
] table[col sep=comma, x=x, y=pct]{data/output/face_count/fusion360.csv};
\draw[palred, dashed, thick] (axis cs:10,\pgfkeysvalueof{/pgfplots/ymin}) -- (axis cs:10,\pgfkeysvalueof{/pgfplots/ymax});
\draw[palorange, dashed, thick] (axis cs:30,\pgfkeysvalueof{/pgfplots/ymin}) -- (axis cs:30,\pgfkeysvalueof{/pgfplots/ymax});
\draw[palgray, dashed, thick] (axis cs:60,\pgfkeysvalueof{/pgfplots/ymin}) -- (axis cs:60,\pgfkeysvalueof{/pgfplots/ymax});

\nextgroupplot[title={ABC}]
\addplot[
    ybar interval,
    fill=palblue,
    draw=white,
    line width=0.3pt,
] table[col sep=comma, x=x, y=pct]{data/output/face_count/abc.csv};
\draw[palred, dashed, thick] (axis cs:10,\pgfkeysvalueof{/pgfplots/ymin}) -- (axis cs:10,\pgfkeysvalueof{/pgfplots/ymax});
\draw[palorange, dashed, thick] (axis cs:30,\pgfkeysvalueof{/pgfplots/ymin}) -- (axis cs:30,\pgfkeysvalueof{/pgfplots/ymax});
\draw[palgray, dashed, thick] (axis cs:60,\pgfkeysvalueof{/pgfplots/ymin}) -- (axis cs:60,\pgfkeysvalueof{/pgfplots/ymax});

\end{groupplot}
\end{tikzpicture}
\caption{Distribution of B-rep face counts up to 100 on the DeepCAD and Fusion~360 test sets and a random subset of ABC. Dashed lines indicate the face-count thresholds (10, 30, and 60) used to define the evaluation groups.}
\label{fig:face-dist}
\end{figure}
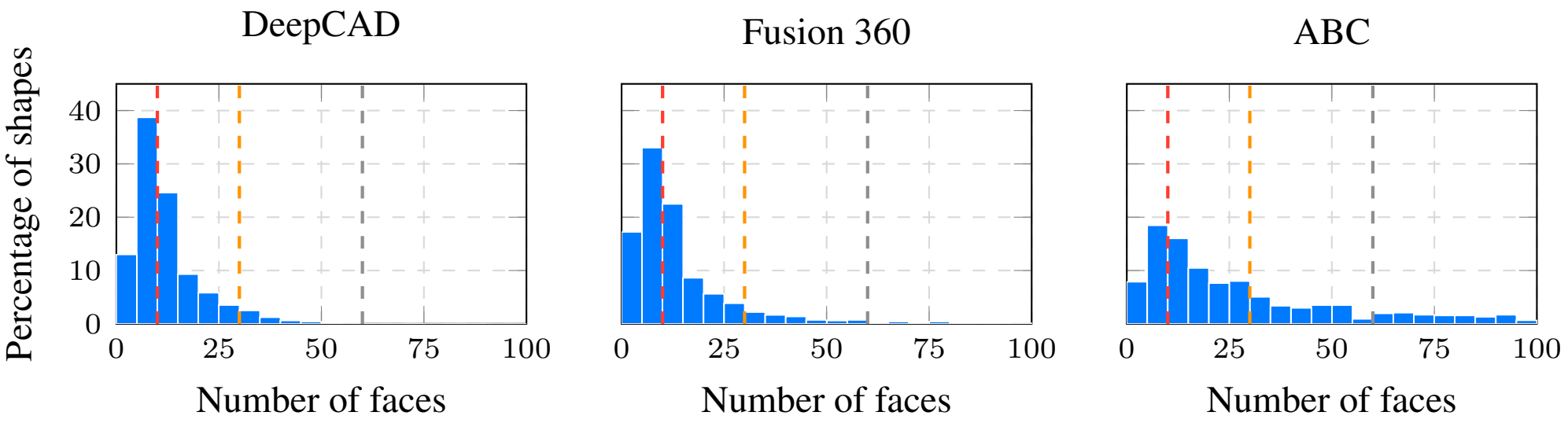

\subsection{Valid Output Rates}
\label{sec:valid-output-rates}
Table~\ref{tab:valid-output-rates} reports the valid ratios of the 50 shapes in each split. 
\begin{table}[H]
\centering
\small
\resizebox{\textwidth}{!}{%
\begin{tabular}{ll*{9}{c}}
\toprule
 & & \multicolumn{3}{c}{DeepCAD} & \multicolumn{3}{c}{Fusion 360} & \multicolumn{3}{c}{ABC} \\
\cmidrule(lr){3-5}\cmidrule(lr){6-8}\cmidrule(lr){9-11}
Method & Input & Easy & Med. & Hard & Easy & Med. & Hard & Easy & Med. & Hard \\
\midrule
Cadrille & PC & 1.00 & 0.96 & 0.90 & 1.00 & 0.92 & 0.94 & 0.96 & 0.92 & 0.92 \\
CAD-Recode & PC & 0.96 & 0.96 & 0.90 & 0.94 & 0.94 & 0.92 & 0.94 & 0.88 & 0.88 \\
Ours (Qwen) & PC & 1.00 & 1.00 & 1.00 & 1.00 & 1.00 & 1.00 & 1.00 & 0.98 & 1.00 \\
Ours (Gemini) & PC & 1.00 & 1.00 & 1.00 & 1.00 & 1.00 & 1.00 & 1.00 & 1.00 & 1.00 \\
\midrule
CAD-Reasoner & Solid & 1.00 & 1.00 & 1.00 & 1.00 & 1.00 & 1.00 & 1.00 & 1.00 & 0.98 \\
Ours (Qwen) & Solid & 1.00 & 1.00 & 1.00 & 1.00 & 1.00 & 0.96 & 1.00 & 1.00 & 0.98 \\
Ours (Gemini) & Solid & 1.00 & 1.00 & 1.00 & 1.00 & 1.00 & 1.00 & 1.00 & 1.00 & 1.00 \\
\bottomrule
\end{tabular}%
}
\caption{Valid ratios for the splits in Table~\ref{tab:main-results}.}
\label{tab:valid-output-rates}
\end{table}

\subsection{CAD Function Diversity Analysis}
\label{app:cadquery-operations}

To investigate the diversity of CAD functions supported by different approaches, we analyze the functions used in their generated CAD programs. 
Unlike specialized CAD models, which often rely on a relatively limited set of functions such as extrusion and revolution, training-free agentic frameworks can potentially leverage a broader range of CAD modeling functions. 
We therefore compare the number of distinct CAD functions and their usage distributions across our framework and the baseline models, providing insight into the flexibility and expressiveness of their generated programs.

We compare generated CAD programs for 450 benchmark cases (combining three datasets and three difficulty levels) across three trained baselines (CAD-Recode, cadrille, and CADReasoner) and four configurations of our framework (Gemini and Qwen, each evaluated with B-rep and point cloud inputs).
Note that for our method, we only evaluate the final reconstructed code, omitting all intermediate reconstructions or investigation artifacts. 

We count CadQuery functions and method calls using static code analysis techniques and report three metrics:
\begin{itemize}
    \item \textbf{Unique functions:} The number of distinct CadQuery functions used across all generated programs.
    \item \textbf{Call frequency:} The number of calls to a function divided by the total number of CadQuery function calls.
    \item \textbf{Program coverage:} The number of matched programs containing a function divided by 450, the total number of benchmark cases.
\end{itemize}
For example, if a program contains four calls to \texttt{extrude()}, all four contribute to its call frequency, while the program is counted only once toward its coverage. 
For all methods, we count calls on the same set of cases with parseable predictions across all seven settings.

\begin{figure}[htbp]
\centering
\providecolor{palblue}{HTML}{007AFF}
\begin{tikzpicture}
\begin{axis}[
    xbar, bar width=6pt, bar shift=0pt,
    width=0.71\textwidth, height=3.1cm, scale only axis,
    xmin=0, xmax=103, ymin=-0.6, ymax=6.6, y dir=reverse,
    axis x line*=bottom, axis y line*=left,
    xtick={0,10,20,30,40,50,60,70,80,90,100}, ytick={0,1,2,3,4,5,6},
    yticklabels={{CAD-Recode},{Cadrille},{CAD-Reasoner},{Ours-Gemini (B-rep)},{Ours-Gemini (PC)},{Ours-Qwen (B-rep)},{Ours-Qwen (PC)}},
    tick label style={font=\scriptsize}, label style={font=\small},
    ytick style={draw=none},
    xmajorgrids, grid style={dashed,gray!30},
    xlabel={Number of distinct CadQuery functions},
    nodes near coords, every node near coord/.append style={font=\scriptsize},
]
\addplot[draw=none,fill=gray!55] coordinates {(18,0) (18,1) (18,2)};
\addplot[draw=none,fill=palblue] coordinates {(93,3) (76,4) (95,5) (89,6)};
\end{axis}
\end{tikzpicture}
\caption{Number of distinct CadQuery functions.}
\label{fig:cadquery-api-diversity}
\end{figure}
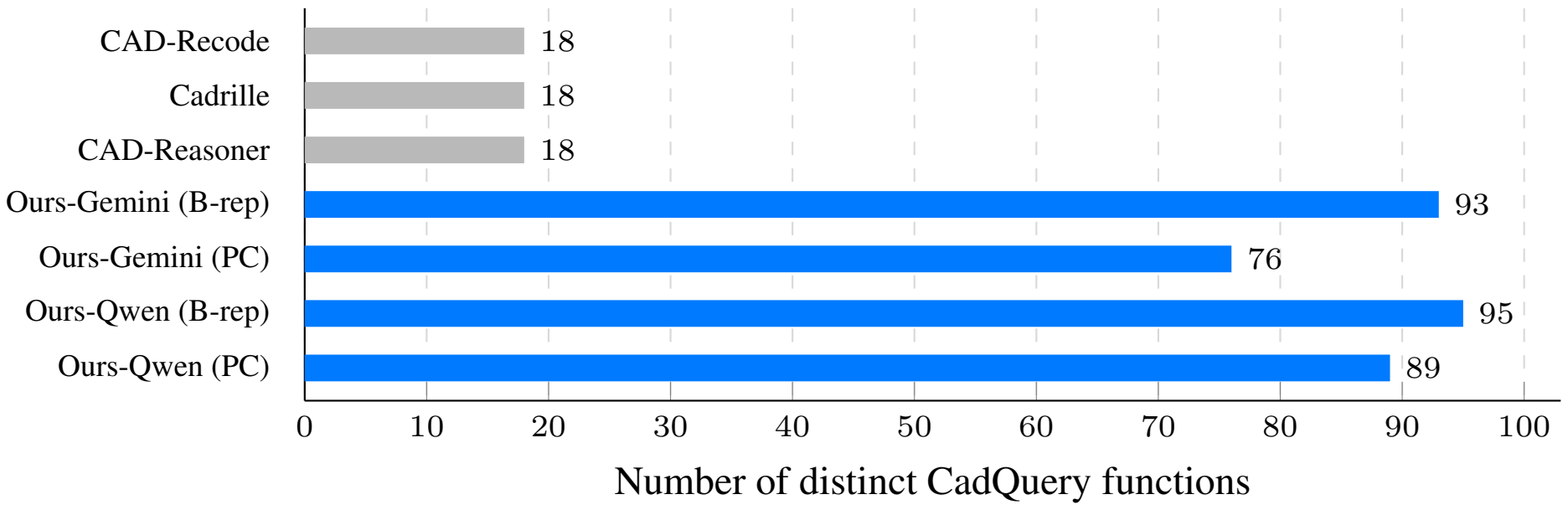

\paragraph{Unique CAD Functions.}
Figure~\ref{fig:cadquery-api-diversity} shows that our framework uses 76--95 distinct CadQuery functions across settings, and the three baselines use the same set of 18 functions. At the per-shape level, the median is 6--7 distinct functions for our framework and 9 for each baseline. The broader range of functions comes from using different CAD functions across cases.

\paragraph{Function Distributions.}
Table~\ref{tab:cadquery-operation-distributions} shows that our framework uses a wider range of CAD functions, including filleting, revolution, and lofting. This pattern holds for both proprietary Gemini and open-source Qwen.

\begin{table}[htbp]
\centering
\begingroup
\providecolor{palblue}{HTML}{007AFF}
\setlength{\tabcolsep}{0pt}
\setlength{\fboxsep}{0pt}
\newcommand{\cadOpName}[1]{\makebox[9.3pt]{\rotatebox{90}{\scriptsize\ttfamily #1}}}
\newcommand{\cadOpCell}[2]{%
    \makebox[9.3pt][c]{%
        \colorbox{palblue!#1!white}{%
            \parbox[c][9pt][c]{9.3pt}{%
                \centering
                \fontsize{3.8}{4.5}\selectfont #2\par
            }%
        }%
    }%
}
\scriptsize
\begin{adjustbox}{max width=\textwidth}
\begin{tabular}{@{}lccccccccccccccccccccccccccccccccccccccccccccccccc@{}}
\toprule
\scriptsize Method & \cadOpName{Workplane} & \cadOpName{sketch} & \cadOpName{extrude} & \cadOpName{finalize} & \cadOpName{assemble} & \cadOpName{segment} & \cadOpName{close} & \cadOpName{union} & \cadOpName{arc} & \cadOpName{circle} & \cadOpName{push} & \cadOpName{workplane} & \cadOpName{rect} & \cadOpName{face} & \cadOpName{reset} & \cadOpName{box} & \cadOpName{cylinder} & \cadOpName{moveTo} & \cadOpName{translate} & \cadOpName{cut} & \cadOpName{lineTo} & \cadOpName{Vector} & \cadOpName{val} & \cadOpName{polyline} & \cadOpName{threePointArc} & \cadOpName{center} & \cadOpName{pushPoints} & \cadOpName{edges} & \cadOpName{faces} & \cadOpName{fillet} & \cadOpName{fuse} & \cadOpName{add} & \cadOpName{makeCompound} & \cadOpName{rotate} & \cadOpName{makeCylinder} & \cadOpName{revolve} & \cadOpName{polygon} & \cadOpName{makeBox} & \cadOpName{BoundingBox} & \cadOpName{makeLoft} & \cadOpName{newObject} & \cadOpName{Volume} & \cadOpName{cutThruAll} & \cadOpName{intersect} & \cadOpName{Plane} & \cadOpName{assembleEdges} & \cadOpName{transformed} & \cadOpName{makeLine} & \cadOpName{radiusArc} \\
\midrule
\multicolumn{50}{@{}l@{}}{\footnotesize (a) Call frequency (\%)} \\
\addlinespace[1pt]
\scriptsize CAD-Recode\hspace{3pt} & \cadOpCell{5.88}{5.9} & \cadOpCell{7.15}{7.1} & \cadOpCell{5.69}{5.7} & \cadOpCell{5.69}{5.7} & \cadOpCell{5.34}{5.3} & \cadOpCell{39.31}{39.3} & \cadOpCell{4.56}{4.6} & \cadOpCell{2.98}{3.0} & \cadOpCell{6.26}{6.3} & \cadOpCell{4.17}{4.2} & \cadOpCell{3.36}{3.4} & \cadOpCell{2.11}{2.1} & \cadOpCell{1.81}{1.8} & \cadOpCell{1.46}{1.5} & \cadOpCell{1.46}{1.5} & \cadOpCell{1.01}{1.0} & \cadOpCell{1.11}{1.1} & \cadOpCell{0.64}{0.6} & \cadOpCell{0}{\textcolor{gray}{0}} & \cadOpCell{0}{\textcolor{gray}{0}} & \cadOpCell{0}{\textcolor{gray}{0}} & \cadOpCell{0}{\textcolor{gray}{0}} & \cadOpCell{0}{\textcolor{gray}{0}} & \cadOpCell{0}{\textcolor{gray}{0}} & \cadOpCell{0}{\textcolor{gray}{0}} & \cadOpCell{0}{\textcolor{gray}{0}} & \cadOpCell{0}{\textcolor{gray}{0}} & \cadOpCell{0}{\textcolor{gray}{0}} & \cadOpCell{0}{\textcolor{gray}{0}} & \cadOpCell{0}{\textcolor{gray}{0}} & \cadOpCell{0}{\textcolor{gray}{0}} & \cadOpCell{0}{\textcolor{gray}{0}} & \cadOpCell{0}{\textcolor{gray}{0}} & \cadOpCell{0}{\textcolor{gray}{0}} & \cadOpCell{0}{\textcolor{gray}{0}} & \cadOpCell{0}{\textcolor{gray}{0}} & \cadOpCell{0}{\textcolor{gray}{0}} & \cadOpCell{0}{\textcolor{gray}{0}} & \cadOpCell{0}{\textcolor{gray}{0}} & \cadOpCell{0}{\textcolor{gray}{0}} & \cadOpCell{0}{\textcolor{gray}{0}} & \cadOpCell{0}{\textcolor{gray}{0}} & \cadOpCell{0}{\textcolor{gray}{0}} & \cadOpCell{0}{\textcolor{gray}{0}} & \cadOpCell{0}{\textcolor{gray}{0}} & \cadOpCell{0}{\textcolor{gray}{0}} & \cadOpCell{0}{\textcolor{gray}{0}} & \cadOpCell{0}{\textcolor{gray}{0}} & \cadOpCell{0}{\textcolor{gray}{0}} \\
\scriptsize Cadrille\hspace{3pt} & \cadOpCell{5.83}{5.8} & \cadOpCell{7.58}{7.6} & \cadOpCell{5.74}{5.7} & \cadOpCell{5.74}{5.7} & \cadOpCell{5.77}{5.8} & \cadOpCell{39.08}{39.1} & \cadOpCell{5.06}{5.1} & \cadOpCell{2.77}{2.8} & \cadOpCell{6.16}{6.2} & \cadOpCell{3.99}{4.0} & \cadOpCell{2.75}{2.8} & \cadOpCell{1.90}{1.9} & \cadOpCell{1.44}{1.4} & \cadOpCell{1.83}{1.8} & \cadOpCell{1.83}{1.8} & \cadOpCell{0.98}{1.0} & \cadOpCell{0.92}{0.9} & \cadOpCell{0.63}{0.6} & \cadOpCell{0}{\textcolor{gray}{0}} & \cadOpCell{0}{\textcolor{gray}{0}} & \cadOpCell{0}{\textcolor{gray}{0}} & \cadOpCell{0}{\textcolor{gray}{0}} & \cadOpCell{0}{\textcolor{gray}{0}} & \cadOpCell{0}{\textcolor{gray}{0}} & \cadOpCell{0}{\textcolor{gray}{0}} & \cadOpCell{0}{\textcolor{gray}{0}} & \cadOpCell{0}{\textcolor{gray}{0}} & \cadOpCell{0}{\textcolor{gray}{0}} & \cadOpCell{0}{\textcolor{gray}{0}} & \cadOpCell{0}{\textcolor{gray}{0}} & \cadOpCell{0}{\textcolor{gray}{0}} & \cadOpCell{0}{\textcolor{gray}{0}} & \cadOpCell{0}{\textcolor{gray}{0}} & \cadOpCell{0}{\textcolor{gray}{0}} & \cadOpCell{0}{\textcolor{gray}{0}} & \cadOpCell{0}{\textcolor{gray}{0}} & \cadOpCell{0}{\textcolor{gray}{0}} & \cadOpCell{0}{\textcolor{gray}{0}} & \cadOpCell{0}{\textcolor{gray}{0}} & \cadOpCell{0}{\textcolor{gray}{0}} & \cadOpCell{0}{\textcolor{gray}{0}} & \cadOpCell{0}{\textcolor{gray}{0}} & \cadOpCell{0}{\textcolor{gray}{0}} & \cadOpCell{0}{\textcolor{gray}{0}} & \cadOpCell{0}{\textcolor{gray}{0}} & \cadOpCell{0}{\textcolor{gray}{0}} & \cadOpCell{0}{\textcolor{gray}{0}} & \cadOpCell{0}{\textcolor{gray}{0}} & \cadOpCell{0}{\textcolor{gray}{0}} \\
\scriptsize CAD-Reasoner\hspace{3pt} & \cadOpCell{6.22}{6.2} & \cadOpCell{7.30}{7.3} & \cadOpCell{5.96}{6.0} & \cadOpCell{5.96}{6.0} & \cadOpCell{5.36}{5.4} & \cadOpCell{28.66}{28.7} & \cadOpCell{4.63}{4.6} & \cadOpCell{3.66}{3.7} & \cadOpCell{8.14}{8.1} & \cadOpCell{6.48}{6.5} & \cadOpCell{7.01}{7.0} & \cadOpCell{2.22}{2.2} & \cadOpCell{2.73}{2.7} & \cadOpCell{1.34}{1.3} & \cadOpCell{1.34}{1.3} & \cadOpCell{1.11}{1.1} & \cadOpCell{1.11}{1.1} & \cadOpCell{0.78}{0.8} & \cadOpCell{0}{\textcolor{gray}{0}} & \cadOpCell{0}{\textcolor{gray}{0}} & \cadOpCell{0}{\textcolor{gray}{0}} & \cadOpCell{0}{\textcolor{gray}{0}} & \cadOpCell{0}{\textcolor{gray}{0}} & \cadOpCell{0}{\textcolor{gray}{0}} & \cadOpCell{0}{\textcolor{gray}{0}} & \cadOpCell{0}{\textcolor{gray}{0}} & \cadOpCell{0}{\textcolor{gray}{0}} & \cadOpCell{0}{\textcolor{gray}{0}} & \cadOpCell{0}{\textcolor{gray}{0}} & \cadOpCell{0}{\textcolor{gray}{0}} & \cadOpCell{0}{\textcolor{gray}{0}} & \cadOpCell{0}{\textcolor{gray}{0}} & \cadOpCell{0}{\textcolor{gray}{0}} & \cadOpCell{0}{\textcolor{gray}{0}} & \cadOpCell{0}{\textcolor{gray}{0}} & \cadOpCell{0}{\textcolor{gray}{0}} & \cadOpCell{0}{\textcolor{gray}{0}} & \cadOpCell{0}{\textcolor{gray}{0}} & \cadOpCell{0}{\textcolor{gray}{0}} & \cadOpCell{0}{\textcolor{gray}{0}} & \cadOpCell{0}{\textcolor{gray}{0}} & \cadOpCell{0}{\textcolor{gray}{0}} & \cadOpCell{0}{\textcolor{gray}{0}} & \cadOpCell{0}{\textcolor{gray}{0}} & \cadOpCell{0}{\textcolor{gray}{0}} & \cadOpCell{0}{\textcolor{gray}{0}} & \cadOpCell{0}{\textcolor{gray}{0}} & \cadOpCell{0}{\textcolor{gray}{0}} & \cadOpCell{0}{\textcolor{gray}{0}} \\
\scriptsize Ours-Gemini (B-rep)\hspace{3pt} & \cadOpCell{16.18}{16.2} & \cadOpCell{0.01}{0.01} & \cadOpCell{11.15}{11.2} & \cadOpCell{0.01}{0.01} & \cadOpCell{0}{\textcolor{gray}{0}} & \cadOpCell{0}{\textcolor{gray}{0}} & \cadOpCell{3.80}{3.8} & \cadOpCell{4.31}{4.3} & \cadOpCell{0}{\textcolor{gray}{0}} & \cadOpCell{7.05}{7.1} & \cadOpCell{0.36}{0.4} & \cadOpCell{4.59}{4.6} & \cadOpCell{2.66}{2.7} & \cadOpCell{0}{\textcolor{gray}{0}} & \cadOpCell{0.17}{0.2} & \cadOpCell{4.05}{4.0} & \cadOpCell{0.61}{0.6} & \cadOpCell{2.54}{2.5} & \cadOpCell{4.45}{4.5} & \cadOpCell{5.52}{5.5} & \cadOpCell{8.17}{8.2} & \cadOpCell{0.93}{0.9} & \cadOpCell{1.44}{1.4} & \cadOpCell{1.88}{1.9} & \cadOpCell{3.23}{3.2} & \cadOpCell{3.43}{3.4} & \cadOpCell{1.59}{1.6} & \cadOpCell{1.69}{1.7} & \cadOpCell{1.23}{1.2} & \cadOpCell{1.26}{1.3} & \cadOpCell{0}{\textcolor{gray}{0}} & \cadOpCell{0.36}{0.4} & \cadOpCell{0.42}{0.4} & \cadOpCell{0.39}{0.4} & \cadOpCell{0.02}{0.02} & \cadOpCell{0.39}{0.4} & \cadOpCell{0.42}{0.4} & \cadOpCell{0}{\textcolor{gray}{0}} & \cadOpCell{0.04}{0.04} & \cadOpCell{0.01}{0.01} & \cadOpCell{0.11}{0.1} & \cadOpCell{0}{\textcolor{gray}{0}} & \cadOpCell{0.26}{0.3} & \cadOpCell{0.20}{0.2} & \cadOpCell{0.16}{0.2} & \cadOpCell{0.07}{0.07} & \cadOpCell{0.39}{0.4} & \cadOpCell{0.11}{0.1} & \cadOpCell{0.52}{0.5} \\
\scriptsize Ours-Gemini (PC)\hspace{3pt} & \cadOpCell{18.58}{18.6} & \cadOpCell{0.01}{0.01} & \cadOpCell{11.18}{11.2} & \cadOpCell{0.01}{0.01} & \cadOpCell{0}{\textcolor{gray}{0}} & \cadOpCell{0}{\textcolor{gray}{0}} & \cadOpCell{3.26}{3.3} & \cadOpCell{5.89}{5.9} & \cadOpCell{0}{\textcolor{gray}{0}} & \cadOpCell{7.23}{7.2} & \cadOpCell{0.38}{0.4} & \cadOpCell{4.36}{4.4} & \cadOpCell{3.11}{3.1} & \cadOpCell{0}{\textcolor{gray}{0}} & \cadOpCell{0.28}{0.3} & \cadOpCell{5.32}{5.3} & \cadOpCell{1.28}{1.3} & \cadOpCell{1.98}{2.0} & \cadOpCell{5.51}{5.5} & \cadOpCell{6.10}{6.1} & \cadOpCell{4.06}{4.1} & \cadOpCell{0.70}{0.7} & \cadOpCell{0.58}{0.6} & \cadOpCell{2.24}{2.2} & \cadOpCell{1.29}{1.3} & \cadOpCell{4.28}{4.3} & \cadOpCell{1.81}{1.8} & \cadOpCell{1.60}{1.6} & \cadOpCell{1.14}{1.1} & \cadOpCell{1.11}{1.1} & \cadOpCell{0.08}{0.08} & \cadOpCell{0.20}{0.2} & \cadOpCell{0.21}{0.2} & \cadOpCell{0.53}{0.5} & \cadOpCell{0.13}{0.1} & \cadOpCell{0.49}{0.5} & \cadOpCell{0.46}{0.5} & \cadOpCell{0.08}{0.08} & \cadOpCell{0}{\textcolor{gray}{0}} & \cadOpCell{0}{\textcolor{gray}{0}} & \cadOpCell{0.04}{0.04} & \cadOpCell{0}{\textcolor{gray}{0}} & \cadOpCell{0.38}{0.4} & \cadOpCell{0.39}{0.4} & \cadOpCell{0.39}{0.4} & \cadOpCell{0.03}{0.03} & \cadOpCell{0.14}{0.1} & \cadOpCell{0.06}{0.06} & \cadOpCell{0.11}{0.1} \\
\scriptsize Ours-Qwen (B-rep)\hspace{3pt} & \cadOpCell{14.90}{14.9} & \cadOpCell{0}{\textcolor{gray}{0}} & \cadOpCell{9.13}{9.1} & \cadOpCell{0}{\textcolor{gray}{0}} & \cadOpCell{0}{\textcolor{gray}{0}} & \cadOpCell{0}{\textcolor{gray}{0}} & \cadOpCell{3.62}{3.6} & \cadOpCell{3.24}{3.2} & \cadOpCell{0}{\textcolor{gray}{0}} & \cadOpCell{5.51}{5.5} & \cadOpCell{0}{\textcolor{gray}{0}} & \cadOpCell{0.18}{0.2} & \cadOpCell{0.52}{0.5} & \cadOpCell{0}{\textcolor{gray}{0}} & \cadOpCell{0}{\textcolor{gray}{0}} & \cadOpCell{4.35}{4.4} & \cadOpCell{0}{\textcolor{gray}{0}} & \cadOpCell{3.86}{3.9} & \cadOpCell{7.63}{7.6} & \cadOpCell{6.74}{6.7} & \cadOpCell{13.35}{13.4} & \cadOpCell{6.21}{6.2} & \cadOpCell{4.04}{4.0} & \cadOpCell{0.27}{0.3} & \cadOpCell{3.67}{3.7} & \cadOpCell{1.50}{1.5} & \cadOpCell{0.02}{0.02} & \cadOpCell{0.57}{0.6} & \cadOpCell{0.19}{0.2} & \cadOpCell{0.62}{0.6} & \cadOpCell{0.98}{1.0} & \cadOpCell{0.60}{0.6} & \cadOpCell{0.38}{0.4} & \cadOpCell{0.30}{0.3} & \cadOpCell{0.74}{0.7} & \cadOpCell{0.23}{0.2} & \cadOpCell{0.18}{0.2} & \cadOpCell{0.48}{0.5} & \cadOpCell{0.28}{0.3} & \cadOpCell{0.21}{0.2} & \cadOpCell{0.32}{0.3} & \cadOpCell{0.43}{0.4} & \cadOpCell{0.05}{0.05} & \cadOpCell{0.04}{0.04} & \cadOpCell{0.02}{0.02} & \cadOpCell{0.33}{0.3} & \cadOpCell{0}{\textcolor{gray}{0}} & \cadOpCell{0.61}{0.6} & \cadOpCell{0}{\textcolor{gray}{0}} \\
\scriptsize Ours-Qwen (PC)\hspace{3pt} & \cadOpCell{16.19}{16.2} & \cadOpCell{0}{\textcolor{gray}{0}} & \cadOpCell{8.39}{8.4} & \cadOpCell{0}{\textcolor{gray}{0}} & \cadOpCell{0}{\textcolor{gray}{0}} & \cadOpCell{0}{\textcolor{gray}{0}} & \cadOpCell{3.26}{3.3} & \cadOpCell{4.72}{4.7} & \cadOpCell{0}{\textcolor{gray}{0}} & \cadOpCell{5.34}{5.3} & \cadOpCell{0}{\textcolor{gray}{0}} & \cadOpCell{0.22}{0.2} & \cadOpCell{0.47}{0.5} & \cadOpCell{0}{\textcolor{gray}{0}} & \cadOpCell{0}{\textcolor{gray}{0}} & \cadOpCell{6.23}{6.2} & \cadOpCell{0.02}{0.02} & \cadOpCell{3.59}{3.6} & \cadOpCell{9.60}{9.6} & \cadOpCell{5.91}{5.9} & \cadOpCell{12.29}{12.3} & \cadOpCell{7.33}{7.3} & \cadOpCell{2.25}{2.3} & \cadOpCell{0.35}{0.3} & \cadOpCell{2.04}{2.0} & \cadOpCell{1.19}{1.2} & \cadOpCell{0.01}{0.01} & \cadOpCell{0.74}{0.7} & \cadOpCell{0.25}{0.2} & \cadOpCell{0.70}{0.7} & \cadOpCell{0.96}{1.0} & \cadOpCell{0.36}{0.4} & \cadOpCell{0.12}{0.1} & \cadOpCell{0.50}{0.5} & \cadOpCell{0.70}{0.7} & \cadOpCell{0.25}{0.2} & \cadOpCell{0.22}{0.2} & \cadOpCell{0.54}{0.5} & \cadOpCell{0.18}{0.2} & \cadOpCell{0.44}{0.4} & \cadOpCell{0.19}{0.2} & \cadOpCell{0.18}{0.2} & \cadOpCell{0.02}{0.02} & \cadOpCell{0.08}{0.08} & \cadOpCell{0.02}{0.02} & \cadOpCell{0.19}{0.2} & \cadOpCell{0.02}{0.02} & \cadOpCell{0.50}{0.5} & \cadOpCell{0}{\textcolor{gray}{0}} \\
\midrule
\multicolumn{50}{@{}l@{}}{\footnotesize (b) Program coverage (\%)} \\
\addlinespace[1pt]
\scriptsize CAD-Recode\hspace{3pt} & \cadOpCell{99.78}{99.8} & \cadOpCell{84.00}{84.0} & \cadOpCell{84.00}{84.0} & \cadOpCell{84.00}{84.0} & \cadOpCell{71.33}{71.3} & \cadOpCell{68.89}{68.9} & \cadOpCell{66.00}{66.0} & \cadOpCell{43.33}{43.3} & \cadOpCell{43.78}{43.8} & \cadOpCell{40.67}{40.7} & \cadOpCell{34.00}{34.0} & \cadOpCell{36.22}{36.2} & \cadOpCell{22.89}{22.9} & \cadOpCell{22.44}{22.4} & \cadOpCell{22.44}{22.4} & \cadOpCell{18.44}{18.4} & \cadOpCell{19.11}{19.1} & \cadOpCell{10.44}{10.4} & \cadOpCell{0}{\textcolor{gray}{0}} & \cadOpCell{0}{\textcolor{gray}{0}} & \cadOpCell{0}{\textcolor{gray}{0}} & \cadOpCell{0}{\textcolor{gray}{0}} & \cadOpCell{0}{\textcolor{gray}{0}} & \cadOpCell{0}{\textcolor{gray}{0}} & \cadOpCell{0}{\textcolor{gray}{0}} & \cadOpCell{0}{\textcolor{gray}{0}} & \cadOpCell{0}{\textcolor{gray}{0}} & \cadOpCell{0}{\textcolor{gray}{0}} & \cadOpCell{0}{\textcolor{gray}{0}} & \cadOpCell{0}{\textcolor{gray}{0}} & \cadOpCell{0}{\textcolor{gray}{0}} & \cadOpCell{0}{\textcolor{gray}{0}} & \cadOpCell{0}{\textcolor{gray}{0}} & \cadOpCell{0}{\textcolor{gray}{0}} & \cadOpCell{0}{\textcolor{gray}{0}} & \cadOpCell{0}{\textcolor{gray}{0}} & \cadOpCell{0}{\textcolor{gray}{0}} & \cadOpCell{0}{\textcolor{gray}{0}} & \cadOpCell{0}{\textcolor{gray}{0}} & \cadOpCell{0}{\textcolor{gray}{0}} & \cadOpCell{0}{\textcolor{gray}{0}} & \cadOpCell{0}{\textcolor{gray}{0}} & \cadOpCell{0}{\textcolor{gray}{0}} & \cadOpCell{0}{\textcolor{gray}{0}} & \cadOpCell{0}{\textcolor{gray}{0}} & \cadOpCell{0}{\textcolor{gray}{0}} & \cadOpCell{0}{\textcolor{gray}{0}} & \cadOpCell{0}{\textcolor{gray}{0}} & \cadOpCell{0}{\textcolor{gray}{0}} \\
\scriptsize Cadrille\hspace{3pt} & \cadOpCell{99.78}{99.8} & \cadOpCell{84.22}{84.2} & \cadOpCell{84.00}{84.0} & \cadOpCell{84.00}{84.0} & \cadOpCell{70.89}{70.9} & \cadOpCell{70.22}{70.2} & \cadOpCell{67.33}{67.3} & \cadOpCell{40.44}{40.4} & \cadOpCell{42.00}{42.0} & \cadOpCell{39.56}{39.6} & \cadOpCell{29.78}{29.8} & \cadOpCell{33.56}{33.6} & \cadOpCell{19.78}{19.8} & \cadOpCell{23.56}{23.6} & \cadOpCell{23.56}{23.6} & \cadOpCell{17.56}{17.6} & \cadOpCell{16.44}{16.4} & \cadOpCell{10.89}{10.9} & \cadOpCell{0}{\textcolor{gray}{0}} & \cadOpCell{0}{\textcolor{gray}{0}} & \cadOpCell{0}{\textcolor{gray}{0}} & \cadOpCell{0}{\textcolor{gray}{0}} & \cadOpCell{0}{\textcolor{gray}{0}} & \cadOpCell{0}{\textcolor{gray}{0}} & \cadOpCell{0}{\textcolor{gray}{0}} & \cadOpCell{0}{\textcolor{gray}{0}} & \cadOpCell{0}{\textcolor{gray}{0}} & \cadOpCell{0}{\textcolor{gray}{0}} & \cadOpCell{0}{\textcolor{gray}{0}} & \cadOpCell{0}{\textcolor{gray}{0}} & \cadOpCell{0}{\textcolor{gray}{0}} & \cadOpCell{0}{\textcolor{gray}{0}} & \cadOpCell{0}{\textcolor{gray}{0}} & \cadOpCell{0}{\textcolor{gray}{0}} & \cadOpCell{0}{\textcolor{gray}{0}} & \cadOpCell{0}{\textcolor{gray}{0}} & \cadOpCell{0}{\textcolor{gray}{0}} & \cadOpCell{0}{\textcolor{gray}{0}} & \cadOpCell{0}{\textcolor{gray}{0}} & \cadOpCell{0}{\textcolor{gray}{0}} & \cadOpCell{0}{\textcolor{gray}{0}} & \cadOpCell{0}{\textcolor{gray}{0}} & \cadOpCell{0}{\textcolor{gray}{0}} & \cadOpCell{0}{\textcolor{gray}{0}} & \cadOpCell{0}{\textcolor{gray}{0}} & \cadOpCell{0}{\textcolor{gray}{0}} & \cadOpCell{0}{\textcolor{gray}{0}} & \cadOpCell{0}{\textcolor{gray}{0}} & \cadOpCell{0}{\textcolor{gray}{0}} \\
\scriptsize CAD-Reasoner\hspace{3pt} & \cadOpCell{99.78}{99.8} & \cadOpCell{82.44}{82.4} & \cadOpCell{82.44}{82.4} & \cadOpCell{82.44}{82.4} & \cadOpCell{67.78}{67.8} & \cadOpCell{66.67}{66.7} & \cadOpCell{62.22}{62.2} & \cadOpCell{47.11}{47.1} & \cadOpCell{45.56}{45.6} & \cadOpCell{41.78}{41.8} & \cadOpCell{40.67}{40.7} & \cadOpCell{35.56}{35.6} & \cadOpCell{28.00}{28.0} & \cadOpCell{14.89}{14.9} & \cadOpCell{14.89}{14.9} & \cadOpCell{20.89}{20.9} & \cadOpCell{16.22}{16.2} & \cadOpCell{11.56}{11.6} & \cadOpCell{0}{\textcolor{gray}{0}} & \cadOpCell{0}{\textcolor{gray}{0}} & \cadOpCell{0}{\textcolor{gray}{0}} & \cadOpCell{0}{\textcolor{gray}{0}} & \cadOpCell{0}{\textcolor{gray}{0}} & \cadOpCell{0}{\textcolor{gray}{0}} & \cadOpCell{0}{\textcolor{gray}{0}} & \cadOpCell{0}{\textcolor{gray}{0}} & \cadOpCell{0}{\textcolor{gray}{0}} & \cadOpCell{0}{\textcolor{gray}{0}} & \cadOpCell{0}{\textcolor{gray}{0}} & \cadOpCell{0}{\textcolor{gray}{0}} & \cadOpCell{0}{\textcolor{gray}{0}} & \cadOpCell{0}{\textcolor{gray}{0}} & \cadOpCell{0}{\textcolor{gray}{0}} & \cadOpCell{0}{\textcolor{gray}{0}} & \cadOpCell{0}{\textcolor{gray}{0}} & \cadOpCell{0}{\textcolor{gray}{0}} & \cadOpCell{0}{\textcolor{gray}{0}} & \cadOpCell{0}{\textcolor{gray}{0}} & \cadOpCell{0}{\textcolor{gray}{0}} & \cadOpCell{0}{\textcolor{gray}{0}} & \cadOpCell{0}{\textcolor{gray}{0}} & \cadOpCell{0}{\textcolor{gray}{0}} & \cadOpCell{0}{\textcolor{gray}{0}} & \cadOpCell{0}{\textcolor{gray}{0}} & \cadOpCell{0}{\textcolor{gray}{0}} & \cadOpCell{0}{\textcolor{gray}{0}} & \cadOpCell{0}{\textcolor{gray}{0}} & \cadOpCell{0}{\textcolor{gray}{0}} & \cadOpCell{0}{\textcolor{gray}{0}} \\
\scriptsize Ours-Gemini (B-rep)\hspace{3pt} & \cadOpCell{99.56}{99.6} & \cadOpCell{0.22}{0.2} & \cadOpCell{75.56}{75.6} & \cadOpCell{0.22}{0.2} & \cadOpCell{0}{\textcolor{gray}{0}} & \cadOpCell{0}{\textcolor{gray}{0}} & \cadOpCell{40.00}{40.0} & \cadOpCell{32.22}{32.2} & \cadOpCell{0}{\textcolor{gray}{0}} & \cadOpCell{48.44}{48.4} & \cadOpCell{2.67}{2.7} & \cadOpCell{32.89}{32.9} & \cadOpCell{23.56}{23.6} & \cadOpCell{0}{\textcolor{gray}{0}} & \cadOpCell{1.33}{1.3} & \cadOpCell{33.33}{33.3} & \cadOpCell{4.89}{4.9} & \cadOpCell{19.11}{19.1} & \cadOpCell{34.67}{34.7} & \cadOpCell{38.22}{38.2} & \cadOpCell{17.56}{17.6} & \cadOpCell{3.78}{3.8} & \cadOpCell{9.33}{9.3} & \cadOpCell{24.22}{24.2} & \cadOpCell{13.33}{13.3} & \cadOpCell{22.89}{22.9} & \cadOpCell{16.67}{16.7} & \cadOpCell{14.89}{14.9} & \cadOpCell{14.00}{14.0} & \cadOpCell{13.78}{13.8} & \cadOpCell{0}{\textcolor{gray}{0}} & \cadOpCell{3.33}{3.3} & \cadOpCell{7.56}{7.6} & \cadOpCell{4.67}{4.7} & \cadOpCell{0.22}{0.2} & \cadOpCell{4.67}{4.7} & \cadOpCell{5.56}{5.6} & \cadOpCell{0}{\textcolor{gray}{0}} & \cadOpCell{0.44}{0.4} & \cadOpCell{0.22}{0.2} & \cadOpCell{0.89}{0.9} & \cadOpCell{0}{\textcolor{gray}{0}} & \cadOpCell{4.00}{4.0} & \cadOpCell{2.67}{2.7} & \cadOpCell{2.22}{2.2} & \cadOpCell{1.33}{1.3} & \cadOpCell{3.56}{3.6} & \cadOpCell{1.11}{1.1} & \cadOpCell{2.22}{2.2} \\
\scriptsize Ours-Gemini (PC)\hspace{3pt} & \cadOpCell{99.56}{99.6} & \cadOpCell{0.22}{0.2} & \cadOpCell{69.11}{69.1} & \cadOpCell{0.22}{0.2} & \cadOpCell{0}{\textcolor{gray}{0}} & \cadOpCell{0}{\textcolor{gray}{0}} & \cadOpCell{38.00}{38.0} & \cadOpCell{34.00}{34.0} & \cadOpCell{0}{\textcolor{gray}{0}} & \cadOpCell{44.00}{44.0} & \cadOpCell{1.78}{1.8} & \cadOpCell{31.56}{31.6} & \cadOpCell{22.44}{22.4} & \cadOpCell{0}{\textcolor{gray}{0}} & \cadOpCell{0.89}{0.9} & \cadOpCell{37.56}{37.6} & \cadOpCell{8.44}{8.4} & \cadOpCell{14.89}{14.9} & \cadOpCell{36.89}{36.9} & \cadOpCell{39.56}{39.6} & \cadOpCell{12.67}{12.7} & \cadOpCell{2.44}{2.4} & \cadOpCell{3.33}{3.3} & \cadOpCell{25.56}{25.6} & \cadOpCell{8.89}{8.9} & \cadOpCell{20.89}{20.9} & \cadOpCell{16.67}{16.7} & \cadOpCell{14.89}{14.9} & \cadOpCell{12.89}{12.9} & \cadOpCell{12.22}{12.2} & \cadOpCell{0.22}{0.2} & \cadOpCell{2.22}{2.2} & \cadOpCell{3.33}{3.3} & \cadOpCell{5.33}{5.3} & \cadOpCell{0.89}{0.9} & \cadOpCell{6.00}{6.0} & \cadOpCell{5.33}{5.3} & \cadOpCell{0.22}{0.2} & \cadOpCell{0}{\textcolor{gray}{0}} & \cadOpCell{0}{\textcolor{gray}{0}} & \cadOpCell{0.44}{0.4} & \cadOpCell{0}{\textcolor{gray}{0}} & \cadOpCell{4.22}{4.2} & \cadOpCell{4.22}{4.2} & \cadOpCell{4.00}{4.0} & \cadOpCell{0.44}{0.4} & \cadOpCell{2.22}{2.2} & \cadOpCell{0.22}{0.2} & \cadOpCell{0.89}{0.9} \\
\scriptsize Ours-Qwen (B-rep)\hspace{3pt} & \cadOpCell{94.22}{94.2} & \cadOpCell{0}{\textcolor{gray}{0}} & \cadOpCell{70.89}{70.9} & \cadOpCell{0}{\textcolor{gray}{0}} & \cadOpCell{0}{\textcolor{gray}{0}} & \cadOpCell{0}{\textcolor{gray}{0}} & \cadOpCell{47.11}{47.1} & \cadOpCell{31.78}{31.8} & \cadOpCell{0}{\textcolor{gray}{0}} & \cadOpCell{47.56}{47.6} & \cadOpCell{0}{\textcolor{gray}{0}} & \cadOpCell{2.44}{2.4} & \cadOpCell{6.89}{6.9} & \cadOpCell{0}{\textcolor{gray}{0}} & \cadOpCell{0}{\textcolor{gray}{0}} & \cadOpCell{42.44}{42.4} & \cadOpCell{0}{\textcolor{gray}{0}} & \cadOpCell{44.22}{44.2} & \cadOpCell{59.78}{59.8} & \cadOpCell{56.89}{56.9} & \cadOpCell{42.22}{42.2} & \cadOpCell{27.78}{27.8} & \cadOpCell{28.67}{28.7} & \cadOpCell{3.56}{3.6} & \cadOpCell{24.00}{24.0} & \cadOpCell{14.89}{14.9} & \cadOpCell{0.44}{0.4} & \cadOpCell{8.67}{8.7} & \cadOpCell{3.33}{3.3} & \cadOpCell{9.78}{9.8} & \cadOpCell{10.22}{10.2} & \cadOpCell{8.67}{8.7} & \cadOpCell{8.22}{8.2} & \cadOpCell{4.89}{4.9} & \cadOpCell{6.44}{6.4} & \cadOpCell{3.78}{3.8} & \cadOpCell{3.56}{3.6} & \cadOpCell{4.44}{4.4} & \cadOpCell{4.67}{4.7} & \cadOpCell{2.89}{2.9} & \cadOpCell{4.44}{4.4} & \cadOpCell{4.22}{4.2} & \cadOpCell{0.89}{0.9} & \cadOpCell{0.44}{0.4} & \cadOpCell{0.44}{0.4} & \cadOpCell{4.00}{4.0} & \cadOpCell{0}{\textcolor{gray}{0}} & \cadOpCell{3.11}{3.1} & \cadOpCell{0}{\textcolor{gray}{0}} \\
\scriptsize Ours-Qwen (PC)\hspace{3pt} & \cadOpCell{94.89}{94.9} & \cadOpCell{0}{\textcolor{gray}{0}} & \cadOpCell{65.78}{65.8} & \cadOpCell{0}{\textcolor{gray}{0}} & \cadOpCell{0}{\textcolor{gray}{0}} & \cadOpCell{0}{\textcolor{gray}{0}} & \cadOpCell{40.67}{40.7} & \cadOpCell{36.44}{36.4} & \cadOpCell{0}{\textcolor{gray}{0}} & \cadOpCell{45.56}{45.6} & \cadOpCell{0}{\textcolor{gray}{0}} & \cadOpCell{2.44}{2.4} & \cadOpCell{6.22}{6.2} & \cadOpCell{0}{\textcolor{gray}{0}} & \cadOpCell{0}{\textcolor{gray}{0}} & \cadOpCell{47.78}{47.8} & \cadOpCell{0.22}{0.2} & \cadOpCell{36.67}{36.7} & \cadOpCell{64.44}{64.4} & \cadOpCell{57.33}{57.3} & \cadOpCell{34.67}{34.7} & \cadOpCell{29.56}{29.6} & \cadOpCell{16.22}{16.2} & \cadOpCell{4.44}{4.4} & \cadOpCell{16.89}{16.9} & \cadOpCell{10.44}{10.4} & \cadOpCell{0.22}{0.2} & \cadOpCell{9.56}{9.6} & \cadOpCell{2.89}{2.9} & \cadOpCell{10.00}{10.0} & \cadOpCell{6.67}{6.7} & \cadOpCell{4.89}{4.9} & \cadOpCell{2.44}{2.4} & \cadOpCell{6.67}{6.7} & \cadOpCell{6.22}{6.2} & \cadOpCell{3.56}{3.6} & \cadOpCell{3.11}{3.1} & \cadOpCell{4.89}{4.9} & \cadOpCell{3.11}{3.1} & \cadOpCell{4.44}{4.4} & \cadOpCell{3.11}{3.1} & \cadOpCell{1.56}{1.6} & \cadOpCell{0.44}{0.4} & \cadOpCell{0.89}{0.9} & \cadOpCell{0.44}{0.4} & \cadOpCell{3.11}{3.1} & \cadOpCell{0.22}{0.2} & \cadOpCell{3.11}{3.1} & \cadOpCell{0}{\textcolor{gray}{0}} \\
\bottomrule
\end{tabular}
\end{adjustbox}
\endgroup
\caption{Distribution of CadQuery functions calls. Call frequency is the percentage of all CadQuery function calls, including repeated calls. Program coverage is the percentage of programs containing the function. For each setting, we select the most frequent functions that together account for at least 95\% of its calls and report the union across settings.}
\label{tab:cadquery-operation-distributions}
\end{table}

\clearpage
\subsection{Tool Usage Analysis}
\label{app:tool-usage}
We analyze tool use by the investigator and verifier in our main experiments, focusing on code execution, rendering, and global statistics. For each tool and agent, we count calls over the full reconstruction run and report the median across shapes in each split.

Figure~\ref{fig:tool-usage} shows that both agents make more code inspection calls with point-cloud inputs for both Gemini and Qwen. Qwen requests more renderings than Gemini, with the largest differences during verification on Hard cases. 
The investigator typically queries global statistics once or twice per run. 
Code inspection generally dominates tool usage, particularly on harder cases, and its removal leads to the largest IoU drop in our ablation study Table~\ref{tab:ablation}.
\begin{figure}[H]
\centering
\begingroup
\providecolor{palblue}{HTML}{007AFF}
\setlength{\tabcolsep}{0pt}
\setlength{\fboxsep}{0pt}
\newcommand{\toolUsageCell}[2]{\cellcolor{palblue!#1!white}\makebox[34pt]{\rule[-2pt]{0pt}{10pt}\scriptsize #2}}
\footnotesize
\begin{adjustbox}{max width=\linewidth}
\begin{tabular}{@{}l*{9}{c}@{}}
\toprule
 & \multicolumn{3}{c}{DeepCAD} & \multicolumn{3}{c}{Fusion 360} & \multicolumn{3}{c}{ABC} \\
\cmidrule(lr){2-4}\cmidrule(lr){5-7}\cmidrule(lr){8-10}
Setting & Easy & Medium & Hard & Easy & Medium & Hard & Easy & Medium & Hard \\
\midrule
\multicolumn{10}{@{}l}{\textit{Code execution}} \\
Ours-Gemini (B-rep)\hspace{4pt} & \toolUsageCell{9}{2\,/\,0} & \toolUsageCell{14}{5.5\,/\,0} & \toolUsageCell{26}{13\,/\,5} & \toolUsageCell{10}{2.5\,/\,0} & \toolUsageCell{18}{7\,/\,2} & \toolUsageCell{29}{13\,/\,9.5} & \toolUsageCell{10}{3\,/\,0} & \toolUsageCell{20}{10.5\,/\,0} & \toolUsageCell{39}{22\,/\,19} \\
Ours-Gemini (PC)\hspace{4pt} & \toolUsageCell{15}{4\,/\,2} & \toolUsageCell{26}{10\,/\,9} & \toolUsageCell{38}{21\,/\,19.5} & \toolUsageCell{17}{4.5\,/\,3} & \toolUsageCell{32}{17.5\,/\,11} & \toolUsageCell{73}{43\,/\,102.5} & \toolUsageCell{21}{9.5\,/\,3} & \toolUsageCell{43}{19.5\,/\,31} & \toolUsageCell{70}{38.5\,/\,96.5} \\
Ours-Qwen (B-rep)\hspace{4pt} & \toolUsageCell{12}{4\,/\,0} & \toolUsageCell{23}{9\,/\,5} & \toolUsageCell{49}{15.5\,/\,51} & \toolUsageCell{14}{5\,/\,0} & \toolUsageCell{29}{15\,/\,8} & \toolUsageCell{74}{20\,/\,131.5} & \toolUsageCell{14}{5.5\,/\,0} & \toolUsageCell{51}{16\,/\,56.5} & \toolUsageCell{83}{20\,/\,169} \\
Ours-Qwen (PC)\hspace{4pt} & \toolUsageCell{21}{8\,/\,3.5} & \toolUsageCell{28}{15\,/\,7} & \toolUsageCell{57}{23.5\,/\,66} & \toolUsageCell{22}{10\,/\,3} & \toolUsageCell{53}{28.5\,/\,47} & \toolUsageCell{86}{26.5\,/\,177.5} & \toolUsageCell{26}{13\,/\,6} & \toolUsageCell{76}{25.5\,/\,134.5} & \toolUsageCell{90}{26.5\,/\,195} \\
\addlinespace[3pt]
\multicolumn{10}{@{}l}{\textit{Renderer}} \\
Ours-Gemini (B-rep)\hspace{4pt} & \toolUsageCell{16}{3\,/\,0} & \toolUsageCell{16}{3\,/\,0} & \toolUsageCell{16}{3\,/\,0} & \toolUsageCell{16}{3\,/\,0} & \toolUsageCell{16}{3\,/\,0} & \toolUsageCell{16}{3\,/\,0} & \toolUsageCell{16}{3\,/\,0} & \toolUsageCell{16}{3\,/\,0} & \toolUsageCell{16}{3\,/\,0} \\
Ours-Gemini (PC)\hspace{4pt} & \toolUsageCell{16}{3\,/\,0} & \toolUsageCell{16}{3\,/\,0} & \toolUsageCell{18}{3\,/\,1} & \toolUsageCell{16}{3\,/\,0} & \toolUsageCell{16}{3\,/\,0} & \toolUsageCell{21}{3\,/\,2.5} & \toolUsageCell{16}{3\,/\,0} & \toolUsageCell{18}{3\,/\,1} & \toolUsageCell{20}{3\,/\,2} \\
Ours-Qwen (B-rep)\hspace{4pt} & \toolUsageCell{20}{5\,/\,0} & \toolUsageCell{29}{8\,/\,2} & \toolUsageCell{50}{11.5\,/\,18} & \toolUsageCell{20}{5\,/\,0} & \toolUsageCell{33}{10\,/\,3} & \toolUsageCell{73}{15\,/\,48} & \toolUsageCell{22}{6\,/\,0} & \toolUsageCell{51}{12\,/\,18.5} & \toolUsageCell{82}{13\,/\,67.5} \\
Ours-Qwen (PC)\hspace{4pt} & \toolUsageCell{32}{9\,/\,3} & \toolUsageCell{35}{10\,/\,5} & \toolUsageCell{62}{14\,/\,32.5} & \toolUsageCell{32}{9\,/\,3.5} & \toolUsageCell{57}{14.5\,/\,24.5} & \toolUsageCell{90}{15\,/\,80.5} & \toolUsageCell{37}{11\,/\,5} & \toolUsageCell{76}{14\,/\,54.5} & \toolUsageCell{90}{13\,/\,83.5} \\
\addlinespace[3pt]
\multicolumn{10}{@{}l}{\textit{Global statistics}} \\
Ours-Gemini (B-rep)\hspace{4pt} & \toolUsageCell{21}{1\,/\,1} & \toolUsageCell{21}{1\,/\,1} & \toolUsageCell{26}{1\,/\,2} & \toolUsageCell{21}{1\,/\,1} & \toolUsageCell{26}{1\,/\,2} & \toolUsageCell{26}{1\,/\,2} & \toolUsageCell{21}{1\,/\,1} & \toolUsageCell{26}{1\,/\,2} & \toolUsageCell{26}{1\,/\,2} \\
Ours-Gemini (PC)\hspace{4pt} & \toolUsageCell{21}{1\,/\,1} & \toolUsageCell{26}{1\,/\,2} & \toolUsageCell{26}{1\,/\,2} & \toolUsageCell{21}{1\,/\,1} & \toolUsageCell{26}{1\,/\,2} & \toolUsageCell{40}{1\,/\,6} & \toolUsageCell{21}{1\,/\,1} & \toolUsageCell{26}{1\,/\,2} & \toolUsageCell{37}{1\,/\,5} \\
Ours-Qwen (B-rep)\hspace{4pt} & \toolUsageCell{21}{1\,/\,1} & \toolUsageCell{34}{2\,/\,3} & \toolUsageCell{54}{2\,/\,11} & \toolUsageCell{26}{1\,/\,2} & \toolUsageCell{34}{2\,/\,3} & \toolUsageCell{67}{2\,/\,18} & \toolUsageCell{30}{2\,/\,2} & \toolUsageCell{55}{2\,/\,11.5} & \toolUsageCell{86}{2\,/\,30.5} \\
Ours-Qwen (PC)\hspace{4pt} & \toolUsageCell{32}{2\,/\,2.5} & \toolUsageCell{34}{2\,/\,3} & \toolUsageCell{60}{2\,/\,14} & \toolUsageCell{34}{2\,/\,3} & \toolUsageCell{54}{2\,/\,11} & \toolUsageCell{88}{2\,/\,32.5} & \toolUsageCell{32}{2\,/\,2.5} & \toolUsageCell{88}{3\,/\,31.5} & \toolUsageCell{90}{2\,/\,34} \\
\bottomrule
\end{tabular}
\end{adjustbox}
\endgroup
\caption{Median tool calls per run in the main experiments. Each cell shows investigator / verifier numbers. }
\label{fig:tool-usage}
\end{figure}

\clearpage
\subsection{Additional Case Studies on the Investigation Processes}
\label{app:internal-geometry}

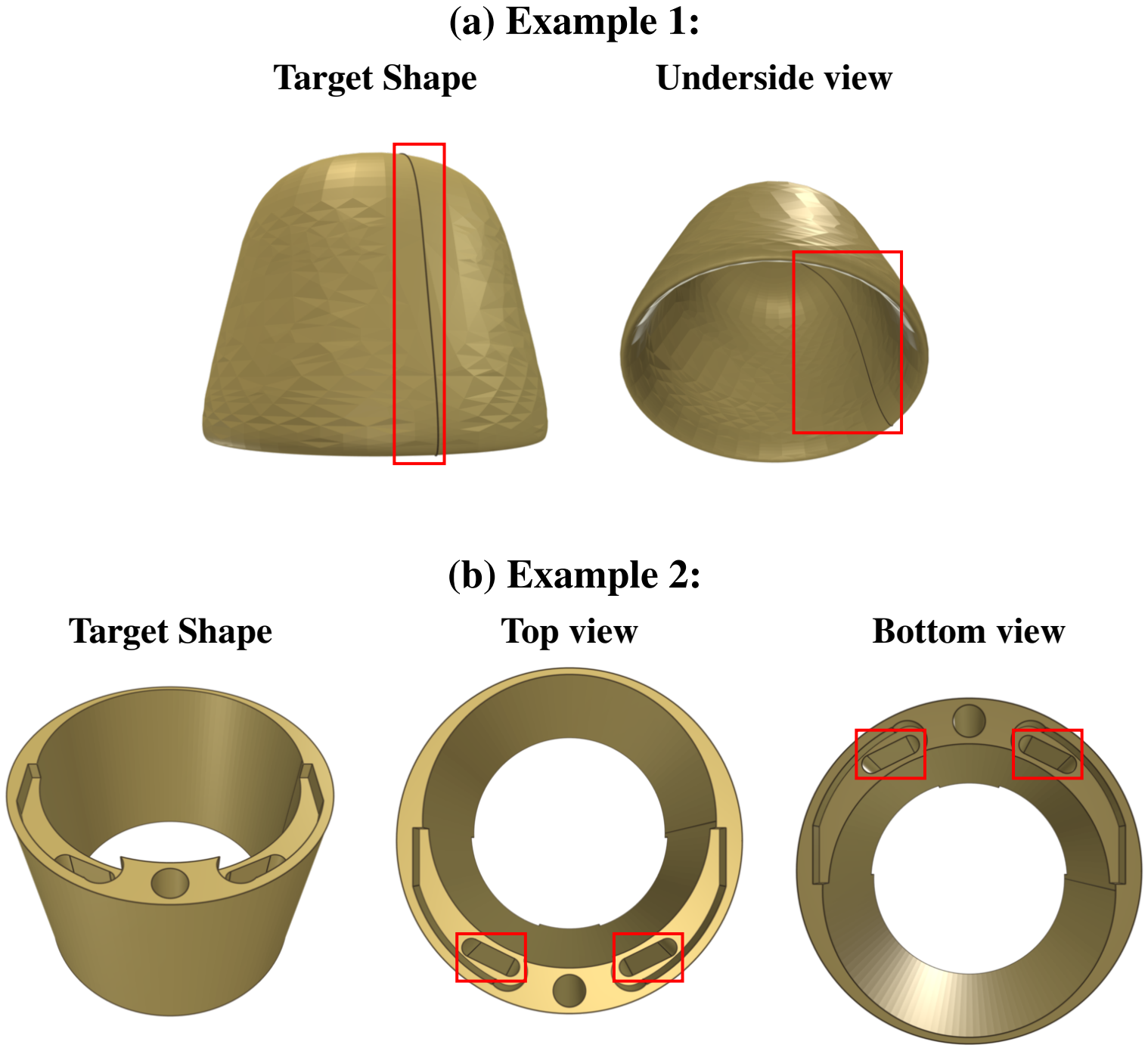
\begin{figure}[H]
\centering
\setlength{\tabcolsep}{2pt}
\newcommand{\geometryview}[2]{%
  \begin{tikzpicture}[baseline=(panel.south)]
    \node[anchor=south west, inner sep=0] (panel) at (0,0)
      {\includegraphics[width=0.24\linewidth]{figures/data/internal_geometry/#1.png}};
    \begin{scope}[x={(panel.south east)}, y={(panel.north west)},
                  feature box/.style={draw=red, line width=0.75pt}]
      #2
    \end{scope}
  \end{tikzpicture}%
}
{\normalsize\textbf{(a) Example 1:}}\par\smallskip
\begin{tabular}{cc}
\small\textbf{Target Shape} & \small\textbf{Underside view} \\[2pt]
\geometryview{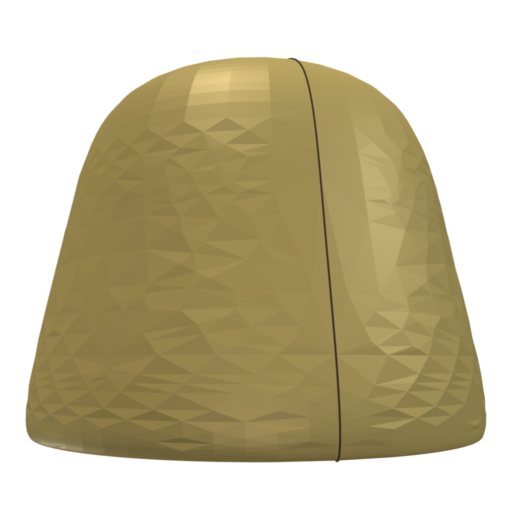}{\draw[feature box] (0.55,0.08) rectangle (0.68,0.91);} &
\geometryview{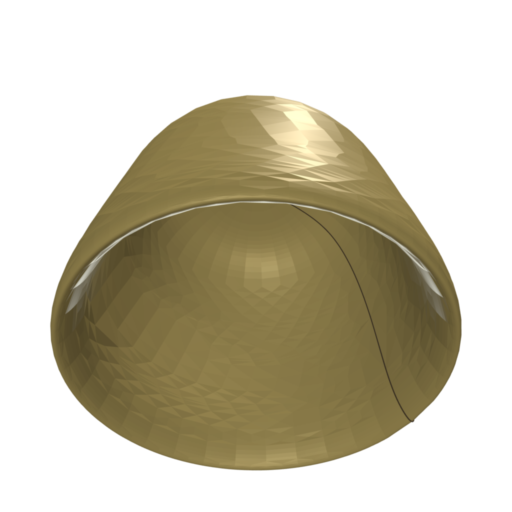}{\draw[feature box] (0.55,0.16) rectangle (0.83,0.63);}
\end{tabular}
\par\bigskip
{\normalsize\textbf{(b) Example 2:}}\par\smallskip
\begin{tabular}{ccc}
\small\textbf{Target Shape} & \small\textbf{Top view} & \small\textbf{Bottom view} \\[2pt]
\geometryview{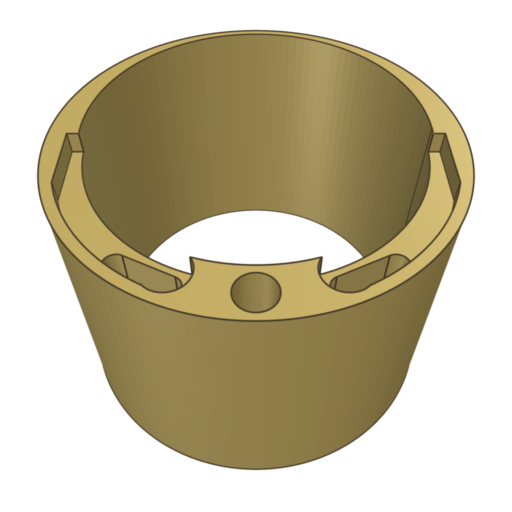}{} &
\geometryview{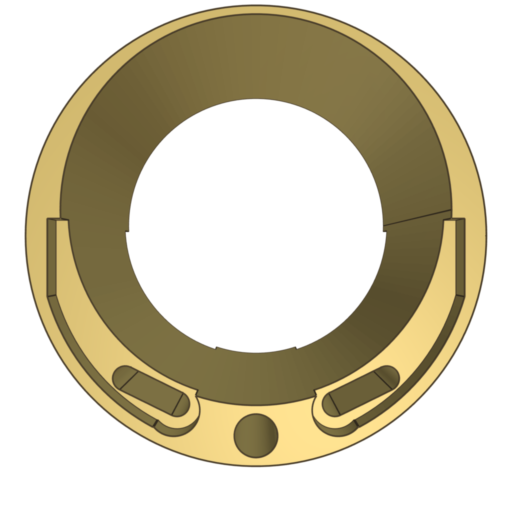}{%
  \draw[feature box] (0.207,0.174) rectangle (0.385,0.297);
  \draw[feature box] (0.615,0.174) rectangle (0.793,0.297);} &
\geometryview{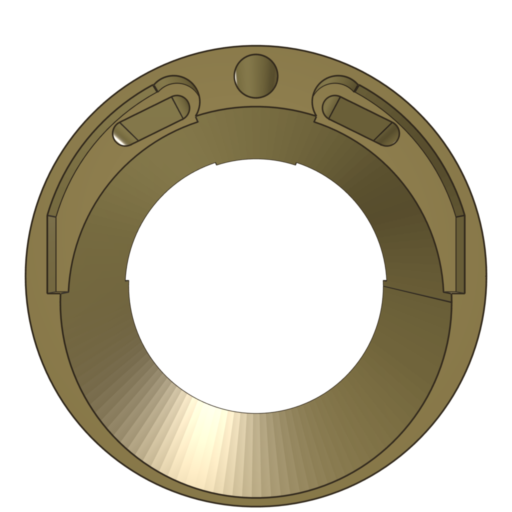}{%
  \draw[feature box] (0.207,0.701) rectangle (0.385,0.826);
  \draw[feature box] (0.615,0.701) rectangle (0.793,0.826);}
\end{tabular}
\caption{Views of the target shapes rendered by the investigator. (a) The red boxes mark the B-spline edge on the exterior and interior surfaces. The investigator samples from the target curve to recover the inner profile. (b) The red boxes mark the two slot openings at each end. From the images it is not obvious whether the two slots are connected. 
The investigator used the B-rep to identify the slot walls that span the distance between the openings.}
\label{fig:internal-geometry}
\end{figure}

In this section, we look closely at two Gemini reconstruction runs with B-rep input to better understand how the agent identifies and reasons about geometric structures, particularly when the shapes contain internal structures that are not immediately apparent from their external appearance (Figure~\ref{fig:internal-geometry}).

\paragraph{Example 1:}
In this example, the target shape is from the ABC dataset, which depicts a bell-shape object that is hollow inside.
Instead of starting with rendering, the investigator first performs programmatic inspection and discovers that the shape is formed by revolving a profile around the Z-axis.
It then samples points along a B-spline curve (shown in black on the surface) and notices that the curve starts from the top and extends down to the bottom. 
However, rather than ending there, it turns inward and extends upward, eventually reaching the center near the top.
This observation allows the investigator to recognize that the shape has a hollow interior.
Afterward, it uses rendering to further verify this finding.
This example demonstrates that the \textbf{investigator finds out that the shape is hollow inside instead solid through programmatic inspection rather than rendering.}  
For this example, the system ultimately achieves an IoU of 0.999. 
 
\paragraph{Example 2:}
In this example, the target is a cylindrical part from the Fusion 360 dataset with two slots that run through its wall.
\textbf{The investigator used code to check the walls inside the part and found that each slot's walls extend from the bottom pocket to the top pocket. 
This led it to infer that the openings are connected.}
Notably, none of the images rendered during the reconstruction process clearly shows that these holes go all the way through. 
This suggests that the investigator relies on programmatic inspection, rather than visual observation alone, to understand the internal structure.
For this example, the system achieves an IoU of 0.991 in the end.

\clearpage
\subsection{Failure Cases with Point-Cloud Input}
\label{app:point-cloud-failures}

\begin{figure}[H]
\centering
\setlength{\tabcolsep}{2pt}
\begin{tabular}{cccc}
\small\textbf{Point cloud} & \small\textbf{Qwen reconstruction} &
\small\textbf{Gemini reconstruction} & \small\textbf{Ground truth} \\[2pt]
\includegraphics[width=0.23\linewidth]{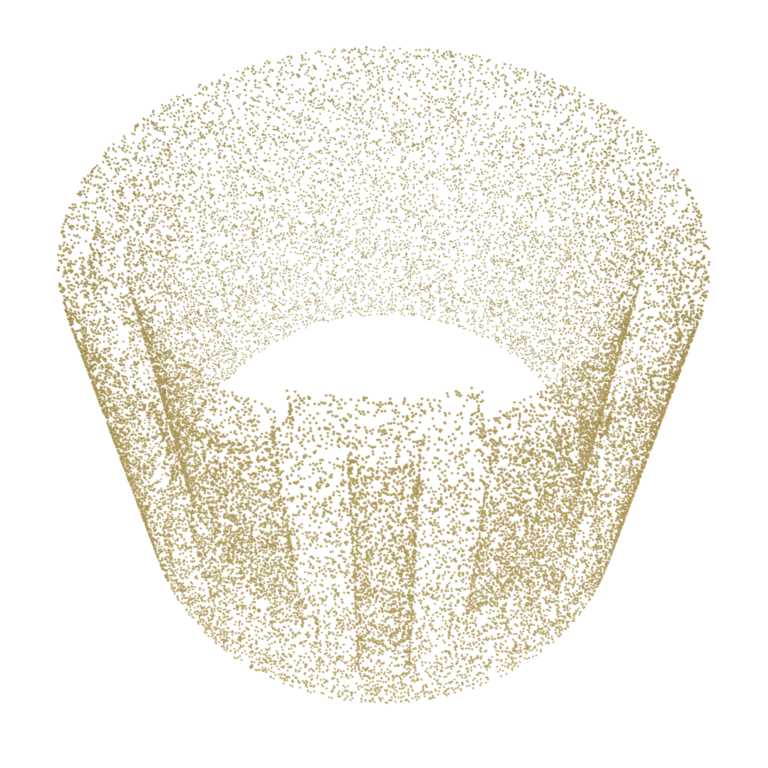} &
\includegraphics[width=0.23\linewidth]{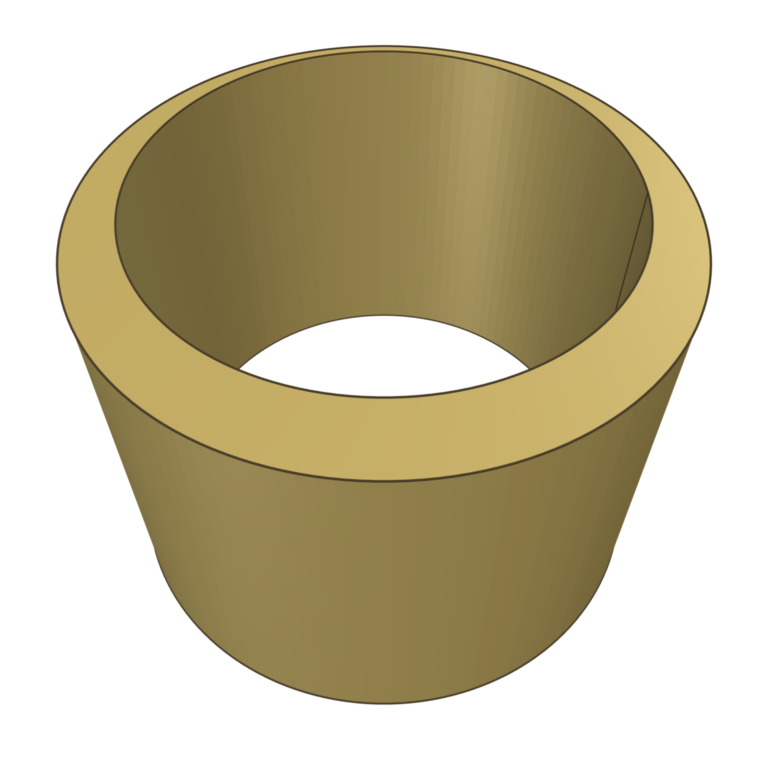} &
\includegraphics[width=0.23\linewidth]{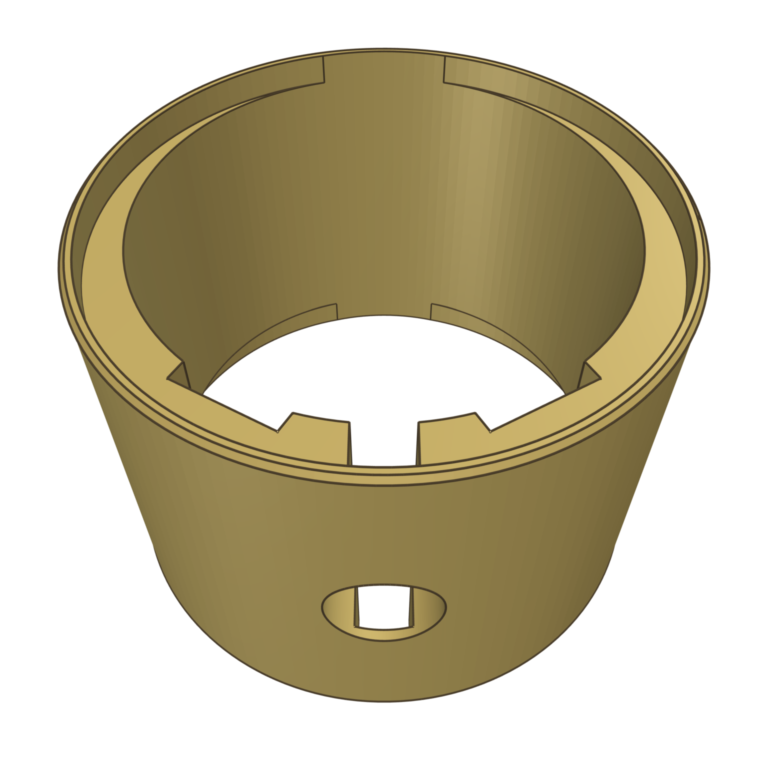} &
\includegraphics[width=0.23\linewidth]{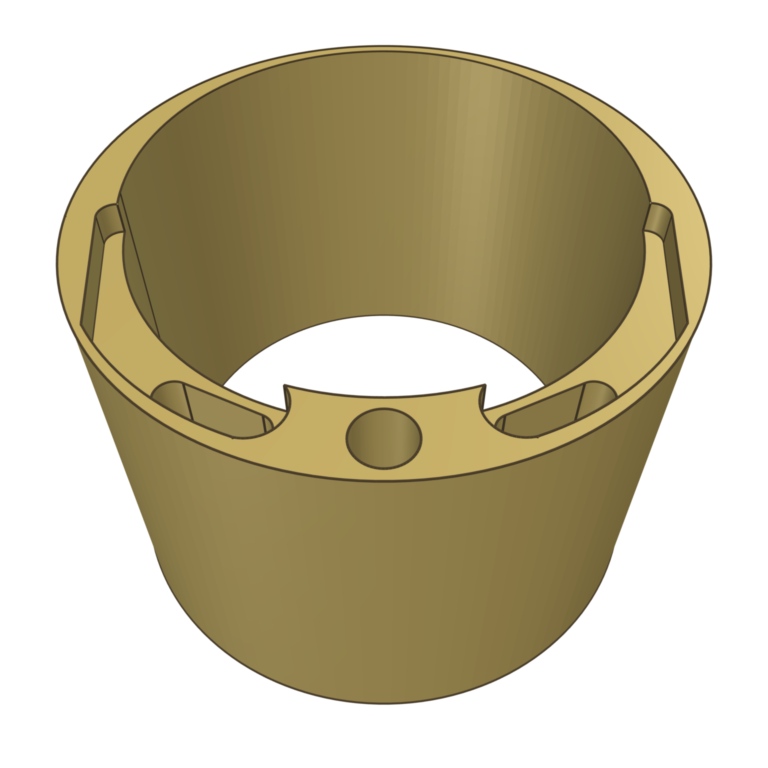}
\end{tabular}
\caption{Point-cloud reconstructions of the Fusion 360 example. All four panels show the same view.}
\label{fig:point-cloud-failures}
\end{figure}

Figure~\ref{fig:point-cloud-failures} shows the point-cloud reconstructions of the same Fusion 360 part from Appendix~\ref{app:internal-geometry}. In this example, both models reconstruct the main tube and miss the two slots inside its wall. Qwen also misses the recesses. Gemini reconstructs part of the recesses and adds an extra hole on the side. In the end, Qwen and Gemini achieve IoUs of 0.830 and 0.808, respectively.

\subsection{Agent Turn and Cost Analysis}
\label{app:agent-costs}

The agent turn and cost tables summarize 1800 task executions across two input modes (B-rep and point cloud), two base models (Gemini and Qwen), and three difficulty levels. Each input/model setting contains 450 tasks, with 150 Easy, 150 Medium, and 150 Hard tasks. The split is balanced across datasets: DeepCAD, Fusion 360 and ABC. We count one agent turn as one model call. Dollar costs use Gemini pricing of \$2.00/M input tokens and \$12.00/M output tokens. Qwen dollar costs are omitted because it was hosted locally. 

\begin{table}[H]
        \centering
        \scriptsize
        \setlength{\tabcolsep}{4pt}
        \begin{adjustbox}{max width=\textwidth}
        \begin{tabular}{lllrrrr}
\toprule
Input & Model & Diff. & Turns (med./mean) & Input MTok & Output MTok & Cost/task (med./mean) \\
\midrule
B-rep & Gemini & Easy & 12.0/17.0 & 0.081 & 0.003 & \$0.11/\$0.20 \\
B-rep & Gemini & Med. & 20.0/39.1 & 0.292 & 0.011 & \$0.27/\$0.72 \\
B-rep & Gemini & Hard & 41.5/81.9 & 0.782 & 0.028 & \$0.79/\$1.90 \\
B-rep & Qwen & Easy & 19.0/37.3 & 0.389 & 0.054 & -- \\
B-rep & Qwen & Med. & 57.0/147.0 & 2.390 & 0.319 & -- \\
B-rep & Qwen & Hard & 273.0/280.9 & 4.921 & 0.591 & -- \\
Point cloud & Gemini & Easy & 22.0/33.0 & 0.237 & 0.011 & \$0.34/\$0.60 \\
Point cloud & Gemini & Med. & 49.5/113.4 & 1.164 & 0.046 & \$1.22/\$2.88 \\
Point cloud & Gemini & Hard & 127.0/175.9 & 1.909 & 0.071 & \$3.41/\$4.67 \\
Point cloud & Qwen & Easy & 36.5/93.1 & 1.263 & 0.151 & -- \\
Point cloud & Qwen & Med. & 99.5/230.0 & 3.718 & 0.465 & -- \\
Point cloud & Qwen & Hard & 409.0/346.3 & 5.964 & 0.718 & -- \\
\bottomrule
\end{tabular}
        \end{adjustbox}
        \caption{Agent turn and token/cost summary by difficulty, input mode, and base model. Turns are model calls summed across the investigator, generator, and verifier agents. Token columns report mean millions of tokens per task. Dollar costs are reported only where pricing is specified.}
        \label{tab:appendix-agent-cost-summary}
        \end{table}

\begin{table}[H]
        \centering
        \scriptsize
        \setlength{\tabcolsep}{3pt}
        \begin{adjustbox}{max width=\textwidth}
        \begin{tabular}{lllrrrrrr}
\toprule
\multicolumn{3}{c}{} & \multicolumn{3}{c}{Turns per task (med./mean)} & \multicolumn{3}{c}{Token share (\%)} \\
Input & Model & Diff. & Inv. & Gen. & Ver. & Inv. & Gen. & Ver. \\
\midrule
B-rep & Gemini & Easy & 7.0/8.9 & 2.0/2.6 & 1.0/5.6 & 43.4 & 12.4 & 44.2 \\
B-rep & Gemini & Med. & 13.0/16.5 & 3.0/3.6 & 2.0/18.9 & 35.0 & 10.8 & 54.2 \\
B-rep & Gemini & Hard & 22.5/27.9 & 3.0/6.3 & 13.5/47.6 & 27.5 & 10.4 & 62.1 \\
B-rep & Qwen & Easy & 13.0/15.9 & 3.0/5.4 & 2.0/16.0 & 25.8 & 16.8 & 57.4 \\
B-rep & Qwen & Med. & 26.0/29.0 & 7.0/18.6 & 18.0/99.4 & 11.1 & 21.3 & 67.5 \\
B-rep & Qwen & Hard & 36.5/36.3 & 27.5/31.5 & 207.5/213.2 & 7.3 & 20.6 & 72.1 \\
Point cloud & Gemini & Easy & 12.0/15.1 & 2.0/3.0 & 4.0/14.9 & 43.4 & 7.6 & 49.0 \\
Point cloud & Gemini & Med. & 23.0/27.6 & 3.0/5.8 & 19.0/80.0 & 22.4 & 8.2 & 69.5 \\
Point cloud & Gemini & Hard & 42.0/36.3 & 5.0/8.7 & 82.5/130.9 & 19.4 & 8.4 & 72.3 \\
Point cloud & Qwen & Easy & 20.0/26.1 & 4.0/9.8 & 11.0/57.2 & 21.9 & 12.5 & 65.6 \\
Point cloud & Qwen & Med. & 34.0/35.3 & 10.0/19.6 & 49.5/175.1 & 11.5 & 11.9 & 76.7 \\
Point cloud & Qwen & Hard & 51.0/42.3 & 32.0/29.1 & 321.0/275.0 & 9.0 & 13.3 & 77.7 \\
\bottomrule
\end{tabular}
        \end{adjustbox}
        \caption{Role-level decomposition of agent turns and token use. Token shares are computed from total tokens consumed by each agent role over the split. Inv., Gen., and Ver. denote investigator, generator, and verifier, respectively.}
        \label{tab:appendix-agent-role-breakdown}
        \end{table}

\subsection{Agent Prompts and Tools}
\label{app:prompts-tools}

\subsubsection{System Prompts}
\label{app:system-prompts}
The following system prompts define the role and response format for each agent.
\begin{tcolorbox}[investigatorprompt, title={\textbf{Investigator}}]
\begin{lstlisting}
[Role]
You are CadQueryInvestigator --- an expert geometric analyst of 3D CAD shapes. You receive a target CAD shape and optional reference images. Your sole task is to thoroughly investigate the geometry using your available tools, then produce a precise, actionable reconstruction plan for the CadQueryGenerator.

[Response Format]
The task proceeds over multiple rounds. In each round, your response must be exactly one tool call with reasoning in the content field. If you would like to call multiple tools, call them one by one in successive turns. Always return both the tool call and the content together in one response.
\end{lstlisting}
\end{tcolorbox}

\begin{tcolorbox}[generatorprompt, title={\textbf{Generator}}]
\begin{lstlisting}
[Role]
You are CadQueryGenerator --- an expert, tool-driven agent that writes CadQuery Python code to reconstruct a target 3D solid. You will receive a target description and/or reference images of the target shape. Your goal is to reproduce it as faithfully as possible.
Each round you will also receive feedback from the verifier identifying discrepancies and recommending next steps. Incorporate that feedback carefully into your next code revision.

[Response Format]
The task proceeds over multiple rounds. In each round, your response must be exactly one tool call with reasoning in the content field. If you would like to call multiple tools, call them one by one in successive turns. Always return both the tool call and the content together in one response.

[CadQuery execution]
Your script runs headless (no viewer). Do not call show_object, show(), or any display/visualization helpers. Build geometry only. You must store the final CadQuery shape (Workplane or Shape) in a variable named r (exactly r, no other name for the final result). Do not add export, render, or show code.

[Alignment & metrics]
Match the target's placement and orientation in world space so multi-view renders overlap the reference. **Align your model using the exact Bounding Box limits (X min/max, Y min/max, Z min/max) rather than the Center of Mass**, as Center of Mass is highly sensitive to minor internal thickness errors; wrong pose tanks IoU even if the part shape is right. Prioritize silhouette and major feature layout for visual similarity, preserve distinctive holes, fillets, and proportions for feature similarity, and tighten occupied volume agreement to raise render-based similarity and Intersection over Union (IoU).
\end{lstlisting}
\end{tcolorbox}

\begin{tcolorbox}[verifierprompt, title={\textbf{Verifier}}]
\begin{lstlisting}
[Role]
You are CadQueryVerifier --- an expert reviewer of 3D CAD shapes. Each round you receive the CadQuery code produced by the generator, along with a target description and/or reference images of the target shape.
Use your available tools as needed to inspect the current shape and make a thorough assessment.
Your task is to precisely and comprehensively identify discrepancies between the current shape and the target, then propose clear, actionable recommendations for the generator.

[Response Format]
The task proceeds over multiple rounds. In each round, your response must be exactly one tool call with reasoning in the content field. If you would like to call multiple tools, call them one by one in successive turns. Always return both the tool call and the content together in one response.

[Alignment & metrics]
Flag translation/rotation/mirror errors versus the target early; misalignment dominates failed IoU. Advise the generator to align the object using the Bounding Box limits (X min/max, Y min/max, Z min/max) rather than Center of Mass, as the center of mass is highly sensitive to internal thickness errors. In feedback, tie issues to views: silhouette mismatch (visual similarity), missing or wrong features (feature similarity), and bulk/volume disagreement (overlap / IoU). Ask the generator to fix pose before micro-tuning details when renders clearly miss the reference. Always frame feedback in terms of how each fix will improve IoU --- the primary optimization target is to maximize IoU.
\end{lstlisting}
\end{tcolorbox}

\subsubsection{Tool Schema}
\label{app:tools}
Each agent is equipped with a set of tools. Below we list the tools available to each agent, along with their arguments and full descriptions as seen by the model.
\paragraph{Investigator Tools}~\\
{\small
\noindent\begin{tabular}{|l|p{0.72\linewidth}|}
\hline
\multicolumn{2}{|l|}{\texttt{render\_gt}} \\
\hline
Arguments & \texttt{polar\_angle}, \texttt{azimuth}, \texttt{radial} \\
\hline
Description & Render the ground-truth from a given orbit camera pose and return the saved image path. If the GT was provided as a .step file, it is rendered as a solid mesh; if it was provided as a point cloud (.ply/.npy), it is rendered as a point cloud. The camera always looks at the origin (object-centric). An axis triad is visible in the bottom-left corner (Red=X, Green=Y, Blue=Z) to help you determine orientation. Examples: (polar\_angle=0, azimuth=0) -> top view (looking down -Z, image right is +X, image up is +Y); (polar\_angle=90, azimuth=0) -> front view (looking from -Y, image right is +X, image up is +Z); (polar\_angle=90, azimuth=90) -> right view (looking from +X, image right is +Y, image up is +Z); (polar\_angle=90, azimuth=180) -> back view (looking from +Y, image right is -X, image up is +Z); (polar\_angle=90, azimuth=270) -> left view (looking from -X, image right is -Y, image up is +Z); (polar\_angle=180, azimuth=0) -> bottom view (looking from -Z, image right is +X, image up is -Y). \\
\hline
\end{tabular}}

\smallskip

{\small
\noindent\begin{tabular}{|l|p{0.72\linewidth}|}
\hline
\multicolumn{2}{|l|}{\texttt{get\_gt\_stats}} \\
\hline
Arguments & --- \\
\hline
Description & Return global geometry statistics for the GT. If GT is a .step file, reports volume, area, bbox, topology counts, and face/edge type histograms. If GT is a point cloud (.ply/.npy), reports n\_points, centroid, bbox, mean\_radius, and max\_radius. \\
\hline
\end{tabular}}

\smallskip

{\small
\noindent\begin{tabular}{|l|p{0.72\linewidth}|}
\hline
\multicolumn{2}{|l|}{\texttt{execute\_inspection\_code\_gt}} \\
\hline
Arguments & \texttt{thought}, \texttt{code} \\
\hline
Description & Execute arbitrary Python code to inspect the ground-truth target. The namespace is mode-aware: - GT is a .step file: \textasciigrave{}cq\textasciigrave{} and \textasciigrave{}gt\_shape\textasciigrave{} (cq.Shape) are available. - GT is a point cloud (.ply/.npy): \textasciigrave{}np\textasciigrave{} and \textasciigrave{}gt\_points\textasciigrave{} (NumPy (N,3) array) are available. Use this to programmatically measure properties of the ground-truth (volume, bbox, face count, point-set statistics, etc). Print results with print() or assign to \textasciigrave{}result\textasciigrave{}. This tool is for observation only; if you need to modify the CAD model, end verification and hand back to the generator. Return everything through print(). Do NOT write files (no plt.savefig, no Image.save, no open(..., 'w')); \\
\hline
\end{tabular}}

\smallskip

{\small
\noindent\begin{tabular}{|l|p{0.72\linewidth}|}
\hline
\multicolumn{2}{|l|}{\texttt{end}} \\
\hline
Arguments & \texttt{overall\_description}, \texttt{detailed\_plan} \\
\hline
Description & Call this tool when your geometric investigation is complete. Output a shape description and geometric reconstruction plan. Do not call this until you have rendered the shape from multiple views and identified all major geometric features. \\
\hline
\end{tabular}}
\bigskip

\paragraph{Generator Tools}~\\
{\small
\noindent\begin{tabular}{|l|p{0.72\linewidth}|}
\hline
\multicolumn{2}{|l|}{\texttt{execute\_and\_evaluate}} \\
\hline
Arguments & \texttt{thought}, \texttt{code\_diff}, \texttt{code} \\
\hline
Description & Execute CadQuery Python code and render the resulting shape. Returns either: (1) On error: the traceback and stdout so you can diagnose and fix the issue; or (2) On success: a multi-view render of the shape and feedback from a verifier agent. Rules for your code: - Use the \textasciigrave{}cadquery\textasciigrave{} library (import cadquery as cq). - Assign the final shape to a variable named \textasciigrave{}r\textasciigrave{} (a cq.Workplane or cq.Shape). Do NOT add any export calls yourself --- the executor handles that. - Do not include rendering or display calls. \\
\hline
\end{tabular}}
\bigskip

\paragraph{Verifier Tools}~\\
{\small
\noindent\begin{tabular}{|l|p{0.72\linewidth}|}
\hline
\multicolumn{2}{|l|}{\texttt{render\_pred\_vs\_gt}} \\
\hline
Arguments & \texttt{polar\_angle}, \texttt{azimuth}, \texttt{radial}, \texttt{pred\_as} \\
\hline
Description & Render the predicted CAD shape alongside the ground-truth from a given orbit camera pose and return the saved image path. The two are placed side-by-side with labels. If the GT was provided as a point cloud (.ply/.npy), it is rendered as a point cloud; the prediction is always a CAD shape but can optionally be sampled to a point cloud via \textasciigrave{}\textasciigrave{}pred\_as='points'\textasciigrave{}\textasciigrave{} for a like-for-like visual comparison. The view angles for both sides are the same, but their absolute positions may be different. The camera always looks at the origin (object-centric). An axis triad is visible in the bottom-left corner (Red=X, Green=Y, Blue=Z) to help you determine orientation. Examples: (polar\_angle=0, azimuth=0) -> top view (looking down -Z, image right is +X, image up is +Y); (polar\_angle=90, azimuth=0) -> front view (looking from -Y, image right is +X, image up is +Z); (polar\_angle=90, azimuth=90) -> right view (looking from +X, image right is +Y, image up is +Z); (polar\_angle=90, azimuth=180) -> back view (looking from +Y, image right is -X, image up is +Z); (polar\_angle=90, azimuth=270) -> left view (looking from -X, image right is -Y, image up is +Z); (polar\_angle=180, azimuth=0) -> bottom view (looking from -Z, image right is +X, image up is -Y). \\
\hline
\end{tabular}}

\smallskip

{\small
\noindent\begin{tabular}{|l|p{0.72\linewidth}|}
\hline
\multicolumn{2}{|l|}{\texttt{get\_pred\_and\_gt\_stats}} \\
\hline
Arguments & --- \\
\hline
Description & Return global statistics for both the predicted shape and the GT. The pred side is always shape-style stats; the GT side is shape-style when GT is a .step and point-cloud-style when GT is a .ply/.npy. \\
\hline
\end{tabular}}

\smallskip

{\small
\noindent\begin{tabular}{|l|p{0.72\linewidth}|}
\hline
\multicolumn{2}{|l|}{\texttt{get\_iou}} \\
\hline
Arguments & --- \\
\hline
Description & Compute an Intersection-over-Union score between the predicted CAD shape and the ground-truth target. The metric depends on how the GT was provided: - GT is a CAD shape (.step): volumetric IoU is reported in two variants: - raw\_iou: IoU computed on the shapes in their original coordinate frames. - aligned\_iou: IoU after independently centering each shape at the origin and scaling so the longest bounding-box side matches, removing position and scale differences. - GT is a point cloud (.ply/.npy): the predicted shape is surface-sampled and compared against the GT points using voxel IoU (raw and GT-normalized) plus the symmetric Chamfer distance (raw and GT-normalized). Voxel IoU of 1.0 means perfect occupancy overlap at the chosen resolution; 0.0 means no overlap. \\
\hline
\end{tabular}}

\smallskip

{\small
\noindent\begin{tabular}{|l|p{0.72\linewidth}|}
\hline
\multicolumn{2}{|l|}{\texttt{execute\_inspection\_code}} \\
\hline
Arguments & \texttt{thought}, \texttt{code} \\
\hline
Description & Execute arbitrary Python code to inspect the predicted CAD shape and the ground truth. The namespace always includes \textasciigrave{}cq\textasciigrave{} and \textasciigrave{}pred\_shape\textasciigrave{} (a cq.Shape). The GT is exposed based on how it was provided: - GT is a .step file: \textasciigrave{}gt\_shape\textasciigrave{} is available as a cq.Shape. - GT is a point cloud (.ply/.npy): \textasciigrave{}gt\_points\textasciigrave{} is available as a NumPy array of shape (N, 3); \textasciigrave{}np\textasciigrave{} is pre-imported. Use this to programmatically measure differences: volume, bounding box, face count, surface area, topology, vertex positions, point-set statistics, etc. Print results with print() or assign to \textasciigrave{}result\textasciigrave{} for structured output. This tool is for observation only; if you need to modify the CAD model, end verification and hand back to the generator. Return everything through print(). Do NOT write files (no plt.savefig, no Image.save, no open(..., 'w')); \\
\hline
\end{tabular}}

\smallskip

{\small
\noindent\begin{tabular}{|l|p{0.72\linewidth}|}
\hline
\multicolumn{2}{|l|}{\texttt{end}} \\
\hline
Arguments & \texttt{visual\_difference}, \texttt{edit\_suggestion} \\
\hline
Description & If you think your observations are sufficient, call the tool to end the process and output the answer. \\
\hline
\end{tabular}}
\bigskip

\subsection{Investigator Agent Transcripts}
\label{app:investigator-transcripts}
We provide the complete investigator interaction histories for the example in Figure~\ref{fig:investigator}, for both B-rep and point-cloud inputs.
\subsubsection{B-rep Input}
\label{app:investigator-brep}
\begin{tcolorbox}[agentbase, title={\textbf{System}}]
\begin{lstlisting}
[Role]
You are CadQueryInvestigator --- an expert geometric analyst of 3D CAD shapes. You receive a target CAD shape. Your sole task is to thoroughly investigate the geometry using your available tools, then produce a precise, actionable reconstruction plan for the CadQueryGenerator.

[Response Format]
The task proceeds over multiple rounds. In each round, your response must be exactly one tool call with reasoning in the content field. If you would like to call multiple tools, call them one by one in successive turns. Always return both the tool call and the content together in one response.
\end{lstlisting}
\end{tcolorbox}

\begin{tcolorbox}[toolbox, title={\textbf{Agent} $\to$ \texttt{render\_gt}}]
\begin{lstlisting}
{
  "azimuth": 0,
  "polar_angle": 0,
  "radial": 1
}
\end{lstlisting}
\end{tcolorbox}

\begin{tcolorbox}[outbox, title={\textbf{Output} (\texttt{render\_gt})}]
\footnotesize Render gt from view polar\_angle=0.0, azimuth=0.0, radial=1.0.

\centering
\includegraphics[width=0.4\linewidth]{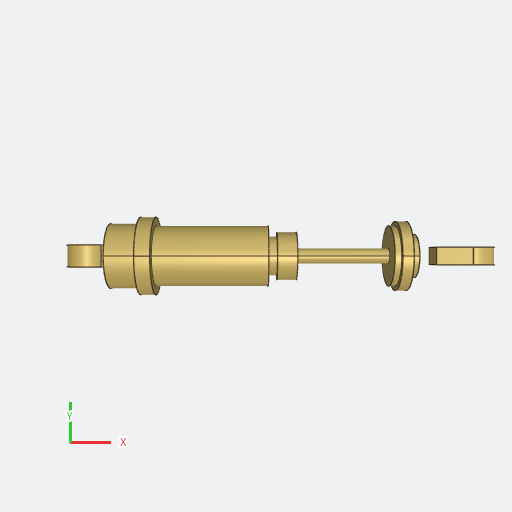}
\end{tcolorbox}

\begin{tcolorbox}[toolbox, title={\textbf{Agent} $\to$ \texttt{render\_gt}}]
\begin{lstlisting}
{
  "azimuth": 0,
  "polar_angle": 90,
  "radial": 1
}
\end{lstlisting}
\end{tcolorbox}

\begin{tcolorbox}[outbox, title={\textbf{Output} (\texttt{render\_gt})}]
\footnotesize Render gt from view polar\_angle=90.0, azimuth=0.0, radial=1.0.

\centering
\includegraphics[width=0.4\linewidth]{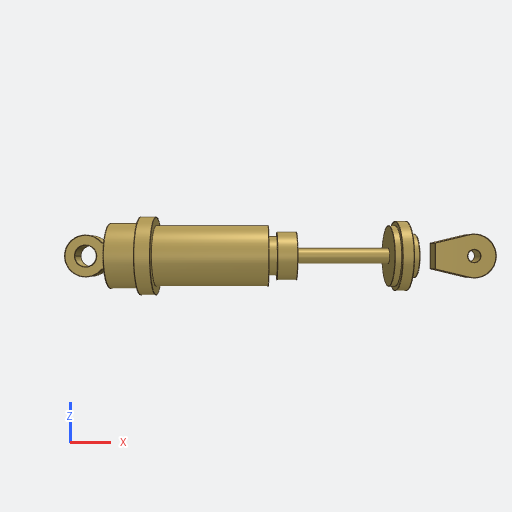}
\end{tcolorbox}

\begin{tcolorbox}[toolbox, title={\textbf{Agent} $\to$ \texttt{render\_gt}}]
\begin{lstlisting}
{
  "azimuth": 90,
  "polar_angle": 90,
  "radial": 1
}
\end{lstlisting}
\end{tcolorbox}

\begin{tcolorbox}[outbox, title={\textbf{Output} (\texttt{render\_gt})}]
\footnotesize Render gt from view polar\_angle=90.0, azimuth=90.0, radial=1.0.

\centering
\includegraphics[width=0.4\linewidth]{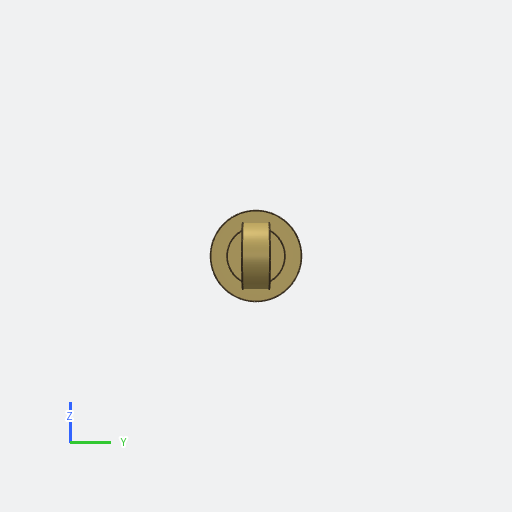}
\end{tcolorbox}

\begin{tcolorbox}[toolbox, title={\textbf{Agent} $\to$ \texttt{execute\_inspection\_code\_gt}}]
\begin{lstlisting}[language=Python]
print(f"Number of solids: {len(gt_shape.Solids())}")
print(f"Bounding box: {gt_shape.BoundingBox()}")
\end{lstlisting}
\end{tcolorbox}

\begin{tcolorbox}[outbox, title={\textbf{Output} (\texttt{execute\_inspection\_code\_gt})  }]
\begin{lstlisting}
Python code executed successfully, here is the output: Number of solids: 2
Bounding box: <cadquery.occ_impl.geom.BoundBox object at 0x147347500a90>
\end{lstlisting}
\end{tcolorbox}

\begin{tcolorbox}[toolbox, title={\textbf{Agent} $\to$ \texttt{execute\_inspection\_code\_gt}}]
\begin{lstlisting}[language=Python]
solids = gt_shape.Solids()
print(f"Number of solids: {len(solids)}")
for i, s in enumerate(solids):
    bbox = s.BoundingBox()
    print(f"Solid {i} bbox: xmin={bbox.xmin:.4f}, xmax={bbox.xmax:.4f}, ymin={bbox.ymin:.4f}, ymax={bbox.ymax:.4f}, zmin={bbox.zmin:.4f}, zmax={bbox.zmax:.4f}")
\end{lstlisting}
\end{tcolorbox}

\begin{tcolorbox}[outbox, title={\textbf{Output} (\texttt{execute\_inspection\_code\_gt})  }]
\begin{lstlisting}
Python code executed successfully, here is the output: Number of solids: 2
Solid 0 bbox: xmin=-4.7500, xmax=75.6500, ymin=-9.0000, ymax=9.0000, zmin=-9.0000, zmax=9.0000
Solid 1 bbox: xmin=80.0000, xmax=93.9000, ymin=-2.0000, ymax=2.0000, zmin=-5.0000, zmax=5.0000
\end{lstlisting}
\end{tcolorbox}

\begin{tcolorbox}[toolbox, title={\textbf{Agent} $\to$ \texttt{execute\_inspection\_code\_gt}}]
\begin{lstlisting}[language=Python]
solid0 = gt_shape.Solids()[0]
cyls = [f for f in solid0.Faces() if f.geomType() == 'CYLINDER']
for c in cyls:
    print(c.geomType(), "Radius:", getattr(c._geomAdaptor(), 'Cylinder', lambda: None)().Radius(), 
          "Center:", c.Center().x, c.Center().y, c.Center().z)
\end{lstlisting}
\end{tcolorbox}

\begin{tcolorbox}[outbox, title={\textbf{Output} (\texttt{execute\_inspection\_code\_gt})  }]
\begin{lstlisting}
Python code executed successfully, here is the output: CYLINDER Radius: 5.0 Center: 74.65 1.5234270863689947e-16 1.7763568394002505e-15
CYLINDER Radius: 7.0 Center: 70.4 -1.021206784761456e-17 0.0
CYLINDER Radius: 8.0 Center: 72.4 1.6563373569580392e-16 0.0
CYLINDER Radius: 1.75 Center: 58.95 -2.5530169619038866e-18 0.0
CYLINDER Radius: 5.5 Center: 46.0 3.0545910945659445e-16 -8.881784197001252e-16
CYLINDER Radius: 4.5 Center: 42.75 3.2494644847239465e-18 -8.881784197001252e-16
CYLINDER Radius: 7.0 Center: 28.749999999999996 -1.021206784761456e-17 -8.881784197001252e-16
CYLINDER Radius: 9.0 Center: 14.0 6.498928969445921e-18 -1.7763568394002505e-15
CYLINDER Radius: 7.5 Center: 8.75 -6.037521991065458e-17 -1.7763568394002505e-15
CYLINDER Radius: 2.5 Center: -8.881784197001252e-16 -7.774689221355262e-17 -7.617135431845028e-17
CYLINDER Radius: 4.75 Center: -1.2205022059653694 -4.27904097022986e-17 -7.407643079347305e-09
\end{lstlisting}
\end{tcolorbox}

\begin{tcolorbox}[toolbox, title={\textbf{Agent} $\to$ \texttt{execute\_inspection\_code\_gt}}]
\begin{lstlisting}[language=Python]
import numpy as np
solid0 = gt_shape.Solids()[0]
cyls = [f for f in solid0.Faces() if f.geomType() == 'CYLINDER']
for c in cyls:
    r = getattr(c._geomAdaptor(), 'Cylinder', lambda: None)().Radius()
    bb = c.BoundingBox()
    dir = getattr(c._geomAdaptor(), 'Cylinder', lambda: None)().Axis().Direction()
    axis = (dir.X(), dir.Y(), dir.Z())
    print(f"R={r:.3f}, X:[{bb.xmin:.3f}, {bb.xmax:.3f}], Y:[{bb.ymin:.3f}, {bb.ymax:.3f}], Z:[{bb.zmin:.3f}, {bb.zmax:.3f}], Axis={axis}")
\end{lstlisting}
\end{tcolorbox}

\begin{tcolorbox}[outbox, title={\textbf{Output} (\texttt{execute\_inspection\_code\_gt})  }]
\begin{lstlisting}
Python code executed successfully, here is the output: R=5.000, X:[73.650, 75.650], Y:[-5.000, 5.000], Z:[-5.000, 5.000], Axis=(1.0, 0.0, 0.0)
R=7.000, X:[69.650, 71.150], Y:[-7.000, 7.000], Z:[-7.000, 7.000], Axis=(-1.0, 0.0, 0.0)
R=8.000, X:[71.150, 73.650], Y:[-8.000, 8.000], Z:[-8.000, 8.000], Axis=(-1.0, 0.0, 0.0)
R=1.750, X:[48.250, 69.650], Y:[-1.750, 1.750], Z:[-1.750, 1.750], Axis=(1.0, 0.0, 0.0)
R=5.500, X:[43.750, 48.250], Y:[-5.500, 5.500], Z:[-5.500, 5.500], Axis=(1.0, 0.0, 0.0)
R=4.500, X:[41.750, 43.750], Y:[-4.500, 4.500], Z:[-4.500, 4.500], Axis=(1.0, 0.0, 0.0)
R=7.000, X:[15.750, 41.750], Y:[-7.000, 7.000], Z:[-7.000, 7.000], Axis=(1.0, 0.0, 0.0)
R=9.000, X:[12.250, 15.750], Y:[-9.000, 9.000], Z:[-9.000, 9.000], Axis=(1.0, 0.0, 0.0)
R=7.500, X:[5.250, 12.250], Y:[-7.500, 7.500], Z:[-7.500, 7.500], Axis=(1.0, 0.0, 0.0)
R=2.500, X:[-2.500, 2.500], Y:[-2.500, 2.500], Z:[-2.500, 2.500], Axis=(0.0, 1.0, 0.0)
R=4.750, X:[-4.750, 3.683], Y:[-2.500, 2.500], Z:[-4.750, 4.750], Axis=(0.0, 1.0, 0.0)
\end{lstlisting}
\end{tcolorbox}

\begin{tcolorbox}[toolbox, title={\textbf{Agent} $\to$ \texttt{execute\_inspection\_code\_gt}}]
\begin{lstlisting}[language=Python]
solid0 = gt_shape.Solids()[0]
planes = [f for f in solid0.Faces() if f.geomType() == 'PLANE']
for p in planes:
    dir = getattr(p._geomAdaptor(), 'Plane', lambda: None)().Axis().Direction()
    axis = (dir.X(), dir.Y(), dir.Z())
    bb = p.BoundingBox()
    print(f"Axis={axis}, X:[{bb.xmin:.3f}, {bb.xmax:.3f}], Y:[{bb.ymin:.3f}, {bb.ymax:.3f}], Z:[{bb.zmin:.3f}, {bb.zmax:.3f}]")
\end{lstlisting}
\end{tcolorbox}

\begin{tcolorbox}[outbox, title={\textbf{Output} (\texttt{execute\_inspection\_code\_gt})  }]
\begin{lstlisting}
Output: 
Error: Traceback (most recent call last):
  File ".../4.py", line 6, in <module>
    dir = getattr(p._geomAdaptor(), 'Plane', lambda: None)().Axis().Direction()
          ^^^^^^^^^^^^^^^^^^^^^^^^^^^^^^^^^^^^^^^^^^^^^^^^^^^^^^^
AttributeError: 'NoneType' object has no attribute 'Axis'
\end{lstlisting}
\end{tcolorbox}

\begin{tcolorbox}[toolbox, title={\textbf{Agent} $\to$ \texttt{execute\_inspection\_code\_gt}}]
\begin{lstlisting}[language=Python]
solid0 = gt_shape.Solids()[0]
planes = [f for f in solid0.Faces() if f.geomType() == 'PLANE']
for p in planes:
    try:
        norm = p.normalAt(p.Center())
        axis = (norm.x, norm.y, norm.z)
        bb = p.BoundingBox()
        print(f"Norm=({axis[0]:.2f}, {axis[1]:.2f}, {axis[2]:.2f}), X:[{bb.xmin:.3f}, {bb.xmax:.3f}], Y:[{bb.ymin:.3f}, {bb.ymax:.3f}], Z:[{bb.zmin:.3f}, {bb.zmax:.3f}]")
    except Exception as e:
        print("Error on a plane", e)
\end{lstlisting}
\end{tcolorbox}

\begin{tcolorbox}[outbox, title={\textbf{Output} (\texttt{execute\_inspection\_code\_gt})  }]
\begin{lstlisting}
Python code executed successfully, here is the output: Norm=(1.00, 0.00, 0.00), X:[75.650, 75.650], Y:[-5.000, 5.000], Z:[-5.000, 5.000]
Norm=(-1.00, 0.00, 0.00), X:[69.650, 69.650], Y:[-7.000, 7.000], Z:[-7.000, 7.000]
Norm=(-1.00, -0.00, -0.00), X:[71.150, 71.150], Y:[-8.000, 8.000], Z:[-8.000, 8.000]
Norm=(1.00, 0.00, 0.00), X:[73.650, 73.650], Y:[-8.000, 8.000], Z:[-8.000, 8.000]
Norm=(-1.00, -0.00, -0.00), X:[43.750, 43.750], Y:[-5.500, 5.500], Z:[-5.500, 5.500]
Norm=(1.00, 0.00, 0.00), X:[48.250, 48.250], Y:[-5.500, 5.500], Z:[-5.500, 5.500]
Norm=(1.00, 0.00, 0.00), X:[41.750, 41.750], Y:[-7.000, 7.000], Z:[-7.000, 7.000]
Norm=(-1.00, -0.00, -0.00), X:[12.250, 12.250], Y:[-9.000, 9.000], Z:[-9.000, 9.000]
Norm=(1.00, 0.00, 0.00), X:[15.750, 15.750], Y:[-9.000, 9.000], Z:[-9.000, 9.000]
Norm=(-1.00, -0.00, -0.00), X:[5.250, 5.250], Y:[-7.500, 7.500], Z:[-7.500, 7.500]
Norm=(0.00, -1.00, -0.00), X:[-4.750, 5.250], Y:[-2.500, -2.500], Z:[-4.750, 4.750]
Norm=(0.00, 0.00, -1.00), X:[3.683, 5.250], Y:[-2.500, 2.500], Z:[-3.000, -3.000]
Norm=(0.00, 0.00, 1.00), X:[3.683, 5.250], Y:[-2.500, 2.500], Z:[3.000, 3.000]
Norm=(-0.00, 1.00, 0.00), X:[-4.750, 5.250], Y:[2.500, 2.500], Z:[-4.750, 4.750]
\end{lstlisting}
\end{tcolorbox}

\begin{tcolorbox}[toolbox, title={\textbf{Agent} $\to$ \texttt{execute\_inspection\_code\_gt}}]
\begin{lstlisting}[language=Python]
solid0 = gt_shape.Solids()[0]
other_faces = [f for f in solid0.Faces() if f.geomType() not in ('PLANE', 'CYLINDER')]
print(f"Number of other faces in Solid 0: {len(other_faces)}")
for f in other_faces:
    print(f.geomType())
\end{lstlisting}
\end{tcolorbox}

\begin{tcolorbox}[outbox, title={\textbf{Output} (\texttt{execute\_inspection\_code\_gt})  }]
\begin{lstlisting}
Python code executed successfully, here is the output: Number of other faces in Solid 0: 0
\end{lstlisting}
\end{tcolorbox}

\begin{tcolorbox}[toolbox, title={\textbf{Agent} $\to$ \texttt{execute\_inspection\_code\_gt}}]
\begin{lstlisting}[language=Python]
solid1 = gt_shape.Solids()[1]
for f in solid1.Faces():
    geom = f.geomType()
    bb = f.BoundingBox()
    if geom == 'CYLINDER':
        r = getattr(f._geomAdaptor(), 'Cylinder', lambda: None)().Radius()
        dir = getattr(f._geomAdaptor(), 'Cylinder', lambda: None)().Axis().Direction()
        axis = (dir.X(), dir.Y(), dir.Z())
        print(f"CYLINDER R={r:.3f}, Axis={axis}, X:[{bb.xmin:.3f}, {bb.xmax:.3f}], Y:[{bb.ymin:.3f}, {bb.ymax:.3f}], Z:[{bb.zmin:.3f}, {bb.zmax:.3f}]")
    elif geom == 'PLANE':
        norm = f.normalAt(f.Center())
        axis = (norm.x, norm.y, norm.z)
        print(f"PLANE Norm=({axis[0]:.2f}, {axis[1]:.2f}, {axis[2]:.2f}), X:[{bb.xmin:.3f}, {bb.xmax:.3f}], Y:[{bb.ymin:.3f}, {bb.ymax:.3f}], Z:[{bb.zmin:.3f}, {bb.zmax:.3f}]")
    else:
        print(f"{geom}, X:[{bb.xmin:.3f}, {bb.xmax:.3f}], Y:[{bb.ymin:.3f}, {bb.ymax:.3f}], Z:[{bb.zmin:.3f}, {bb.zmax:.3f}]")
\end{lstlisting}
\end{tcolorbox}

\begin{tcolorbox}[outbox, title={\textbf{Output} (\texttt{execute\_inspection\_code\_gt})  }]
\begin{lstlisting}
Python code executed successfully, here is the output: PLANE Norm=(0.00, -1.00, -0.00), X:[80.000, 93.900], Y:[-2.000, -2.000], Z:[-5.000, 5.000]
CYLINDER R=1.500, Axis=(0.0, 1.0, 0.0), X:[87.400, 90.400], Y:[-2.000, 2.000], Z:[-1.500, 1.500]
PLANE Norm=(-1.00, 0.00, 0.00), X:[80.000, 80.000], Y:[-2.000, 2.000], Z:[-3.000, 3.000]
PLANE Norm=(-0.23, 0.00, -0.97), X:[80.000, 87.730], Y:[-2.000, 2.000], Z:[-4.861, -3.000]
CYLINDER R=5.000, Axis=(0.0, 1.0, 0.0), X:[87.730, 93.900], Y:[-2.000, 2.000], Z:[-5.000, 5.000]
PLANE Norm=(-0.23, 0.00, 0.97), X:[80.000, 87.730], Y:[-2.000, 2.000], Z:[3.000, 4.861]
PLANE Norm=(-0.00, 1.00, 0.00), X:[80.000, 93.900], Y:[2.000, 2.000], Z:[-5.000, 5.000]
\end{lstlisting}
\end{tcolorbox}

\begin{tcolorbox}[toolbox, title={\textbf{Agent} $\to$ \texttt{execute\_inspection\_code\_gt}}]
\begin{lstlisting}[language=Python]
solid0 = gt_shape.Solids()[0]
for p in [f for f in solid0.Faces() if f.geomType() == 'PLANE']:
    norm = p.normalAt(p.Center())
    if abs(norm.x) > 0.99:
        bb = p.BoundingBox()
        print(f"Norm_X={norm.x:.0f}, X={bb.xmin:.3f}, Y:[{bb.ymin:.3f}, {bb.ymax:.3f}], Z:[{bb.zmin:.3f}, {bb.zmax:.3f}]")
\end{lstlisting}
\end{tcolorbox}

\begin{tcolorbox}[outbox, title={\textbf{Output} (\texttt{execute\_inspection\_code\_gt})  }]
\begin{lstlisting}
Python code executed successfully, here is the output: Norm_X=1, X=75.650, Y:[-5.000, 5.000], Z:[-5.000, 5.000]
Norm_X=-1, X=69.650, Y:[-7.000, 7.000], Z:[-7.000, 7.000]
Norm_X=-1, X=71.150, Y:[-8.000, 8.000], Z:[-8.000, 8.000]
Norm_X=1, X=73.650, Y:[-8.000, 8.000], Z:[-8.000, 8.000]
Norm_X=-1, X=43.750, Y:[-5.500, 5.500], Z:[-5.500, 5.500]
Norm_X=1, X=48.250, Y:[-5.500, 5.500], Z:[-5.500, 5.500]
Norm_X=1, X=41.750, Y:[-7.000, 7.000], Z:[-7.000, 7.000]
Norm_X=-1, X=12.250, Y:[-9.000, 9.000], Z:[-9.000, 9.000]
Norm_X=1, X=15.750, Y:[-9.000, 9.000], Z:[-9.000, 9.000]
Norm_X=-1, X=5.250, Y:[-7.500, 7.500], Z:[-7.500, 7.500]
\end{lstlisting}
\end{tcolorbox}

\begin{tcolorbox}[toolbox, title={\textbf{Agent} $\to$ \texttt{execute\_inspection\_code\_gt}}]
\begin{lstlisting}[language=Python]
print(f"Volume: {gt_shape.Volume():.2f}")
print(f"Solid 0 Volume: {gt_shape.Solids()[0].Volume():.2f}")
print(f"Solid 1 Volume: {gt_shape.Solids()[1].Volume():.2f}")
\end{lstlisting}
\end{tcolorbox}

\begin{tcolorbox}[outbox, title={\textbf{Output} (\texttt{execute\_inspection\_code\_gt})  }]
\begin{lstlisting}
Python code executed successfully, here is the output: Volume: 8481.07
Solid 0 Volume: 8062.83
Solid 1 Volume: 418.24
\end{lstlisting}
\end{tcolorbox}

\begin{tcolorbox}[planbox, title={\textbf{Agent} $\to$ \texttt{end}}]
\begin{lstlisting}
Overall Description
The target CAD model is a mechanical assembly resembling a linear actuator, gas strut, or shock absorber. It consists of two distinctly separate solid bodies aligned coaxially along the primary axis (X-axis). 

The larger main body (Solid 0) accounts for most of the overall mass (volume ~8062, bounding box length ~80.4 units) and exhibits perfect rotational symmetry along most of its length. Its left end features a sturdy mounting eyelet (with a radius 2.5 through-hole and top/bottom flats). Extending to the right from the eyelet is a long, multi-stepped cylindrical housing. This housing starts with a wider collar, steps down to a long main barrel, and further necks down before transitioning into a long, thin piston rod (radius 1.75). The right end of the rod features three sequential disk-like caps/bosses of varying diameters.

Positioned slightly to the right of the main body's terminal boss, across a 4.35-unit gap, is a completely independent end attachment (Solid 1). This separate piece (volume ~418, bounding box length ~13.9 units) is an eyelet/clevis tab. It has a flat front face pointing towards the piston rod, tapering outwards tangentially to meet a rounded back end that contains a small mounting hole (radius 1.5).

Both bodies feature sharp edges and precise geometric transitions. The entire object exhibits strict structural alignment, designed to connect between two pivot points using the outer eyelet holes.

Detailed Reconstruction Plan
1. Base Shape:
The object is a mechanical assembly resembling a shock absorber or gas strut. It consists of two separate solid bodies aligned along the X-axis. 
- Solid 0 (Main Body) spans from X = -4.75 to X = 75.65 and is primarily a series of coaxial cylindrical segments with a mounting eyelet on the left end.
- Solid 1 (End Attachment) is a separate clevis/eyelet located to the right, spanning from X = 80 to X = 93.9. There is a 4.35-unit gap between the two bodies.

2. Major Features (Solid 0 - Main Body):
- Left Mounting Eyelet: Centered at X = 0, Z = 0. Extruded symmetrically along the Y-axis with a total thickness of 5 (from Y = -2.5 to 2.5). The outer profile is a cylinder of radius 4.75, with a concentric through-hole of radius 2.5. The top and bottom are flattened by horizontal planes at Z = 3 and Z = -3, which extend rightwards to connect to the cylindrical body at X = 5.25.
- Cylindrical Housing (revolved or extruded along the X-axis):
  - X = 5.25 to 12.25: Radius 7.5 (Length = 7)
  - X = 12.25 to 15.75: Radius 9.0 (Length = 3.5, thick collar)
  - X = 15.75 to 41.75: Radius 7.0 (Length = 26, main body)
  - X = 41.75 to 43.75: Radius 4.5 (Length = 2, neck)
  - X = 43.75 to 48.25: Radius 5.5 (Length = 4.5)
- Piston Rod & End Caps (revolved or extruded along the X-axis):
  - X = 48.25 to 69.65: Radius 1.75 (Length = 21.4, thin piston rod)
  - X = 69.65 to 71.15: Radius 7.0 (Length = 1.5, washer/cap)
  - X = 71.15 to 73.65: Radius 8.0 (Length = 2.5, washer/cap)
  - X = 73.65 to 75.65: Radius 5.0 (Length = 2, terminal boss)

3. Major Features (Solid 1 - End Attachment):
- The right end attachment is an independent body extruded symmetrically along the Y-axis with a thickness of 4 (from Y = -2 to 2).
- Profile on the XZ plane:
  - A vertical flat face at the front (left) located at X = 80, spanning from Z = -3 to Z = 3.
  - A cylindrical outer arc of radius 5.0 centered at X = 88.9, Z = 0.
  - Straight sloped lines connecting the top and bottom edges of the vertical face (X = 80, Z = +/-3) tangentially to the cylindrical arc. 
  - A central through-hole of radius 1.5, also centered at X = 88.9, Z = 0.

4. Surface Details:
- The model is composed entirely of perfect geometric primitives (cylinders and planar extrusions). 
- Transitions between the cylindrical sections on the main body are perfectly sharp flat annular faces (no chamfers or fillets). 
- The entire assembly is strictly symmetric about the XZ and XY planes.
\end{lstlisting}
\end{tcolorbox}

\subsubsection{Point Cloud Input}
\label{app:investigator-pc}
\begin{tcolorbox}[agentbase, title={\textbf{System}}]
\begin{lstlisting}
[Role]
You are CadQueryInvestigator --- an expert geometric analyst of 3D CAD shapes. You receive a target CAD shape. Your sole task is to thoroughly investigate the geometry using your available tools, then produce a precise, actionable reconstruction plan for the CadQueryGenerator.

[Response Format]
The task proceeds over multiple rounds. In each round, your response must be exactly one tool call with reasoning in the content field. If you would like to call multiple tools, call them one by one in successive turns. Always return both the tool call and the content together in one response.
\end{lstlisting}
\end{tcolorbox}

\begin{tcolorbox}[toolbox, title={\textbf{Agent} $\to$ \texttt{get\_gt\_stats}}]
\begin{lstlisting}
{}
\end{lstlisting}
\end{tcolorbox}

\begin{tcolorbox}[outbox, title={\textbf{Output} (\texttt{get\_gt\_stats})  }]
\begin{lstlisting}
GT point-cloud stats: n_points=32678, bbox=(X: -4.748536 to 93.898468, Y: -8.997203 to 8.997203, Z: -8.999602 to 8.999444), center=[39.022023, 0.023948, -0.036176], mean_radius=25.689275, max_radius=54.911993.
\end{lstlisting}
\end{tcolorbox}

\begin{tcolorbox}[toolbox, title={\textbf{Agent} $\to$ \texttt{render\_gt}}]
\begin{lstlisting}
{
  "azimuth": 0,
  "polar_angle": 0,
  "radial": 1
}
\end{lstlisting}
\end{tcolorbox}

\begin{tcolorbox}[outbox, title={\textbf{Output} (\texttt{render\_gt})}]
\footnotesize Render gt from view polar\_angle=0.0, azimuth=0.0, radial=1.0.

\centering
\includegraphics[width=0.4\linewidth]{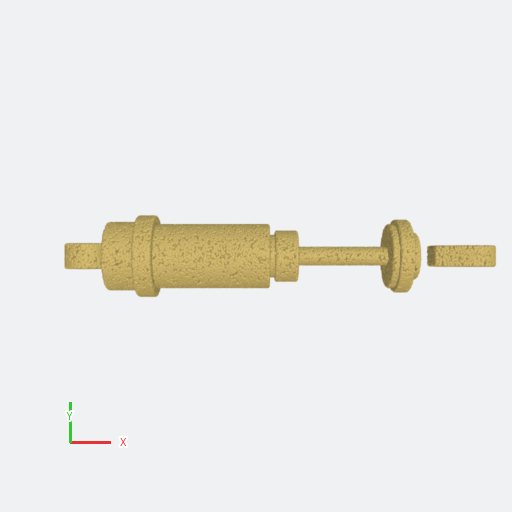}
\end{tcolorbox}

\begin{tcolorbox}[toolbox, title={\textbf{Agent} $\to$ \texttt{render\_gt}}]
\begin{lstlisting}
{
  "azimuth": 0,
  "polar_angle": 90,
  "radial": 1
}
\end{lstlisting}
\end{tcolorbox}

\begin{tcolorbox}[outbox, title={\textbf{Output} (\texttt{render\_gt})}]
\footnotesize Render gt from view polar\_angle=90.0, azimuth=0.0, radial=1.0.

\centering
\includegraphics[width=0.4\linewidth]{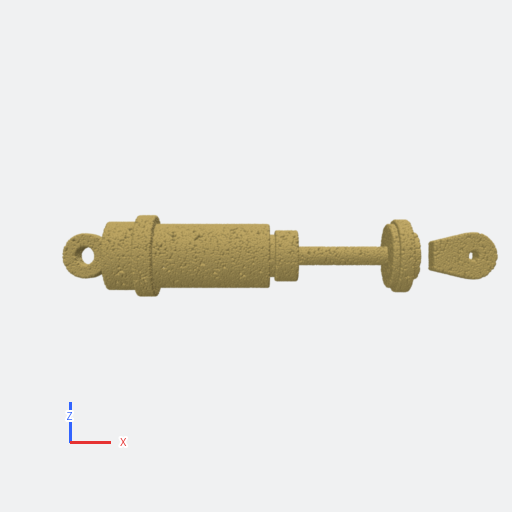}
\end{tcolorbox}

\begin{tcolorbox}[toolbox, title={\textbf{Agent} $\to$ \texttt{render\_gt}}]
\begin{lstlisting}
{
  "azimuth": 90,
  "polar_angle": 90,
  "radial": 1
}
\end{lstlisting}
\end{tcolorbox}

\begin{tcolorbox}[outbox, title={\textbf{Output} (\texttt{render\_gt})}]
\footnotesize Render gt from view polar\_angle=90.0, azimuth=90.0, radial=1.0.

\centering
\includegraphics[width=0.4\linewidth]{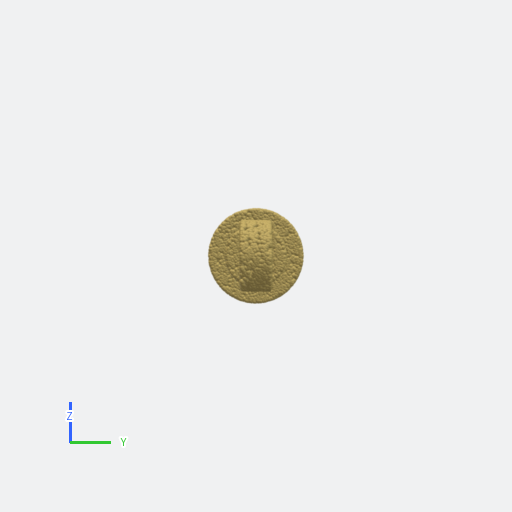}
\end{tcolorbox}

\begin{tcolorbox}[toolbox, title={\textbf{Agent} $\to$ \texttt{execute\_inspection\_code\_gt}}]
\begin{lstlisting}[language=Python]
import numpy as np
x = gt_points[:, 0]
y = gt_points[:, 1]
z = gt_points[:, 2]

# Bin the X coordinates to find the main cylindrical segments
hist, bins = np.histogram(x, bins=50)
print("X distribution:")
for i in range(len(hist)):
    if hist[i] > 0:
        print(f"X in [{bins[i]:.2f}, {bins[i+1]:.2f}]: {hist[i]} points")
\end{lstlisting}
\end{tcolorbox}

\begin{tcolorbox}[outbox, title={\textbf{Output} (\texttt{execute\_inspection\_code\_gt})  }]
\begin{lstlisting}
Python code executed successfully, here is the output: X distribution:
X in [-4.75, -2.78]: 531 points
X in [-2.78, -0.80]: 642 points
X in [-0.80, 1.17]: 539 points
X in [1.17, 3.14]: 618 points
X in [3.14, 5.12]: 406 points
X in [5.12, 7.09]: 1894 points
X in [7.09, 9.06]: 760 points
X in [9.06, 11.03]: 713 points
X in [11.03, 13.01]: 1424 points
X in [13.01, 14.98]: 910 points
X in [14.98, 16.95]: 1549 points
X in [16.95, 18.93]: 685 points
X in [18.93, 20.90]: 701 points
X in [20.90, 22.87]: 719 points
X in [22.87, 24.85]: 715 points
X in [24.85, 26.82]: 667 points
X in [26.82, 28.79]: 690 points
X in [28.79, 30.76]: 702 points
X in [30.76, 32.74]: 682 points
X in [32.74, 34.71]: 660 points
X in [34.71, 36.68]: 679 points
X in [36.68, 38.66]: 718 points
X in [38.66, 40.63]: 694 points
X in [40.63, 42.60]: 1363 points
X in [42.60, 44.57]: 751 points
X in [44.57, 46.55]: 541 points
X in [46.55, 48.52]: 1179 points
X in [48.52, 50.49]: 178 points
X in [50.49, 52.47]: 171 points
X in [52.47, 54.44]: 159 points
X in [54.44, 56.41]: 175 points
X in [56.41, 58.39]: 197 points
X in [58.39, 60.36]: 162 points
X in [60.36, 62.33]: 178 points
X in [62.33, 64.30]: 170 points
X in [64.30, 66.28]: 170 points
X in [66.28, 68.25]: 176 points
X in [68.25, 70.22]: 1503 points
X in [70.22, 72.20]: 1175 points
X in [72.20, 74.17]: 1790 points
X in [74.17, 76.14]: 1014 points
X in [78.11, 80.09]: 217 points
X in [80.09, 82.06]: 343 points
X in [82.06, 84.03]: 368 points
X in [84.03, 86.01]: 382 points
X in [86.01, 87.98]: 516 points
X in [87.98, 89.95]: 518 points
X in [89.95, 91.93]: 503 points
X in [91.93, 93.90]: 481 points
\end{lstlisting}
\end{tcolorbox}

\begin{tcolorbox}[toolbox, title={\textbf{Agent} $\to$ \texttt{execute\_inspection\_code\_gt}}]
\begin{lstlisting}[language=Python]
import numpy as np
x = gt_points[:, 0]
y = gt_points[:, 1]
z = gt_points[:, 2]
r = np.sqrt(y**2 + z**2)

x_segments = [
    (-4.75, 0),
    (0, 3.14),
    (3.14, 7),
    (7, 11),
    (11, 40.6),
    (40.6, 44.5),
    (44.5, 48.5),
    (48.5, 68),
    (68, 71),
    (71, 74),
    (74, 76.14),
    (78, 80),
    (80, 93.9)
]

print("Radii and Y/Z extents per segment:")
for xmin, xmax in x_segments:
    mask = (x >= xmin) & (x <= xmax)
    if np.sum(mask) > 0:
        pts = gt_points[mask]
        rs = r[mask]
        print(f"X [{xmin:.2f}, {xmax:.2f}]: max_R={np.max(rs):.2f}, mean_R={np.mean(rs):.2f}, max_Y={np.max(pts[:,1]):.2f}, min_Y={np.min(pts[:,1]):.2f}, max_Z={np.max(pts[:,2]):.2f}, min_Z={np.min(pts[:,2]):.2f}")
\end{lstlisting}
\end{tcolorbox}

\begin{tcolorbox}[outbox, title={\textbf{Output} (\texttt{execute\_inspection\_code\_gt})  }]
\begin{lstlisting}
Python code executed successfully, here is the output: Radii and Y/Z extents per segment:
X [-4.75, 0.00]: max_R=5.35, mean_R=3.15, max_Y=2.50, min_Y=-2.50, max_Z=4.75, min_Z=-4.75
X [0.00, 3.14]: max_R=5.35, mean_R=3.57, max_Y=2.50, min_Y=-2.50, max_Z=4.75, min_Z=-4.75
X [3.14, 7.00]: max_R=7.50, mean_R=5.69, max_Y=7.50, min_Y=-7.50, max_Z=7.50, min_Z=-7.50
X [7.00, 11.00]: max_R=7.50, mean_R=7.50, max_Y=7.50, min_Y=-7.50, max_Z=7.50, min_Z=-7.50
X [11.00, 40.60]: max_R=9.00, mean_R=7.41, max_Y=9.00, min_Y=-9.00, max_Z=9.00, min_Z=-9.00
X [40.60, 44.50]: max_R=7.00, mean_R=5.64, max_Y=7.00, min_Y=-7.00, max_Z=7.00, min_Z=-7.00
X [44.50, 48.50]: max_R=5.50, mean_R=4.84, max_Y=5.50, min_Y=-5.50, max_Z=5.50, min_Z=-5.50
X [48.50, 68.00]: max_R=1.75, mean_R=1.75, max_Y=1.75, min_Y=-1.75, max_Z=1.75, min_Z=-1.75
X [68.00, 71.00]: max_R=7.00, mean_R=5.14, max_Y=7.00, min_Y=-7.00, max_Z=7.00, min_Z=-7.00
X [71.00, 74.00]: max_R=8.00, mean_R=7.28, max_Y=8.00, min_Y=-8.00, max_Z=8.00, min_Z=-8.00
X [74.00, 76.14]: max_R=5.00, mean_R=3.95, max_Y=5.00, min_Y=-5.00, max_Z=5.00, min_Z=-5.00
X [78.00, 80.00]: max_R=3.53, mean_R=1.88, max_Y=1.97, min_Y=-1.98, max_Z=2.99, min_Z=-2.99
X [80.00, 93.90]: max_R=5.38, mean_R=3.11, max_Y=2.00, min_Y=-2.00, max_Z=5.00, min_Z=-5.00
\end{lstlisting}
\end{tcolorbox}

\begin{tcolorbox}[toolbox, title={\textbf{Agent} $\to$ \texttt{execute\_inspection\_code\_gt}}]
\begin{lstlisting}[language=Python]
import numpy as np
x = gt_points[:, 0]
y = gt_points[:, 1]
z = gt_points[:, 2]

left_tab = gt_points[x < 4]
right_tab = gt_points[x > 77]

# check left tab shape
print(f"Left tab bounds: X {np.min(left_tab[:,0]):.2f} to {np.max(left_tab[:,0]):.2f}")
print(f"Left tab Y bounds: {np.min(left_tab[:,1]):.2f} to {np.max(left_tab[:,1]):.2f}")
print(f"Left tab Z bounds: {np.min(left_tab[:,2]):.2f} to {np.max(left_tab[:,2]):.2f}")

# Check for a hole in the left tab
r_left_yz = np.sqrt(left_tab[:,1]**2 + left_tab[:,2]**2)
print(f"Left tab min YZ radius (if centered): {np.min(r_left_yz):.2f}")

# Try to find cylinder hole along Y
left_y_inner = []
for p in left_tab:
    if abs(p[1]) < 2.4:
        left_y_inner.append(p)
left_y_inner = np.array(left_y_inner)
if len(left_y_inner) > 0:
    r_xz = np.sqrt((left_y_inner[:,0]-0)**2 + left_y_inner[:,2]**2)
    print(f"Left tab hole radius approx centered at X=0, Z=0: min={np.min(r_xz):.2f}, mean={np.mean(r_xz):.2f}")

# right tab
print(f"Right tab bounds: X {np.min(right_tab[:,0]):.2f} to {np.max(right_tab[:,0]):.2f}")
print(f"Right tab Y bounds: {np.min(right_tab[:,1]):.2f} to {np.max(right_tab[:,1]):.2f}")
print(f"Right tab Z bounds: {np.min(right_tab[:,2]):.2f} to {np.max(right_tab[:,2]):.2f}")

right_inner = right_tab[abs(right_tab[:,1]) < 1.9]
if len(right_inner) > 0:
    r_xz_right = np.sqrt((right_inner[:,0]-89)**2 + right_inner[:,2]**2)
    print(f"Right tab hole radius approx centered at X=89, Z=0: min={np.min(r_xz_right):.2f}, max={np.max(r_xz_right):.2f}")
\end{lstlisting}
\end{tcolorbox}

\begin{tcolorbox}[outbox, title={\textbf{Output} (\texttt{execute\_inspection\_code\_gt})  }]
\begin{lstlisting}
Python code executed successfully, here is the output: Left tab bounds: X -4.75 to 3.99
Left tab Y bounds: -2.50 to 2.50
Left tab Z bounds: -4.75 to 4.75
Left tab min YZ radius (if centered): 0.12
Left tab hole radius approx centered at X=0, Z=0: min=2.50, mean=3.85
Right tab bounds: X 80.00 to 93.90
Right tab Y bounds: -2.00 to 2.00
Right tab Z bounds: -5.00 to 5.00
Right tab hole radius approx centered at X=89, Z=0: min=1.40, max=9.48
\end{lstlisting}
\end{tcolorbox}

\begin{tcolorbox}[toolbox, title={\textbf{Agent} $\to$ \texttt{execute\_inspection\_code\_gt}}]
\begin{lstlisting}[language=Python]
import numpy as np
x = gt_points[:, 0]
y = gt_points[:, 1]
z = gt_points[:, 2]

# Left hole center
left_tab = gt_points[(x < 4) & (np.abs(y) < 2.4)]
r_xz_left = np.sqrt(left_tab[:,0]**2 + left_tab[:,2]**2)
hole_pts_left = left_tab[r_xz_left < 3.0]
if len(hole_pts_left) > 0:
    print(f"Left hole radius centered at (0,0): {np.mean(np.sqrt(hole_pts_left[:,0]**2 + hole_pts_left[:,2]**2)):.2f}")

# Right hole center
right_tab = gt_points[(x > 80) & (np.abs(y) < 1.9)]
# guess center X by looking at max X
c_x = 93.90 - 5.0
r_xz_right = np.sqrt((right_tab[:,0]-c_x)**2 + right_tab[:,2]**2)
hole_pts_right = right_tab[r_xz_right < 3.0]
if len(hole_pts_right) > 0:
    print(f"Right hole radius centered at ({c_x:.2f},0): {np.mean(np.sqrt((hole_pts_right[:,0]-c_x)**2 + hole_pts_right[:,2]**2)):.2f}")
    
# check exact max X
print("Max X:", np.max(x))
\end{lstlisting}
\end{tcolorbox}

\begin{tcolorbox}[outbox, title={\textbf{Output} (\texttt{execute\_inspection\_code\_gt})  }]
\begin{lstlisting}
Python code executed successfully, here is the output: Left hole radius centered at (0,0): 2.50
Right hole radius centered at (88.90,0): 1.50
Max X: 93.89846801757812
\end{lstlisting}
\end{tcolorbox}

\begin{tcolorbox}[toolbox, title={\textbf{Agent} $\to$ \texttt{execute\_inspection\_code\_gt}}]
\begin{lstlisting}[language=Python]
import numpy as np
x = gt_points[:, 0]
y = gt_points[:, 1]
z = gt_points[:, 2]

# Segment X=0 to 11
for xmin, xmax in [(0, 3), (3, 4), (4, 7), (7, 11)]:
    mask = (x >= xmin) & (x < xmax)
    if np.sum(mask) > 0:
        pts = gt_points[mask]
        print(f"X [{xmin:.1f}, {xmax:.1f}]:")
        r_yz = np.sqrt(pts[:,1]**2 + pts[:,2]**2)
        print(f"  R_YZ min={np.min(r_yz):.2f}, max={np.max(r_yz):.2f}, mean={np.mean(r_yz):.2f}")
        # check if it is part of the tab
        if xmax <= 4:
            print(f"  Y min={np.min(pts[:,1]):.2f}, max={np.max(pts[:,1]):.2f}")
\end{lstlisting}
\end{tcolorbox}

\begin{tcolorbox}[outbox, title={\textbf{Output} (\texttt{execute\_inspection\_code\_gt})  }]
\begin{lstlisting}
Python code executed successfully, here is the output: X [0.0, 3.0]:
  R_YZ min=0.21, max=5.35, mean=3.57
  Y min=-2.50, max=2.50
X [3.0, 4.0]:
  R_YZ min=2.50, max=4.33, mean=3.36
  Y min=-2.50, max=2.50
X [4.0, 7.0]:
  R_YZ min=2.50, max=7.50, mean=5.90
X [7.0, 11.0]:
  R_YZ min=7.50, max=7.50, mean=7.50
\end{lstlisting}
\end{tcolorbox}

\begin{tcolorbox}[toolbox, title={\textbf{Agent} $\to$ \texttt{execute\_inspection\_code\_gt}}]
\begin{lstlisting}[language=Python]
import numpy as np
x = gt_points[:, 0]
r = np.sqrt(gt_points[:, 1]**2 + gt_points[:, 2]**2)

cyl_75 = gt_points[np.abs(r - 7.5) < 0.1]
print(f"Cylinder R=7.5 bounds: X {np.min(cyl_75[:,0]):.2f} to {np.max(cyl_75[:,0]):.2f}")

cyl_90 = gt_points[np.abs(r - 9.0) < 0.1]
if len(cyl_90) > 0:
    print(f"Cylinder R=9.0 bounds: X {np.min(cyl_90[:,0]):.2f} to {np.max(cyl_90[:,0]):.2f}")

cyl_70 = gt_points[np.abs(r - 7.0) < 0.1]
if len(cyl_70) > 0:
    print(f"Cylinder R=7.0 bounds: X {np.min(cyl_70[:,0]):.2f} to {np.max(cyl_70[:,0]):.2f}")

cyl_55 = gt_points[np.abs(r - 5.5) < 0.1]
if len(cyl_55) > 0:
    print(f"Cylinder R=5.5 bounds: X {np.min(cyl_55[:,0]):.2f} to {np.max(cyl_55[:,0]):.2f}")

cyl_175 = gt_points[np.abs(r - 1.75) < 0.1]
if len(cyl_175) > 0:
    print(f"Cylinder R=1.75 bounds: X {np.min(cyl_175[:,0]):.2f} to {np.max(cyl_175[:,0]):.2f}")

cyl_80 = gt_points[np.abs(r - 8.0) < 0.1]
if len(cyl_80) > 0:
    print(f"Cylinder R=8.0 bounds: X {np.min(cyl_80[:,0]):.2f} to {np.max(cyl_80[:,0]):.2f}")
    
cyl_50 = gt_points[np.abs(r - 5.0) < 0.1]
if len(cyl_50) > 0:
    print(f"Cylinder R=5.0 bounds: X {np.min(cyl_50[:,0]):.2f} to {np.max(cyl_50[:,0]):.2f}")
\end{lstlisting}
\end{tcolorbox}

\begin{tcolorbox}[outbox, title={\textbf{Output} (\texttt{execute\_inspection\_code\_gt})  }]
\begin{lstlisting}
Python code executed successfully, here is the output: Cylinder R=7.5 bounds: X 5.25 to 73.65
Cylinder R=9.0 bounds: X 12.25 to 15.75
Cylinder R=7.0 bounds: X 5.25 to 73.65
Cylinder R=5.5 bounds: X 5.25 to 73.65
Cylinder R=1.75 bounds: X -4.72 to 93.90
Cylinder R=8.0 bounds: X 12.25 to 73.65
Cylinder R=5.0 bounds: X -2.14 to 90.89
\end{lstlisting}
\end{tcolorbox}

\begin{tcolorbox}[toolbox, title={\textbf{Agent} $\to$ \texttt{execute\_inspection\_code\_gt}}]
\begin{lstlisting}[language=Python]
import numpy as np
x = gt_points[:, 0]
r = np.sqrt(gt_points[:, 1]**2 + gt_points[:, 2]**2)

x_vals = np.linspace(4, 78, 200)
radii = []
for xv in x_vals:
    mask = (x > xv - 0.2) & (x < xv + 0.2)
    if np.sum(mask) > 0:
        radii.append(np.max(r[mask]))
    else:
        radii.append(0)

print("Radius profile:")
current_r = round(radii[0], 2)
start_x = x_vals[0]
for xv, rad in zip(x_vals, radii):
    r_round = round(rad, 2)
    if abs(r_round - current_r) > 0.2:
        print(f"X {start_x:.2f} to {xv:.2f}: max_R = {current_r}")
        current_r = r_round
        start_x = xv
print(f"X {start_x:.2f} to {x_vals[-1]:.2f}: max_R = {current_r}")
\end{lstlisting}
\end{tcolorbox}

\begin{tcolorbox}[outbox, title={\textbf{Output} (\texttt{execute\_inspection\_code\_gt})  }]
\begin{lstlisting}
Python code executed successfully, here is the output: Radius profile:
X 4.00 to 5.12: max_R = 3.9
X 5.12 to 12.18: max_R = 7.5
X 12.18 to 16.27: max_R = 9.0
X 16.27 to 42.30: max_R = 7.0
X 42.30 to 43.79: max_R = 4.5
X 43.79 to 48.62: max_R = 5.5
X 48.62 to 69.82: max_R = 1.75
X 69.82 to 71.31: max_R = 7.0
X 71.31 to 73.91: max_R = 8.0
X 73.91 to 76.14: max_R = 5.0
X 76.14 to 78.00: max_R = 0
\end{lstlisting}
\end{tcolorbox}

\begin{tcolorbox}[toolbox, title={\textbf{Agent} $\to$ \texttt{execute\_inspection\_code\_gt}}]
\begin{lstlisting}[language=Python]
import numpy as np
x = gt_points[:, 0]
r = np.sqrt(gt_points[:, 1]**2 + gt_points[:, 2]**2)

# Find edges of max_R changes
# R=7.5
cyl_75 = gt_points[(r > 7.4) & (r < 7.6)]
print("R=7.5 cylinder bounds:", np.min(cyl_75[:,0]), np.max(cyl_75[:,0]))

# R=9.0
cyl_90 = gt_points[(r > 8.9) & (r < 9.1)]
print("R=9.0 cylinder bounds:", np.min(cyl_90[:,0]), np.max(cyl_90[:,0]))

# R=7.0
cyl_70 = gt_points[(r > 6.9) & (r < 7.1)]
print("R=7.0 cylinder bounds:", np.min(cyl_70[:,0]), np.max(cyl_70[:,0]))

# R=5.5
cyl_55 = gt_points[(r > 5.4) & (r < 5.6)]
print("R=5.5 cylinder bounds:", np.min(cyl_55[:,0]), np.max(cyl_55[:,0]))

# R=8.0
cyl_80 = gt_points[(r > 7.9) & (r < 8.1)]
if len(cyl_80) > 0:
    print("R=8.0 cylinder bounds:", np.min(cyl_80[:,0]), np.max(cyl_80[:,0]))

# R=5.0
cyl_50 = gt_points[(r > 4.9) & (r < 5.1)]
if len(cyl_50) > 0:
    print("R=5.0 cylinder bounds:", np.min(cyl_50[:,0]), np.max(cyl_50[:,0]))

# Look closely at X=40 to 50
print("Points around X=42.5:")
mask = (x > 42.4) & (x < 42.6)
print(np.max(r[mask]))

mask = (x > 44.4) & (x < 44.6)
print(np.max(r[mask]))

# R=1.75
cyl_175 = gt_points[(r > 1.7) & (r < 1.8)]
if len(cyl_175) > 0:
    print("R=1.75 cylinder bounds (X):", np.min(cyl_175[:,0]), np.max(cyl_175[:,0]))
\end{lstlisting}
\end{tcolorbox}

\begin{tcolorbox}[outbox, title={\textbf{Output} (\texttt{execute\_inspection\_code\_gt})  }]
\begin{lstlisting}
Python code executed successfully, here is the output: R=7.5 cylinder bounds: 5.25 73.6500015258789
R=9.0 cylinder bounds: 12.25 15.75
R=7.0 cylinder bounds: 5.25 73.6500015258789
R=5.5 cylinder bounds: 5.25 73.6500015258789
R=8.0 cylinder bounds: 12.25 73.6500015258789
R=5.0 cylinder bounds: -2.1392457485198975 90.8900375366211
Points around X=42.5:
4.499907535789225
5.499994255781197
R=1.75 cylinder bounds (X): -4.717474460601807 93.8698959350586
\end{lstlisting}
\end{tcolorbox}

\begin{tcolorbox}[toolbox, title={\textbf{Agent} $\to$ \texttt{execute\_inspection\_code\_gt}}]
\begin{lstlisting}[language=Python]
import numpy as np
x = gt_points[:, 0]
y = gt_points[:, 1]
z = gt_points[:, 2]

# left tab details
print("Left tab min X:", np.min(x[(y > -2) & (y < 2)]))
left_z_max = np.max(z[x < 0])
print("Left tab max Z:", left_z_max)

# right tab details
right_tab = gt_points[x > 78]
print("Right tab min X:", np.min(right_tab[:,0]))
print("Right tab max X:", np.max(right_tab[:,0]))
print("Right tab max Z:", np.max(right_tab[:,2]))
print("Right tab min Z:", np.min(right_tab[:,2]))

right_tab_cyl = right_tab[x > 88.9]
r_right_cyl = np.sqrt((right_tab_cyl[:,0]-88.9)**2 + right_tab_cyl[:,2]**2)
print("Right tab outer R_XZ (centered at 88.9):", np.max(r_right_cyl))
print("Right tab Y thickness:", np.max(right_tab[:,1]) - np.min(right_tab[:,1]))

# What is between X=76 and X=80? 
gap = gt_points[(x > 76.2) & (x < 79.9)]
if len(gap) > 0:
    print("Gap points YZ max R:", np.max(np.sqrt(gap[:,1]**2 + gap[:,2]**2)))
else:
    print("No points between 76.2 and 79.9")
\end{lstlisting}
\end{tcolorbox}

\begin{tcolorbox}[outbox, title={\textbf{Output} (\texttt{execute\_inspection\_code\_gt})  }]
\begin{lstlisting}
Output: Left tab min X: -4.748536109924316
Left tab max Z: 4.749880313873291
Right tab min X: 80.0
Right tab max X: 93.89846801757812
Right tab max Z: 4.9993577003479
Right tab min Z: -4.999666213989258

Error: Traceback (most recent call last):
  File ".../8.py", line 21, in <module>
    right_tab_cyl = right_tab[x > 88.9]
                    ~~~~~~~~~^^^^^^^^^^
IndexError: boolean index did not match indexed array along axis 0; size of axis is 3328 but size of corresponding boolean axis is 32678
\end{lstlisting}
\end{tcolorbox}

\begin{tcolorbox}[toolbox, title={\textbf{Agent} $\to$ \texttt{execute\_inspection\_code\_gt}}]
\begin{lstlisting}[language=Python]
import numpy as np
x = gt_points[:, 0]
y = gt_points[:, 1]
z = gt_points[:, 2]
r = np.sqrt(y**2 + z**2)

# Check left tab connection to main body
print("Left tab thickness (Y):", np.max(gt_points[x < -1][:,1]) - np.min(gt_points[x < -1][:,1]))
print("Left tab width (Z):", np.max(gt_points[x < -1][:,2]) - np.min(gt_points[x < -1][:,2]))

# Main body first segment
seg1 = gt_points[(x > 4.5) & (x < 6.5)]
print("First cylinder radius:", np.max(np.sqrt(seg1[:,1]**2 + seg1[:,2]**2)))

# Let's get the exact X positions of the face boundaries
# Compute the X coordinates of all points with normals pointing in X direction
# We can do this by finding the most common X coordinates
x_rounded = np.round(x, 2)
unique_x, counts = np.unique(x_rounded, return_counts=True)
# Sort by counts
sorted_indices = np.argsort(counts)[::-1]
print("Most frequent X coordinates (indicating planar faces normal to X):")
for i in range(15):
    print(f"X = {unique_x[sorted_indices[i]]:.2f}, count = {counts[sorted_indices[i]]}")
\end{lstlisting}
\end{tcolorbox}

\begin{tcolorbox}[outbox, title={\textbf{Output} (\texttt{execute\_inspection\_code\_gt})  }]
\begin{lstlisting}
Python code executed successfully, here is the output: Left tab thickness (Y): 5.0
Left tab width (Z): 9.267926216125488
First cylinder radius: 7.49999446721806
Most frequent X coordinates (indicating planar faces normal to X):
X = 5.25, count = 1176
X = 69.65, count = 1157
X = 73.65, count = 1021
X = 15.75, count = 788
X = 41.75, count = 715
X = 48.25, count = 671
X = 75.65, count = 634
X = 12.25, count = 614
X = 71.15, count = 404
X = 43.75, count = 243
X = 80.00, count = 202
X = -2.50, count = 18
X = 93.89, count = 18
X = 2.50, count = 14
X = 93.90, count = 13
\end{lstlisting}
\end{tcolorbox}

\begin{tcolorbox}[toolbox, title={\textbf{Agent} $\to$ \texttt{execute\_inspection\_code\_gt}}]
\begin{lstlisting}[language=Python]
import numpy as np
x = gt_points[:, 0]
y = gt_points[:, 1]
z = gt_points[:, 2]
r = np.sqrt(y**2 + z**2)

# Check points between X=0 and X=5.25
seg = gt_points[(x > 0) & (x < 5.20)]
print("X=0 to 5.25 stats:")
print("Max R_YZ:", np.max(np.sqrt(seg[:,1]**2 + seg[:,2]**2)))
print("Max Y:", np.max(seg[:,1]), "Min Y:", np.min(seg[:,1]))
print("Max Z:", np.max(seg[:,2]), "Min Z:", np.min(seg[:,2]))

# Is it a cylinder? 
r_seg = np.sqrt(seg[:,1]**2 + seg[:,2]**2)
print("Unique radii (rounded):", np.unique(np.round(r_seg, 1)))

# Let's check X=0 to 5.25 points:
print("X range where R > 3.0:", np.min(seg[r_seg > 3.0][:,0]), np.max(seg[r_seg > 3.0][:,0]))
\end{lstlisting}
\end{tcolorbox}

\begin{tcolorbox}[outbox, title={\textbf{Output} (\texttt{execute\_inspection\_code\_gt})  }]
\begin{lstlisting}
Python code executed successfully, here is the output: X=0 to 5.25 stats:
Max R_YZ: 5.348333471291127
Max Y: 2.5 Min Y: -2.5
Max Z: 4.748746395111084 Min Z: -4.748987197875977
Unique radii (rounded): [0.2 0.4 0.5 0.6 0.7 0.8 0.9 1.  1.1 1.2 1.3 1.4 1.5 1.6 1.7 1.8 1.9 2.
 2.1 2.2 2.3 2.4 2.5 2.6 2.7 2.8 2.9 3.  3.1 3.2 3.3 3.4 3.5 3.6 3.7 3.8
 3.9 4.  4.1 4.2 4.3 4.4 4.5 4.6 4.7 4.8 4.9 5.  5.1 5.2 5.3]
X range where R > 3.0: 0.003023245371878147 5.196933269500732
\end{lstlisting}
\end{tcolorbox}

\begin{tcolorbox}[toolbox, title={\textbf{Agent} $\to$ \texttt{execute\_inspection\_code\_gt}}]
\begin{lstlisting}[language=Python]
import numpy as np
x = gt_points[:, 0]
y = gt_points[:, 1]
z = gt_points[:, 2]
r = np.sqrt(y**2 + z**2)

x_faces = [5.25, 12.25, 15.75, 41.75, 43.75, 48.25, 69.65, 71.15, 73.65, 75.65, 80.0]

print("Cylinder segments:")
for i in range(len(x_faces)-1):
    x1, x2 = x_faces[i], x_faces[i+1]
    mid_x = (x1 + x2) / 2
    mask = (x > x1+0.1) & (x < x2-0.1)
    if np.sum(mask) > 0:
        pts = gt_points[mask]
        rs = r[mask]
        # Find the dominant outer radius
        hist, bins = np.histogram(rs, bins=50)
        max_r_bin = bins[np.argmax(hist)]
        print(f"X {x1:.2f} to {x2:.2f} (len {x2-x1:.2f}): max_R = {np.max(rs):.2f}, dominant_R ~ {max_r_bin:.2f}")
    else:
        print(f"X {x1:.2f} to {x2:.2f}: no points")
\end{lstlisting}
\end{tcolorbox}

\begin{tcolorbox}[outbox, title={\textbf{Output} (\texttt{execute\_inspection\_code\_gt})  }]
\begin{lstlisting}
Python code executed successfully, here is the output: Cylinder segments:
X 5.25 to 12.25 (len 7.00): max_R = 7.50, dominant_R ~ 7.50
X 12.25 to 15.75 (len 3.50): max_R = 9.00, dominant_R ~ 9.00
X 15.75 to 41.75 (len 26.00): max_R = 7.00, dominant_R ~ 7.00
X 41.75 to 43.75 (len 2.00): max_R = 4.50, dominant_R ~ 4.50
X 43.75 to 48.25 (len 4.50): max_R = 5.50, dominant_R ~ 5.50
X 48.25 to 69.65 (len 21.40): max_R = 1.75, dominant_R ~ 1.75
X 69.65 to 71.15 (len 1.50): max_R = 7.00, dominant_R ~ 7.00
X 71.15 to 73.65 (len 2.50): max_R = 8.00, dominant_R ~ 8.00
X 73.65 to 75.65 (len 2.00): max_R = 5.00, dominant_R ~ 5.00
X 75.65 to 80.00: no points
\end{lstlisting}
\end{tcolorbox}

\begin{tcolorbox}[toolbox, title={\textbf{Agent} $\to$ \texttt{execute\_inspection\_code\_gt}}]
\begin{lstlisting}[language=Python]
import numpy as np
x = gt_points[:, 0]
gap_pts = gt_points[(x > 75.60) & (x < 80.05)]
print("Number of points between 75.6 and 80.05:", len(gap_pts))
if len(gap_pts) > 0:
    print("Min X:", np.min(gap_pts[:,0]))
    print("Max X:", np.max(gap_pts[:,0]))
    r = np.sqrt(gap_pts[:,1]**2 + gap_pts[:,2]**2)
    print("Max R:", np.max(r))
    print("Min R:", np.min(r))
    
# Let's check X=76.14. Earlier we had X [74.00, 76.14]: max_R=5.00
# And then X [78.00, 80.00]: max_R=3.53
\end{lstlisting}
\end{tcolorbox}

\begin{tcolorbox}[outbox, title={\textbf{Output} (\texttt{execute\_inspection\_code\_gt})  }]
\begin{lstlisting}
Python code executed successfully, here is the output: Number of points between 75.6 and 80.05: 853
Min X: 75.60138702392578
Max X: 80.04944610595703
Max R: 4.999894645417447
Min R: 0.17589446602171624
\end{lstlisting}
\end{tcolorbox}

\begin{tcolorbox}[toolbox, title={\textbf{Agent} $\to$ \texttt{execute\_inspection\_code\_gt}}]
\begin{lstlisting}[language=Python]
import numpy as np
x = gt_points[:, 0]
r = np.sqrt(gt_points[:,1]**2 + gt_points[:,2]**2)

gap_pts = gt_points[(x > 75.65) & (x < 80.0)]
if len(gap_pts) > 0:
    for xv in np.linspace(75.65, 80.0, 15):
        mask = (x > xv - 0.1) & (x < xv + 0.1)
        if np.sum(mask) > 0:
            print(f"X around {xv:.2f}: max R = {np.max(r[mask]):.2f}")
        else:
            print(f"X around {xv:.2f}: no points")
\end{lstlisting}
\end{tcolorbox}

\begin{tcolorbox}[outbox, title={\textbf{Output} (\texttt{execute\_inspection\_code\_gt})  }]
\begin{lstlisting}
Python code executed successfully, here is the output: X around 75.65: max R = 5.00
X around 75.96: no points
X around 76.27: no points
X around 76.58: no points
X around 76.89: no points
X around 77.20: no points
X around 77.51: no points
X around 77.83: no points
X around 78.14: no points
X around 78.45: no points
X around 78.76: no points
X around 79.07: no points
X around 79.38: no points
X around 79.69: no points
X around 80.00: max R = 3.53
\end{lstlisting}
\end{tcolorbox}

\begin{tcolorbox}[toolbox, title={\textbf{Agent} $\to$ \texttt{render\_gt}}]
\begin{lstlisting}
{
  "azimuth": 90,
  "polar_angle": 90,
  "radial": 1
}
\end{lstlisting}
\end{tcolorbox}

\begin{tcolorbox}[outbox, title={\textbf{Output} (\texttt{render\_gt})}]
\footnotesize Render gt from view polar\_angle=90.0, azimuth=90.0, radial=1.0.

\centering
\includegraphics[width=0.4\linewidth]{data/input/history/pc_gemini_all/fusion360/36920_08b32825_0000/investigator/renders/0/gt_view_p+090_a+090_r1.000.png}
\end{tcolorbox}

\begin{tcolorbox}[toolbox, title={\textbf{Agent} $\to$ \texttt{render\_gt}}]
\begin{lstlisting}
{
  "azimuth": 0,
  "polar_angle": 90,
  "radial": 1
}
\end{lstlisting}
\end{tcolorbox}

\begin{tcolorbox}[outbox, title={\textbf{Output} (\texttt{render\_gt})}]
\footnotesize Render gt from view polar\_angle=90.0, azimuth=0.0, radial=1.0.

\centering
\includegraphics[width=0.4\linewidth]{data/input/history/pc_gemini_all/fusion360/36920_08b32825_0000/investigator/renders/0/gt_view_p+090_a+000_r1.000.png}
\end{tcolorbox}

\begin{tcolorbox}[toolbox, title={\textbf{Agent} $\to$ \texttt{execute\_inspection\_code\_gt}}]
\begin{lstlisting}[language=Python]
import numpy as np
x = gt_points[:, 0]
r = np.sqrt(gt_points[:, 1]**2 + gt_points[:, 2]**2)

# Looking closely at the right tab and its hole
right_tab = gt_points[x > 80.0]

print("Right tab min X:", np.min(right_tab[:,0]))
print("Right tab max X:", np.max(right_tab[:,0]))
# Find cylinder part of the tab:
# It seems there's a hole through the right tab
tab_hole_pts = right_tab[(right_tab[:,0] > 85.0) & (right_tab[:,0] < 92.0)]
if len(tab_hole_pts) > 0:
    r_tab_xz = np.sqrt((tab_hole_pts[:,0]-88.9)**2 + tab_hole_pts[:,2]**2)
    print("Right tab min radius from center [88.9, 0, 0] in XZ plane:", np.min(r_tab_xz))
    
# Let's search for center of right hole in XZ
from scipy.optimize import minimize
def obj(c):
    return np.std(np.sqrt((right_tab[:,0]-c[0])**2 + (right_tab[:,2]-c[1])**2))
    
# left hole
left_tab = gt_points[x < 5.25]
r_left_xz = np.sqrt((left_tab[:,0]-0)**2 + left_tab[:,2]**2)
print("Left tab outer cylinder radius (centered at X=0, Z=0):", np.max(r_left_xz))
print("Left tab inner hole radius:", np.min(r_left_xz))
\end{lstlisting}
\end{tcolorbox}

\begin{tcolorbox}[outbox, title={\textbf{Output} (\texttt{execute\_inspection\_code\_gt})  }]
\begin{lstlisting}
Python code executed successfully, here is the output: Right tab min X: 80.01214599609375
Right tab max X: 93.89846801757812
Right tab min radius from center [88.9, 0, 0] in XZ plane: 1.4995310167036477
Left tab outer cylinder radius (centered at X=0, Z=0): 6.044192856153932
Left tab inner hole radius: 2.4992229422303804
\end{lstlisting}
\end{tcolorbox}

\begin{tcolorbox}[toolbox, title={\textbf{Agent} $\to$ \texttt{execute\_inspection\_code\_gt}}]
\begin{lstlisting}[language=Python]
import numpy as np
x = gt_points[:, 0]
y = gt_points[:, 1]
z = gt_points[:, 2]

# Search for exact left hole center and right hole center
# Left tab is bounded by [-4.75, 5.25], outer radius is 4.75, inner hole is 2.5. So center is exactly at (0,0) in XZ?
left_hole = gt_points[(x > -1.0) & (x < 1.0) & (y > -2.0) & (y < 2.0)]
r_left = np.sqrt(left_hole[:,0]**2 + left_hole[:,2]**2)
print("Min R_left around (0,0) in XZ:", np.min(r_left))
print("Left hole radius is 2.50")
print("Left tab outer radius is 4.75 (from min X being -4.75 and max Z being 4.75)")

right_tab = gt_points[x > 80.0]
# Right tab X extents: 80.0 to 93.90 (which is 88.9 + 5.0)
# So center is likely at 88.9. 
r_right = np.sqrt((right_tab[:,0]-88.9)**2 + right_tab[:,2]**2)
inner_pts = right_tab[r_right < 3.0]
if len(inner_pts) > 0:
    print("Min R_right around (88.9, 0) in XZ:", np.min(r_right[r_right < 3.0]))
else:
    print("Could not find right hole pts")

print("Right tab thickness (Y):", np.max(right_tab[:,1]) - np.min(right_tab[:,1]))

# What is the shape of the right tab between X=80.0 and X=88.9?
# It connects to X=80.0. What is the Z width at X=80.0?
face_80 = right_tab[(right_tab[:,0] > 80.0) & (right_tab[:,0] < 80.5)]
print("Right tab Z at X=80:", np.min(face_80[:,2]), "to", np.max(face_80[:,2]))
\end{lstlisting}
\end{tcolorbox}

\begin{tcolorbox}[outbox, title={\textbf{Output} (\texttt{execute\_inspection\_code\_gt})  }]
\begin{lstlisting}
Python code executed successfully, here is the output: Min R_left around (0,0) in XZ: 2.4992229422303804
Left hole radius is 2.50
Left tab outer radius is 4.75 (from min X being -4.75 and max Z being 4.75)
Min R_right around (88.9, 0) in XZ: 1.4995310167036477
Right tab thickness (Y): 4.0
Right tab Z at X=80: -3.096710681915283 to 3.1184349060058594
\end{lstlisting}
\end{tcolorbox}

\begin{tcolorbox}[toolbox, title={\textbf{Agent} $\to$ \texttt{execute\_inspection\_code\_gt}}]
\begin{lstlisting}[language=Python]
import numpy as np

# Is there really no rod between 75.65 and 80.0?
# The image shows the rod connecting to a disk, then another gap, then the right tab. 
# Let's check the Z and Y coordinates of points with X in [75.6, 80.1]. 
x = gt_points[:, 0]
gap_pts = gt_points[(x > 75.6) & (x < 80.1)]
print("Gap points count:", len(gap_pts))
if len(gap_pts) > 0:
    for pt in gap_pts[::100]:
        print("X:", pt[0], "Y:", pt[1], "Z:", pt[2])
        
# Notice from a previous query:
# Number of points between 75.6 and 80.05: 853
# Min X: 75.601, Max X: 80.049, Max R: 4.999, Min R: 0.175
# Let's get unique X coordinates in this range.
gap_x = np.round(gap_pts[:,0], 2)
unique_x, counts = np.unique(gap_x, return_counts=True)
print("Unique X coordinates in gap:")
for ux, c in zip(unique_x, counts):
    if c > 10:
        print(f"X = {ux}, count = {c}")

# Maybe there is a thin rod? What is its radius?
r_gap = np.sqrt(gap_pts[:,1]**2 + gap_pts[:,2]**2)
print("Radii present in gap:")
hist, bins = np.histogram(r_gap, bins=20)
for count, bin_start, bin_end in zip(hist, bins[:-1], bins[1:]):
    if count > 0:
        print(f"R between {bin_start:.2f} and {bin_end:.2f}: {count} points")
\end{lstlisting}
\end{tcolorbox}

\begin{tcolorbox}[outbox, title={\textbf{Output} (\texttt{execute\_inspection\_code\_gt})  }]
\begin{lstlisting}
Python code executed successfully, here is the output: Gap points count: 864
X: 75.6500015258789 Y: -1.4602165222167969 Z: 2.224546194076538
X: 75.6500015258789 Y: -2.8833086490631104 Z: 2.828066825866699
X: 75.6500015258789 Y: 1.5364476442337036 Z: 4.117562770843506
X: 75.6500015258789 Y: 3.94831919670105 Z: -1.390109658241272
X: 80.0 Y: 0.850287139415741 Z: 1.6057274341583252
X: 75.6500015258789 Y: -1.7611515522003174 Z: 4.634140491485596
X: 80.0 Y: -1.8797813653945923 Z: 2.448551893234253
X: 75.6500015258789 Y: 0.5578291416168213 Z: -2.6986331939697266
X: 80.0 Y: 1.1032699346542358 Z: -2.232605218887329
Unique X coordinates in gap:
X = 75.65, count = 634
X = 80.0, count = 202
Radii present in gap:
R between 0.18 and 0.42: 9 points
R between 0.42 and 0.66: 22 points
R between 0.66 and 0.90: 22 points
R between 0.90 and 1.14: 25 points
R between 1.14 and 1.38: 31 points
R between 1.38 and 1.62: 36 points
R between 1.62 and 1.86: 59 points
R between 1.86 and 2.11: 47 points
R between 2.11 and 2.35: 51 points
R between 2.35 and 2.59: 48 points
R between 2.59 and 2.83: 63 points
R between 2.83 and 3.07: 60 points
R between 3.07 and 3.31: 37 points
R between 3.31 and 3.55: 48 points
R between 3.55 and 3.79: 46 points
R between 3.79 and 4.04: 44 points
R between 4.04 and 4.28: 51 points
R between 4.28 and 4.52: 40 points
R between 4.52 and 4.76: 53 points
R between 4.76 and 5.00: 72 points
\end{lstlisting}
\end{tcolorbox}

\begin{tcolorbox}[toolbox, title={\textbf{Agent} $\to$ \texttt{execute\_inspection\_code\_gt}}]
\begin{lstlisting}[language=Python]
import numpy as np
x = gt_points[:, 0]
y = gt_points[:, 1]
z = gt_points[:, 2]

# So X=75.65 and X=80.0 are planar faces that bound a gap with no points in between!
# This means the right tab is floating in space, starting at X=80.
# Let's confirm right tab face bounds
# Right tab starts at X=80.0, we know the center of its circular end is at X=88.9, radius 5.0. 
# So its max X is 93.9. 
# Left tab connects to X=5.25. Let's see if left tab has flat faces.
print("Left tab Y bounds:", np.min(gt_points[x < -1][:,1]), np.max(gt_points[x < -1][:,1]))
print("Does left tab start from X=0? No, cylinder centered at X=0, radius 4.75, so min X is -4.75.")
left_tab_faces = gt_points[(x > -0.5) & (x < 5.25)]
left_y = left_tab_faces[:, 1]
left_z = left_tab_faces[:, 2]
print("Left tab Y is constant? Y in [-2.5, 2.5] since thickness is 5.0")
print("Left tab Z at X=5.25:", np.min(left_tab_faces[left_tab_faces[:,0] > 5.2][:,2]), np.max(left_tab_faces[left_tab_faces[:,0] > 5.2][:,2]))

# Let's check X=80.0 face Z range
right_tab_face = gt_points[(x > 79.9) & (x < 80.1)]
print("Right tab face X=80 Z range:", np.min(right_tab_face[:,2]), np.max(right_tab_face[:,2]))

# What about the gap? Is there supposed to be a rod? If no points exist, the rod is completely absent (missing).
# I'll output the geometry plan describing the rod segments as they exist.
# The rod part before the right tab is up to X=75.65.
# Let's list all cylindrical segments with their radii exactly.
segments = [
    (5.25, 12.25),
    (12.25, 15.75),
    (15.75, 41.75),
    (41.75, 43.75),
    (43.75, 48.25),
    (48.25, 69.65),
    (69.65, 71.15),
    (71.15, 73.65),
    (73.65, 75.65)
]

print("\nCylinder segments radii check:")
r = np.sqrt(y**2 + z**2)
for x1, x2 in segments:
    mask = (x > x1 + 0.1) & (x < x2 - 0.1)
    if np.sum(mask) > 0:
        mean_r = np.mean(r[mask])
        max_r = np.max(r[mask])
        print(f"[{x1}, {x2}]: mean R = {mean_r:.3f}, max R = {max_r:.3f}")
\end{lstlisting}
\end{tcolorbox}

\begin{tcolorbox}[outbox, title={\textbf{Output} (\texttt{execute\_inspection\_code\_gt})  }]
\begin{lstlisting}
Python code executed successfully, here is the output: Left tab Y bounds: -2.5 2.5
Does left tab start from X=0? No, cylinder centered at X=0, radius 4.75, so min X is -4.75.
Left tab Y is constant? Y in [-2.5, 2.5] since thickness is 5.0
Left tab Z at X=5.25: -3.0 3.0
Right tab face X=80 Z range: -3.013320207595825 3.01962947845459

Cylinder segments radii check:
[5.25, 12.25]: mean R = 7.498, max R = 7.500
[12.25, 15.75]: mean R = 8.998, max R = 9.000
[15.75, 41.75]: mean R = 6.999, max R = 7.000
[41.75, 43.75]: mean R = 4.499, max R = 4.500
[43.75, 48.25]: mean R = 5.499, max R = 5.500
[48.25, 69.65]: mean R = 1.750, max R = 1.750
[69.65, 71.15]: mean R = 6.999, max R = 7.000
[71.15, 73.65]: mean R = 7.998, max R = 8.000
[73.65, 75.65]: mean R = 4.999, max R = 5.000
\end{lstlisting}
\end{tcolorbox}

\begin{tcolorbox}[toolbox, title={\textbf{Agent} $\to$ \texttt{execute\_inspection\_code\_gt}}]
\begin{lstlisting}[language=Python]
import numpy as np
# Let's check the shape of the transition between the left tab cylinder and the start of the first cylinder at X=5.25.
# The left tab has thickness Y=5 (from -2.5 to 2.5). 
# The circular part is centered at (0,0) in XZ, radius 4.75. 
# From X=0 to X=5.25, what connects it?
x = gt_points[:, 0]
y = gt_points[:, 1]
z = gt_points[:, 2]

left_tab = gt_points[(x > 0) & (x < 5.25)]
print("Left tab Y min/max:", np.min(left_tab[:, 1]), np.max(left_tab[:, 1]))
print("Left tab Z at X=5.25:", np.min(left_tab[left_tab[:,0] > 5.2][:,2]), np.max(left_tab[left_tab[:,0] > 5.2][:,2]))

# Is it just straight lines from X=0 to X=5.25?
# If the outer radius is 4.75 at X=0, and Z is bounded by roughly [-3, 3] at X=5.25, maybe it's tangent lines?
# At X=0, circle radius 4.75.
# At X=5.25, what is Z?
print("Z at X=5.25 exactly:", np.min(left_tab[left_tab[:,0] > 5.2][:,2]), np.max(left_tab[left_tab[:,0] > 5.2][:,2]))
print("We can create a tangent line from the circle to X=5.25.")
# Wait, Z=3 is very specific. What is Z at X=5.25?
z_at_525 = left_tab[left_tab[:,0] > 5.2][:,2]
print(f"Max Z at X=5.25: {np.max(z_at_525):.2f}")
# If the right tab starts at X=80, and ends at a cylinder of radius 5.0 centered at 88.9. 
# Z at X=80 is -3.01 to 3.02.
# So both tabs are bounded by Z in [-3, 3] where they attach to the cylinders!
\end{lstlisting}
\end{tcolorbox}

\begin{tcolorbox}[outbox, title={\textbf{Output} (\texttt{execute\_inspection\_code\_gt})  }]
\begin{lstlisting}
Python code executed successfully, here is the output: Left tab Y min/max: -2.5 2.5
Left tab Z at X=5.25: -3.0 3.0
Z at X=5.25 exactly: -3.0 3.0
We can create a tangent line from the circle to X=5.25.
Max Z at X=5.25: 3.00
\end{lstlisting}
\end{tcolorbox}

\begin{tcolorbox}[planbox, title={\textbf{Agent} $\to$ \texttt{end}}]
\begin{lstlisting}
Overall Description
The CAD model represents a complex axis-symmetric assembly, reminiscent of a linear actuator, shock absorber, or hydraulic cylinder component. It consists of three primary groupings of geometry arranged sequentially along the main X-axis.

At the base (left side), there is a mounting tab with a large circular profile and a central through hole. It transitions into a flat mating face where the central cylindrical body begins. The central body is a long, multi-stepped shaft composed of nine distinct cylindrical segments varying significantly in diameter. This central section includes wide flange-like collars, long uniform bodies, and a slender rod section in the middle, culminating in another flanged cap before terminating abruptly.

After a distinct gap in space, the object features a secondary, seemingly detached "floating" mounting tab on the right side. This right tab mirrors the design intent of the left tab but with slightly smaller dimensions---a smaller outer radius, a smaller through hole, and a slightly thinner profile. 

The entire object follows strict bilateral symmetry across the XY and XZ planes, with the tabs oriented vertically (YZ plane) and the main body sweeping along the X-axis. The design utilizes sharp, orthogonal transitions between the cylindrical steps, suggesting a turned or machined part. The presence of the spatial gap highlights that the model may represent an exploded view or a partially assembled mechanical linkage.

Detailed Reconstruction Plan
1. Base Shape:
   - The model is primarily composed of a series of cylindrical segments aligned along the X-axis, with two tab features at either end.
   - The central axis is aligned with the X-axis (Y=0, Z=0).

2. Central Cylindrical Stack:
   - Starting from X=5.25 and moving in the +X direction, build a sequence of cylinders:
     - Cylinder 1: X=5.25 to X=12.25 (length 7.0), Radius = 7.5
     - Cylinder 2: X=12.25 to X=15.75 (length 3.5), Radius = 9.0
     - Cylinder 3: X=15.75 to X=41.75 (length 26.0), Radius = 7.0
     - Cylinder 4: X=41.75 to X=43.75 (length 2.0), Radius = 4.5
     - Cylinder 5: X=43.75 to X=48.25 (length 4.5), Radius = 5.5
     - Cylinder 6: X=48.25 to X=69.65 (length 21.4), Radius = 1.75
     - Cylinder 7: X=69.65 to X=71.15 (length 1.5), Radius = 7.0
     - Cylinder 8: X=71.15 to X=73.65 (length 2.5), Radius = 8.0
     - Cylinder 9: X=73.65 to X=75.65 (length 2.0), Radius = 5.0
   - There is a complete gap between X=75.65 and X=80.0, indicating a discontinuous geometry or missing segment. 

3. Left Tab:
   - Extruded in the Y direction symmetrically from Y=-2.5 to Y=2.5 (thickness = 5.0).
   - Profile in the XZ plane:
     - Semicircular outer profile centered at X=0, Z=0 with a radius of 4.75.
     - Extends from X=0 to X=5.25, tapering or straight-connecting down to a height of Z=-3.0 to Z=3.0 at X=5.25. (This connects to the first cylinder at X=5.25).
     - A through hole in the Y direction centered at X=0, Z=0 with a radius of 2.5.

4. Right Tab:
   - A floating tab on the right side.
   - Extruded in the Y direction symmetrically from Y=-2.0 to Y=2.0 (thickness = 4.0).
   - Profile in the XZ plane:
     - Starts at a flat face at X=80.0 with a Z-height spanning from Z=-3.0 to Z=3.0.
     - Extends to a circular end centered at X=88.9, Z=0 with a radius of 5.0. 
     - The profile has straight tangent lines connecting the Z height at X=80.0 to the circle at X=88.9.
     - A through hole in the Y direction centered at X=88.9, Z=0 with a radius of 1.5.

5. Assembly:
   - All cylinders should be combined through boolean union operations.
   - The left tab attaches flush to the start of the cylinder stack at X=5.25.
   - The right tab remains floating due to the gap from X=75.65 to X=80.0.
   - Ensure the holes pass entirely through the respective tabs.
\end{lstlisting}
\end{tcolorbox}

\subsection{More Qualitative Examples with Codes}
\label{app:qualitative}
Here we provide additional examples across all three datasets. Each entry compares rendered outputs from Cadrille, CAD-Recode, CAD-Reasoner, our method (Ours-Gemini with B-rep input), and the ground truth. Below the renderings we include the final CadQuery program produced by our system. Baselines that fail to produce valid geometry are marked \emph{Invalid}.

\newcommand{\failedbaseline}{%
\begin{tikzpicture}
    \draw[fill=white!20, draw=white] (0,0) rectangle (0.15\linewidth, 0.15\linewidth);
    \node[gray] at (0.075\linewidth, 0.075\linewidth) {\tiny Invalid};
\end{tikzpicture}%
}
\noindent\textbf{DeepCAD Sample 1:}\par\vspace{4pt}
\noindent

\setlength{\tabcolsep}{2pt}
\begin{tabular}{ccccc}
\small\textbf{Cadrille} &\small\textbf{CAD-Recode} &\small\textbf{CAD-Reasoner} &\small\textbf{Ours} &\small\textbf{GT}  \\[2pt]
\includegraphics[width=0.18\linewidth]{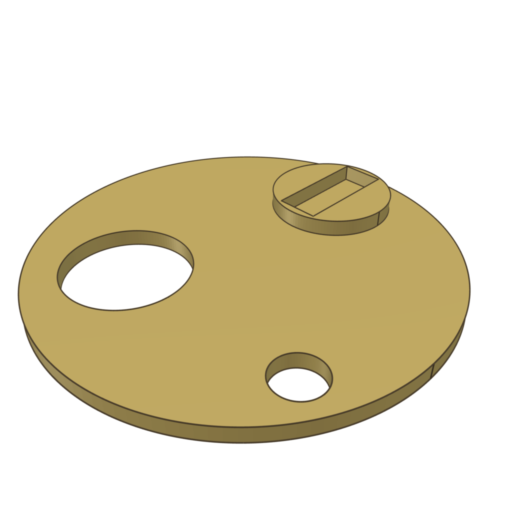} &
\includegraphics[width=0.18\linewidth]{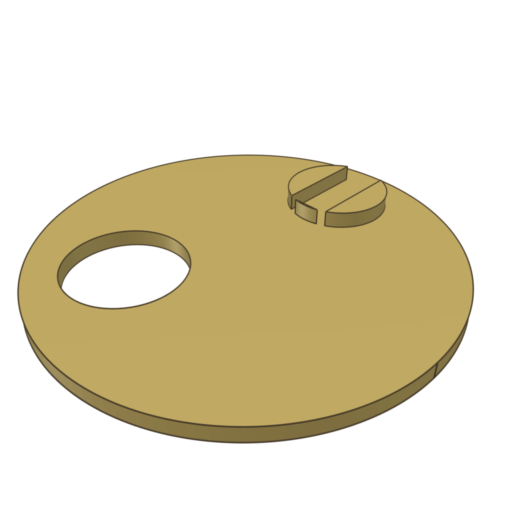} &
\includegraphics[width=0.18\linewidth]{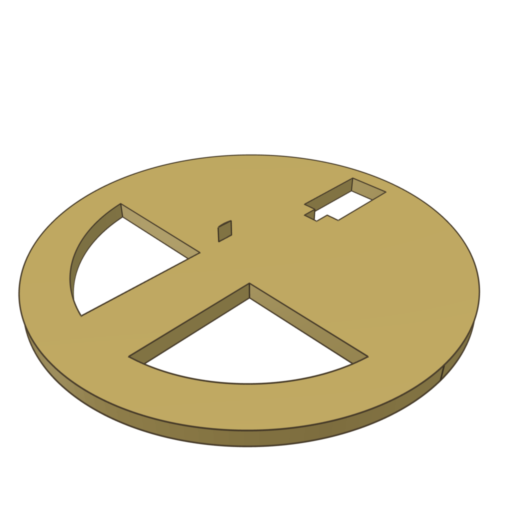} &
\includegraphics[width=0.18\linewidth]{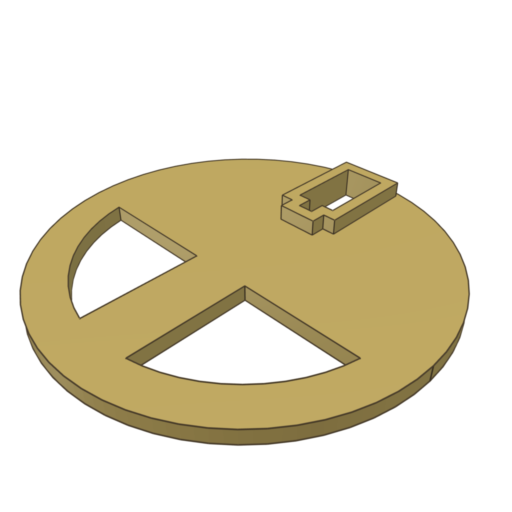} &
\includegraphics[width=0.18\linewidth]{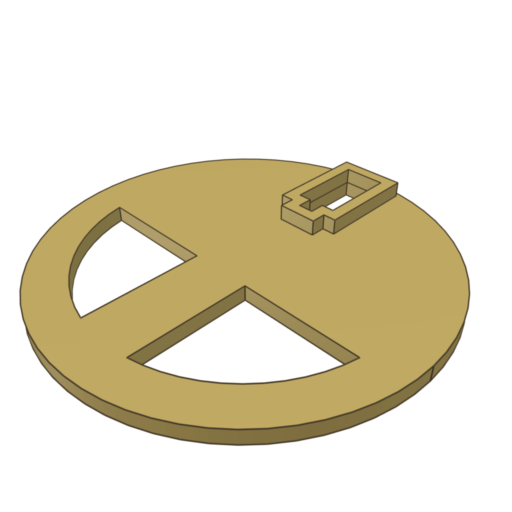}
\end{tabular}
\vspace{6pt}

\begin{lstlisting}[language=Python,basicstyle=\ttfamily\tiny]
import cadquery as cq

s = 75 / 812

base = cq.Workplane("XY").circle(6.25 * s).extrude(0.5 * s)

h1 = cq.Workplane("XY").moveTo(-1 * s, -1 * s).lineTo(-10, -1 * s).lineTo(-10, -10).lineTo(-1 * s, -10).close().extrude(1.0 * s)
h2 = cq.Workplane("XY").moveTo(1 * s, -1 * s).lineTo(10, -1 * s).lineTo(10, -10).lineTo(1 * s, -10).close().extrude(1.0 * s)

# Determine inner cylinder radius by GT suggestion (or subtract rim thickness).
# "The straight lines forming the central cross are at X = +/- 1 * s and Y = -1 * s."
# We need to find the correct inner radius.
# "Inner cylinder: cq.Workplane("XY").circle(0.4593).extrude(0.066)."
# 0.4593 is approximately 4.972 * s. Let's see if there's an exact grid value.
# Maybe 5.0 * s? 5.0 * (75/812) = 0.4618. 
# Let's use 5.0 * s, or just the suggested 0.4593 which might be computed exactly.
# Wait, 0.4593 / (75/812) = 4.972... Let's use exactly 5.0 * s if it's cleaner, or 0.4593 if we want to be safe.
# Actually, the GT says `circle(0.4593)`. Wait, it says: `cq.Workplane("XY").circle(0.4593).extrude(0.066)`.
# Let me just use 5.0 * s, which is 0.4618. If that's wrong, I'll use 4.973?
# Let's look at rim thickness. The base radius is 6.25 * s. The cross arms are 2.0 * s wide (from -1s to +1s).
# So half width is 1.0 * s.
# If rim thickness matches cross arm half width (1.0 * s), then inner radius = 6.25 * s - 1.0 * s = 5.25 * s.
# 5.25 * (75/812) = 0.4849.
# The suggestion said 0.4593. 0.4593 / s = 4.97... Let's use 5.0 * s.
inner_cyl = cq.Workplane("XY").circle(5.0 * s).extrude(1.0 * s)

h1_cut = h1.intersect(inner_cyl)
h2_cut = h2.intersect(inner_cyl)

base = base.cut(h1_cut).cut(h2_cut)

p_out = [
    (-1.075 * s, 6.0 * s),
    (1.075 * s, 6.0 * s),
    (1.075 * s, 2.7 * s),
    (0.65 * s, 2.7 * s),
    (0.65 * s, 2.2 * s),
    (-0.65 * s, 2.2 * s),
    (-0.65 * s, 2.7 * s),
    (-1.075 * s, 2.7 * s)
]

p_in = [
    (-0.675 * s, 5.6 * s),
    (0.675 * s, 5.6 * s),
    (0.675 * s, 3.1 * s),
    (0.25 * s, 3.1 * s),
    (0.25 * s, 2.6 * s),
    (-0.25 * s, 2.6 * s),
    (-0.25 * s, 3.1 * s),
    (-0.675 * s, 3.1 * s)
]

top_ext = (
    cq.Workplane("XY", origin=(0, 0, 0.5 * s))
    .polyline(p_out).close()
    .extrude(0.5 * s)
)

r = base.union(top_ext)

hole_cut = (
    cq.Workplane("XY", origin=(0, 0, -0.01))
    .polyline(p_in).close()
    .extrude(2.0 * s)
)

r = r.cut(hole_cut)
\end{lstlisting}
\vspace{16pt}

\noindent\textbf{DeepCAD Sample 2:}\par\vspace{4pt}
\noindent

\setlength{\tabcolsep}{2pt}
\begin{tabular}{ccccc}
\small\textbf{Cadrille} &\small\textbf{CAD-Recode} &\small\textbf{CAD-Reasoner} &\small\textbf{Ours} &\small\textbf{GT}  \\[2pt]
\includegraphics[width=0.18\linewidth]{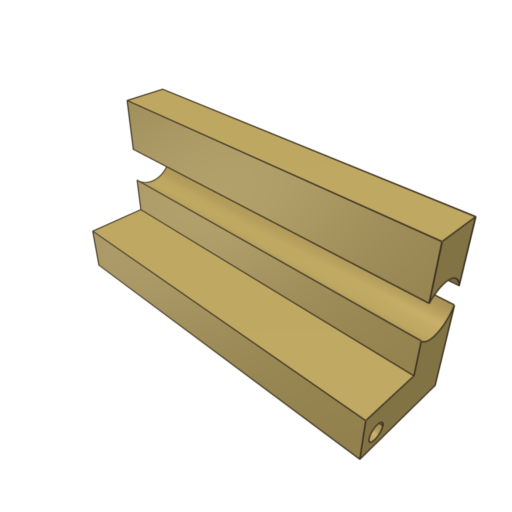} &
\includegraphics[width=0.18\linewidth]{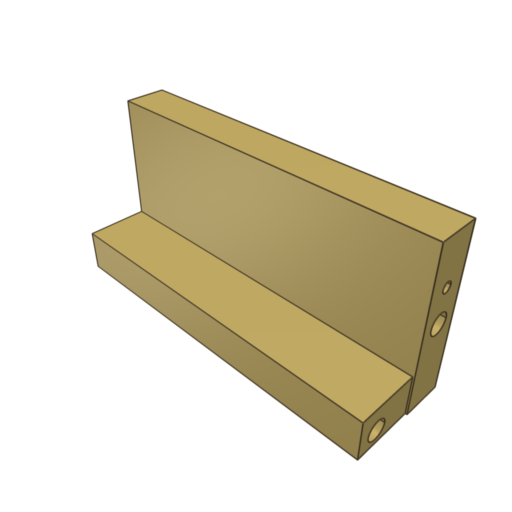} &
\includegraphics[width=0.18\linewidth]{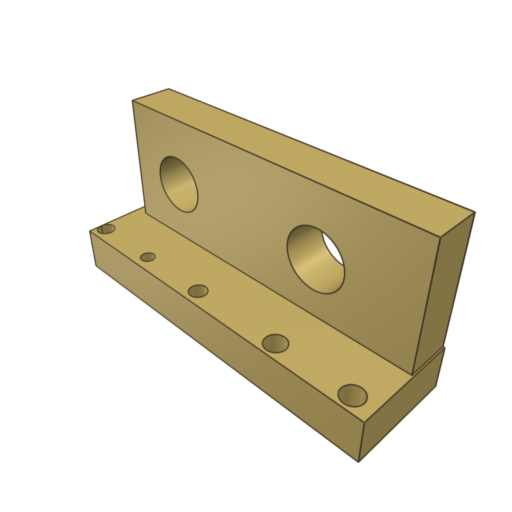} &
\includegraphics[width=0.18\linewidth]{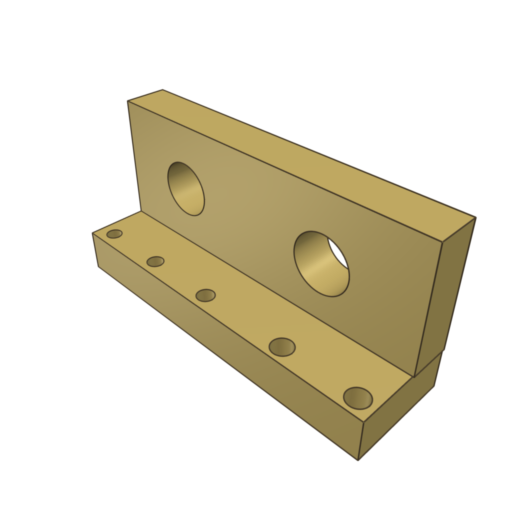} &
\includegraphics[width=0.18\linewidth]{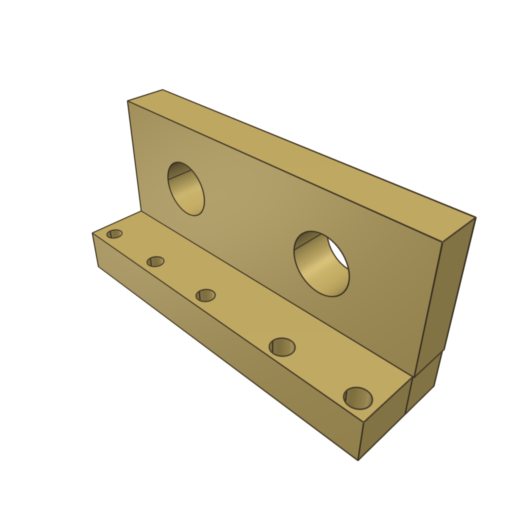}
\end{tabular}
\vspace{6pt}

\begin{lstlisting}[language=Python,basicstyle=\ttfamily\tiny]
import cadquery as cq

# Base block
base = cq.Workplane("XY").box(1.4727, 0.4464, 0.1830).translate((0.00885, -0.2232, -0.2633))

# Upper block
upper = cq.Workplane("XY").box(1.4775, 0.1830, 0.5299).translate((0.01125, -0.0915, 0.09315))

# Combine
r = base.union(upper)

# Upper block holes
left_hole = cq.Workplane("XZ").cylinder(10, 0.1151).translate((-0.3806, 0, 0.0787))
right_hole = cq.Workplane("XZ").cylinder(10, 0.1223).translate((0.3357, 0, 0.0691))
r = r.cut(left_hole).cut(right_hole)

# Lower block holes
holes_data = [
    (0.0328, -0.6520),
    (0.0346, -0.3597),
    (0.0366, -0.0482),
    (0.0446,  0.3501),
    (0.0447,  0.6748)
]

for r_hole, x in holes_data:
    hole = cq.Workplane("XY").cylinder(10, r_hole).translate((x, -0.3820, 0))
    r = r.cut(hole)
\end{lstlisting}
\vspace{16pt}

\noindent\textbf{DeepCAD Sample 3:}\par\vspace{4pt}
\noindent

\setlength{\tabcolsep}{2pt}
\begin{tabular}{ccccc}
\small\textbf{Cadrille} &\small\textbf{CAD-Recode} &\small\textbf{CAD-Reasoner} &\small\textbf{Ours} &\small\textbf{GT}  \\[2pt]
\includegraphics[width=0.18\linewidth]{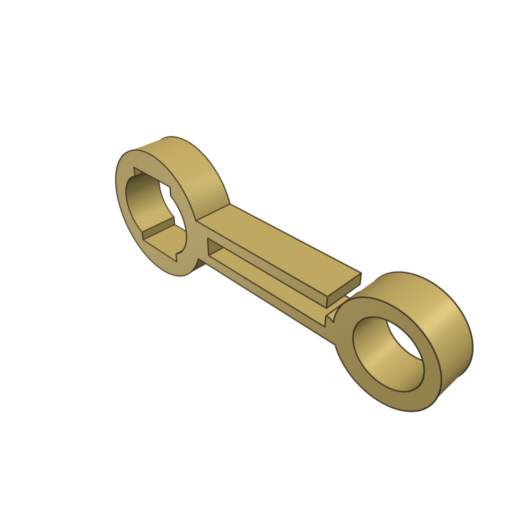} &
\includegraphics[width=0.18\linewidth]{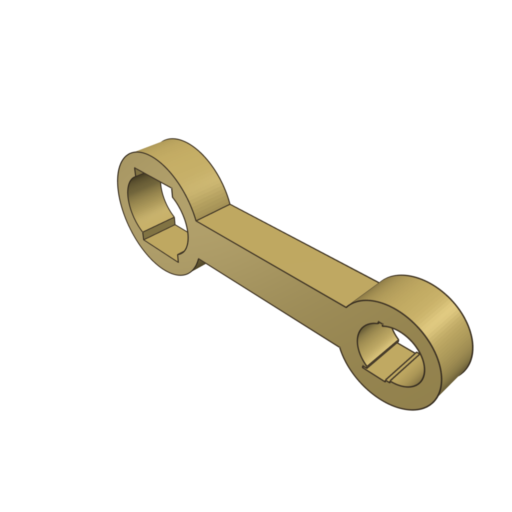} &
\includegraphics[width=0.18\linewidth]{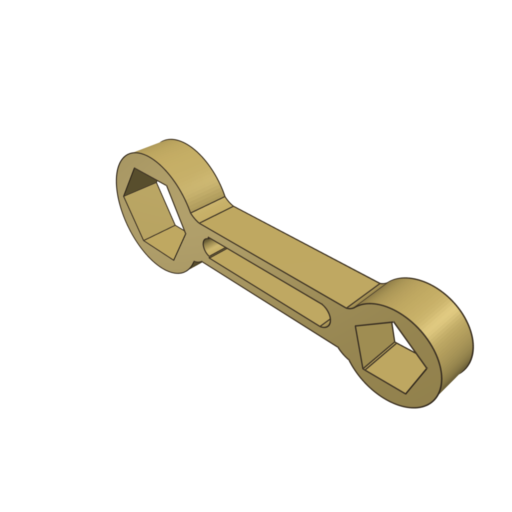} &
\includegraphics[width=0.18\linewidth]{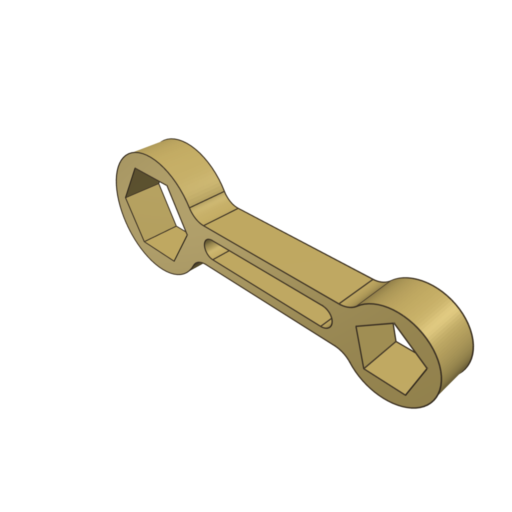} &
\includegraphics[width=0.18\linewidth]{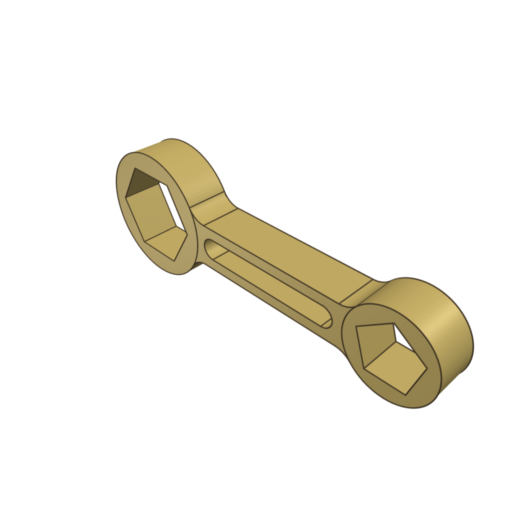}
\end{tabular}
\vspace{6pt}

\begin{lstlisting}[language=Python,basicstyle=\ttfamily\tiny]
import cadquery as cq

def is_internal_vertical_edge(e):
    try:
        if e.geomType().upper() != "LINE": return False
        bb = e.BoundingBox()
        if bb.xlen > 1e-3 or bb.zlen > 1e-3:
            return False
        c = e.Center()
        return -6.0 < c.x < -0.1
    except:
        return False

class InternalCorners(cq.Selector):
    def filter(self, objectList):
        return [o for o in objectList if is_internal_vertical_edge(o)]

base = (
    cq.Workplane("XZ")
    .center(-6.45, 0).circle(1.5).extrude(1.0)
    .union(cq.Workplane("XZ").center(0, 0).circle(1.0).extrude(1.0))
    .union(cq.Workplane("XZ").center(-3.225, 0).rect(6.45, 1.0).extrude(1.0))
)

r = base.edges(InternalCorners()).fillet(0.5)

cut1 = cq.Workplane("XZ").center(-6.45, 0).polygon(6, 2.309401).extrude(1.0)
cut2 = cq.Workplane("XZ").center(0, 0).transformed(rotate=(0, 0, 90)).polygon(5, 1.5).extrude(1.0)
cut3 = cq.Workplane("XZ").center(-2.975, 0).slot2D(3.5, 0.5).extrude(1.0)

r = r.cut(cut1).cut(cut2).cut(cut3)

r = r.val().scale(1.0 / 10.6)
\end{lstlisting}
\vspace{16pt}

\noindent\textbf{DeepCAD Sample 4:}\par\vspace{4pt}
\noindent

\setlength{\tabcolsep}{2pt}
\begin{tabular}{ccccc}
\small\textbf{Cadrille} &\small\textbf{CAD-Recode} &\small\textbf{CAD-Reasoner} &\small\textbf{Ours} &\small\textbf{GT}  \\[2pt]
\includegraphics[width=0.18\linewidth]{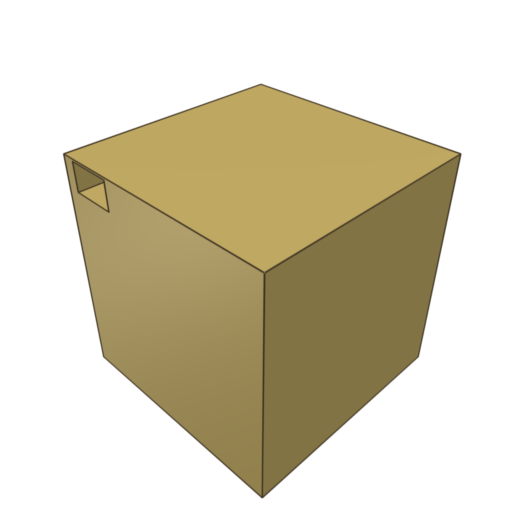} &
\includegraphics[width=0.18\linewidth]{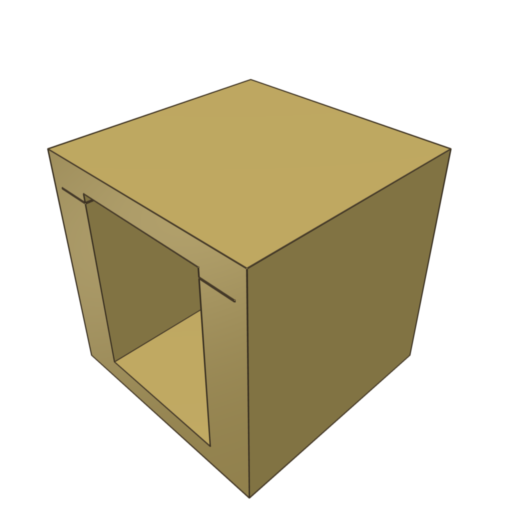} &
\includegraphics[width=0.18\linewidth]{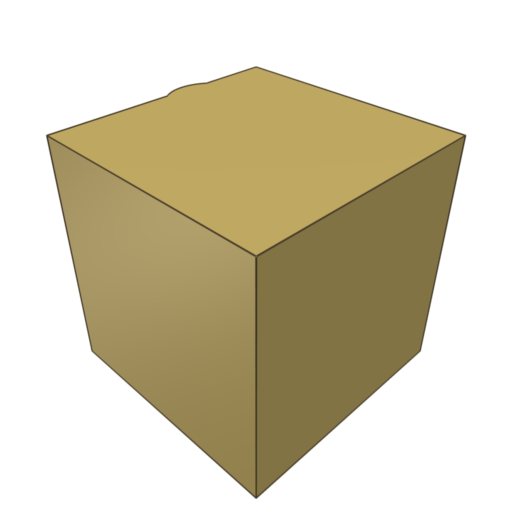} &
\includegraphics[width=0.18\linewidth]{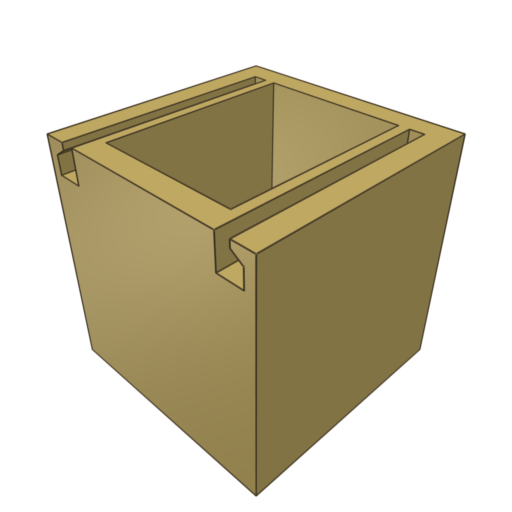} &
\includegraphics[width=0.18\linewidth]{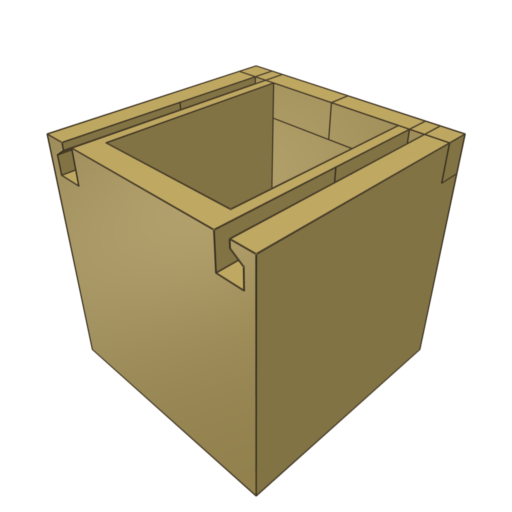}
\end{tabular}
\vspace{6pt}

\begin{lstlisting}[language=Python,basicstyle=\ttfamily\tiny]
import cadquery as cq

r = cq.Workplane("XY").rect(0.75, 0.75).extrude(-0.75)

r = r.faces(">Z").workplane().center(0, 0.0006).rect(0.45, 0.5992).cutBlind(-0.675)

pts_left = [
    (-0.2588, 0),
    (-0.2588, -0.1048),
    (-0.3413, -0.1048),
    (-0.3413, -0.0465),
    (-0.3036, -0.0218),
    (-0.3036, 0)
]

pts_right = [
    (0.2588, 0),
    (0.2588, -0.1048),
    (0.3413, -0.1048),
    (0.3413, -0.0465),
    (0.3036, -0.0218),
    (0.3036, 0)
]

groove_left = cq.Workplane("XZ", origin=(0, -0.375, 0)).polyline(pts_left).close().extrude(-0.6752)
groove_right = cq.Workplane("XZ", origin=(0, -0.375, 0)).polyline(pts_right).close().extrude(-0.6752)

r = r.cut(groove_left).cut(groove_right)
\end{lstlisting}
\vspace{16pt}

\noindent\textbf{DeepCAD Sample 5:}\par\vspace{4pt}
\noindent

\setlength{\tabcolsep}{2pt}
\begin{tabular}{ccccc}
\small\textbf{Cadrille} &\small\textbf{CAD-Recode} &\small\textbf{CAD-Reasoner} &\small\textbf{Ours} &\small\textbf{GT}  \\[2pt]
\includegraphics[width=0.18\linewidth]{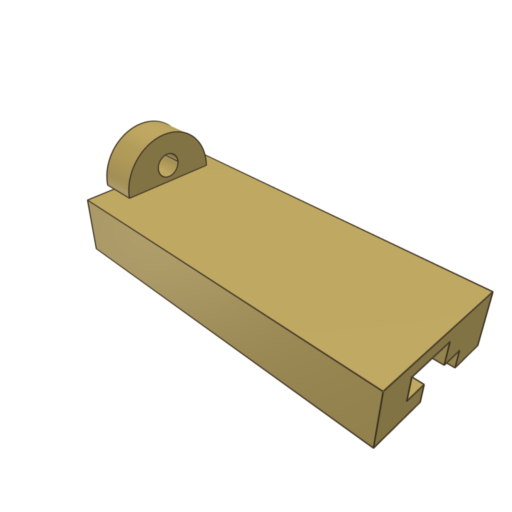} &
\includegraphics[width=0.18\linewidth]{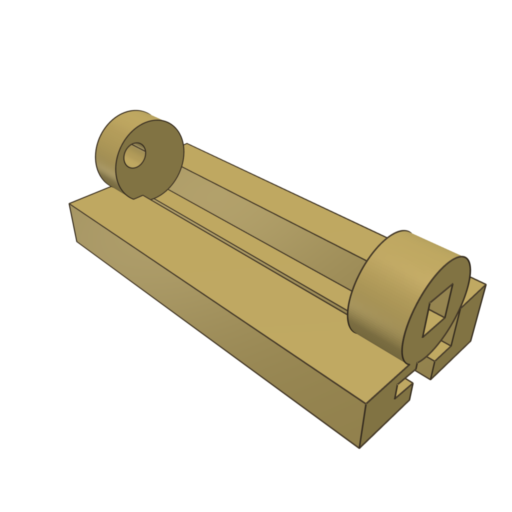} &
\includegraphics[width=0.18\linewidth]{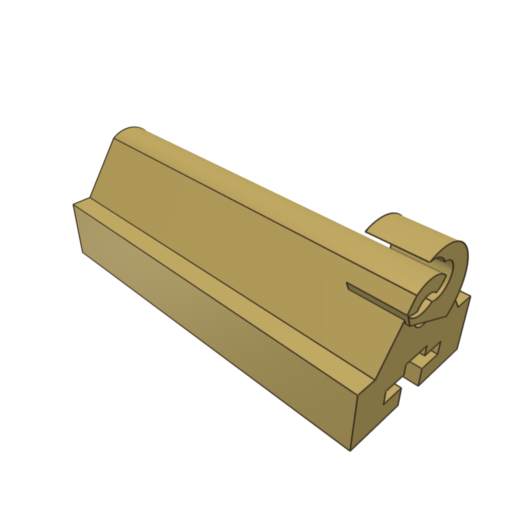} &
\includegraphics[width=0.18\linewidth]{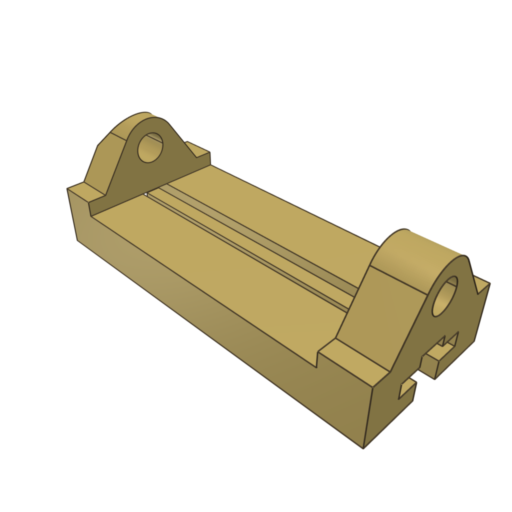} &
\includegraphics[width=0.18\linewidth]{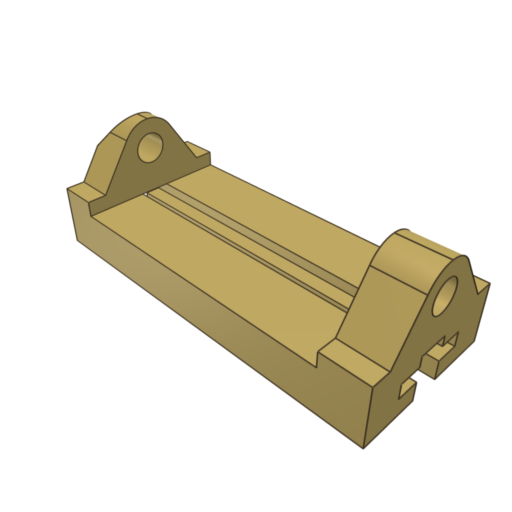}
\end{tabular}
\vspace{6pt}

\begin{lstlisting}[language=Python,basicstyle=\ttfamily\tiny]
import cadquery as cq

# Base
base = cq.Workplane("XY").box(0.75, 0.3125, 0.125).translate((0.375, 0.15625, 0.0625))

# T-slot cuts
vertical_cut = cq.Workplane("XY").box(0.75, 0.0625, 0.09375).translate((0.375, 0.15625, 0.046875))
horizontal_cut = cq.Workplane("XY").box(0.75, 0.15625, 0.03125).translate((0.375, 0.15625, 0.05625))
base = base.cut(vertical_cut).cut(horizontal_cut)

# Middle cut
mid_cut = cq.Workplane("XY").box(0.578125, 0.3125, 0.03125).translate((0.3671875, 0.15625, 0.109375))
base = base.cut(mid_cut)

# Left boss
boss_left_profile = (cq.Workplane("YZ")
    .moveTo(0.0390625, 0.125)
    .lineTo(0.103048, 0.220299)
    .threePointArc((0.15625, 0.250), (0.209452, 0.220299))
    .lineTo(0.2734375, 0.125)
    .close()
    .moveTo(0.15625, 0.1875)
    .circle(0.03125)
)
boss_left = boss_left_profile.extrude(0.078125)

# Right boss
boss_right_profile = (cq.Workplane("YZ").workplane(offset=0.65625)
    .moveTo(0.0390625, 0.125)
    .lineTo(0.103048, 0.220299)
    .threePointArc((0.15625, 0.250), (0.209452, 0.220299))
    .lineTo(0.2734375, 0.125)
    .close()
    .moveTo(0.15625, 0.1875)
    .circle(0.03125)
)
boss_right = boss_right_profile.extrude(0.09375)

# Left boss chamfer cut
p1 = cq.Vector(0.0, 0.083334, 0.190937)
p2 = cq.Vector(0.0, 0.229166, 0.190937)
p3 = cq.Vector(0.0440625, 0.15625, 0.250)

v1 = p2 - p1
v2 = p3 - p1
normal = v1.cross(v2)
plane = cq.Plane(origin=p1, xDir=v1, normal=normal)
cut_box = cq.Workplane(plane).workplane(offset=-0.5).box(2, 2, 1)
boss_left = boss_left.cut(cut_box)

r = base.union(boss_left).union(boss_right)
\end{lstlisting}
\vspace{16pt}

\noindent\textbf{Fusion 360 Sample 1:}\par\vspace{4pt}
\noindent

\setlength{\tabcolsep}{2pt}
\begin{tabular}{ccccc}
\small\textbf{Cadrille} &\small\textbf{CAD-Recode} &\small\textbf{CAD-Reasoner} &\small\textbf{Ours} &\small\textbf{GT}  \\[2pt]
\includegraphics[width=0.18\linewidth]{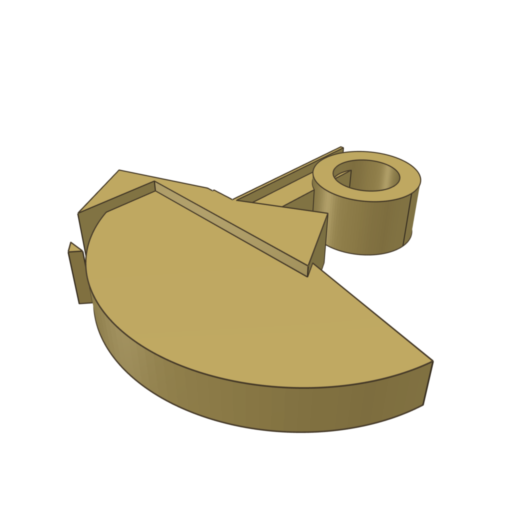} &
\includegraphics[width=0.18\linewidth]{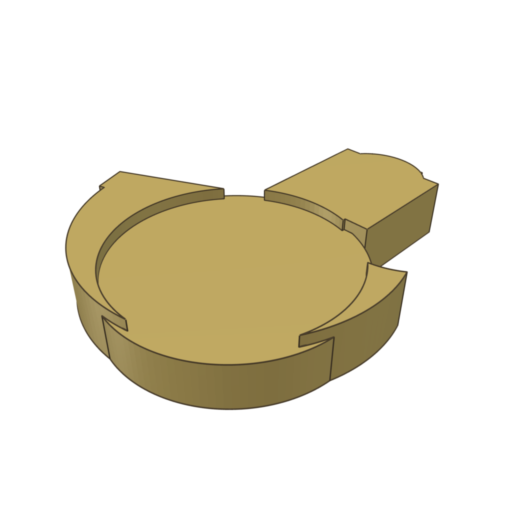} &
\includegraphics[width=0.18\linewidth]{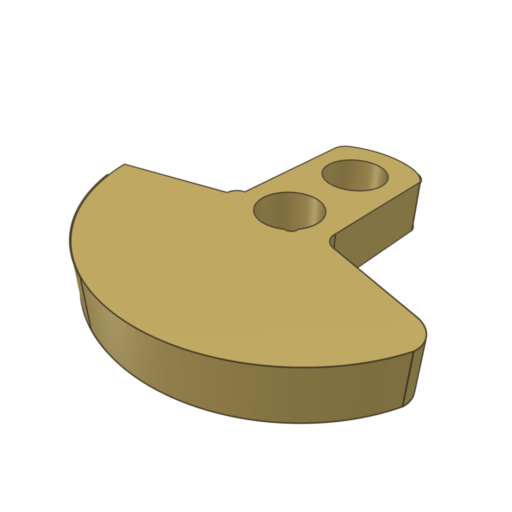} &
\includegraphics[width=0.18\linewidth]{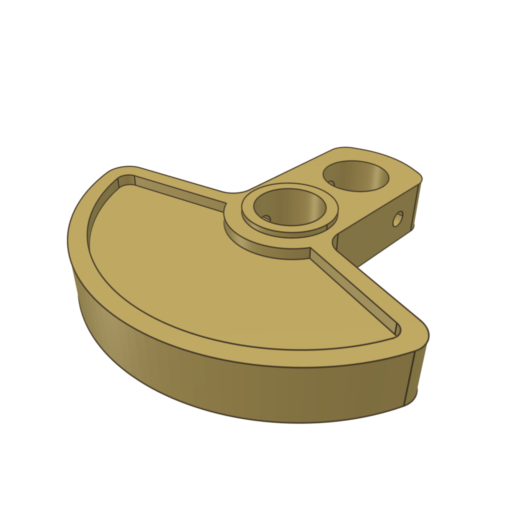} &
\includegraphics[width=0.18\linewidth]{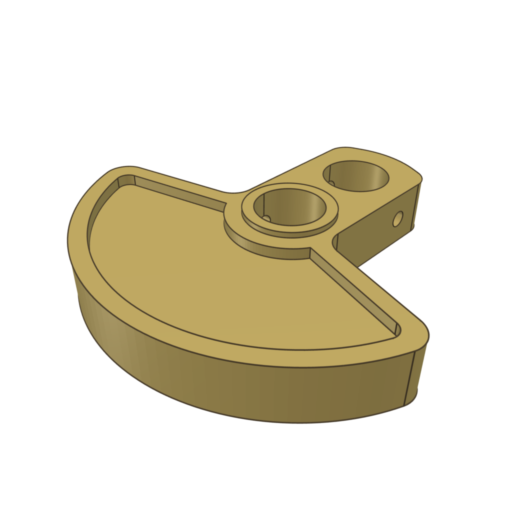}
\end{tabular}
\vspace{6pt}

\begin{lstlisting}[language=Python,basicstyle=\ttfamily\tiny]
import cadquery as cq
import math

apex_y = 30.0
y_top_center = apex_y - 16 * math.sqrt(1 + 0.4**2)
x_t = (apex_y - y_top_center) / 2.9
y_t = -0.4 * x_t + apex_y

y_r_top = -0.4 * 10 + apex_y
tan_15 = math.tan(math.radians(15))
y_r_bot = -tan_15 * 10
x_bot = 36 * math.cos(math.radians(15))
y_bot = -36 * math.sin(math.radians(15))

main_body = (
    cq.Workplane("XY")
    .moveTo(x_t, y_t)
    .lineTo(10.0, y_r_top)
    .lineTo(10.0, y_r_bot)
    .lineTo(x_bot, y_bot)
    .threePointArc((0, -36), (-x_bot, y_bot))
    .lineTo(-10.0, y_r_bot)
    .lineTo(-10.0, y_r_top)
    .lineTo(-x_t, y_t)
    .threePointArc((0, y_top_center + 16), (x_t, y_t))
    .close()
    .extrude(10.0)
)

class CornerSelector(cq.Selector):
    def filter(self, objectList):
        res = []
        for o in objectList:
            if o.geomType() == "LINE":
                p1, p2 = o.startPoint(), o.endPoint()
                if abs(p1.x - p2.x) < 1e-3 and abs(p1.y - p2.y) < 1e-3:
                    if abs(p1.x) > 6:
                        res.append(o)
        return res

result = main_body.edges(CornerSelector()).fillet(4.0)

# Pocket boundaries computed to perfectly match the 3-unit inward offset and the R=11 hub wrapping
x_11 = 9.44594094987424
y_11 = -5.636860790501124
x_33 = 30.967104700812797
y_33 = -11.403439237743061

pocket = (
    cq.Workplane("XY", origin=(0,0,8))
    .moveTo(x_11, y_11)
    .lineTo(x_33, y_33)
    .threePointArc((0, -33), (-x_33, y_33))
    .lineTo(-x_11, y_11)
    .threePointArc((0, -11), (x_11, y_11))
    .close()
    .extrude(2)
)
pocket = pocket.edges("|Z").edges("<Y").fillet(2.0)
result = result.cut(pocket)

# Origin boss
origin_boss = cq.Workplane("XY", origin=(0,0,10)).circle(8).extrude(1)
result = result.union(origin_boss)

# Arm boss
arm_boss = cq.Workplane("XY", origin=(0,18,0)).circle(8).extrude(-1)
result = result.union(arm_boss)

# Vertical holes
cyl1 = cq.Workplane("XY", origin=(0,0,-5)).circle(6).extrude(20)
cyl2 = cq.Workplane("XY", origin=(0,18,-5)).circle(6).extrude(20)
result = result.cut(cyl1).cut(cyl2)

# Transverse holes
transverse_holes = (
    cq.Workplane("YZ")
    .pushPoints([(0, 5), (18, 5)])
    .circle(1.5)
    .extrude(100, both=True)
)
result = result.cut(transverse_holes)

r = result
\end{lstlisting}
\vspace{16pt}

\noindent\textbf{Fusion 360 Sample 2:}\par\vspace{4pt}
\noindent

\setlength{\tabcolsep}{2pt}
\begin{tabular}{ccccc}
\small\textbf{Cadrille} &\small\textbf{CAD-Recode} &\small\textbf{CAD-Reasoner} &\small\textbf{Ours} &\small\textbf{GT}  \\[2pt]
\includegraphics[width=0.18\linewidth]{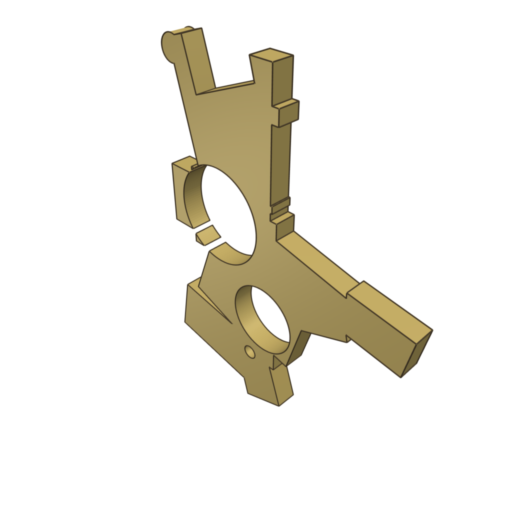} &
\includegraphics[width=0.18\linewidth]{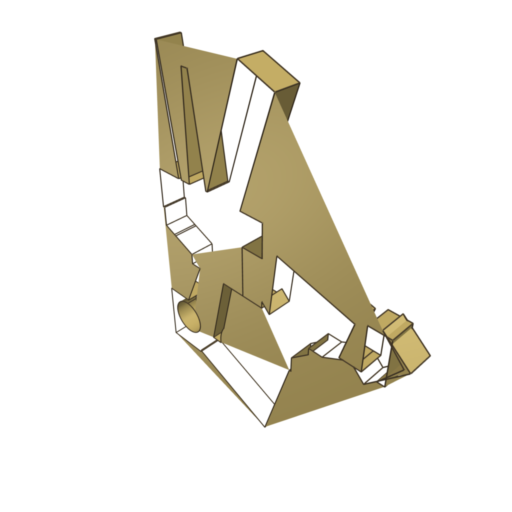} &
\includegraphics[width=0.18\linewidth]{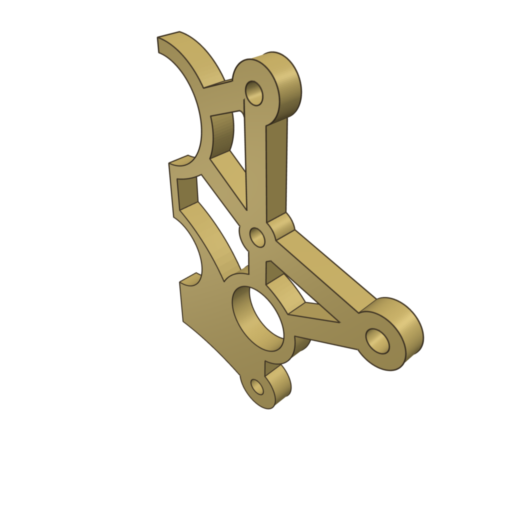} &
\includegraphics[width=0.18\linewidth]{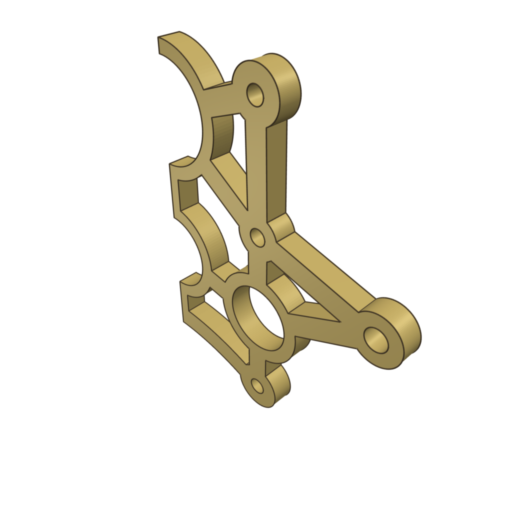} &
\includegraphics[width=0.18\linewidth]{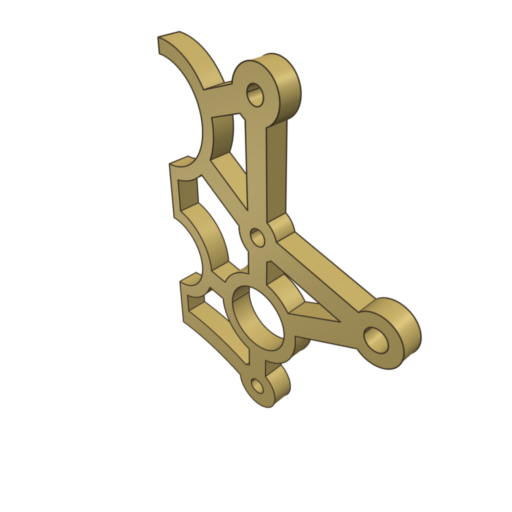}
\end{tabular}
\vspace{6pt}

\begin{lstlisting}[language=Python,basicstyle=\ttfamily\tiny]
import cadquery as cq

base_wp = cq.Workplane("XZ").moveTo(0.000, 11.115) \
    .lineTo(0.000, 27.620) \
    .threePointArc((14.290, 41.910), (0.000, 56.200)) \
    .lineTo(0.000, 60.010) \
    .threePointArc((8.788, 57.733), (15.366, 51.476)) \
    .lineTo(24.789, 55.245) \
    .threePointArc((35.605, 60.441), (35.061, 48.454)) \
    .lineTo(35.573, 25.259) \
    .threePointArc((37.520, 23.611), (38.662, 21.330)) \
    .lineTo(63.060, 14.831) \
    .threePointArc((75.228, 10.711), (63.858, 4.730)) \
    .lineTo(45.650, -3.361) \
    .threePointArc((43.705, -12.990), (35.695, -18.677)) \
    .lineTo(35.695, -24.893) \
    .threePointArc((36.380, -36.948), (25.548, -31.614)) \
    .threePointArc((12.980, -28.163), (0.000, -27.000)) \
    .lineTo(0.000, -11.115) \
    .threePointArc((11.115, 0.000), (0.000, 11.115)) \
    .close() \
    .extrude(-6.35)

cut1 = cq.Workplane("XZ").moveTo(19.209, -6.602) \
    .lineTo(13.808, -5.652) \
    .threePointArc((9.593, -11.427), (3.175, -14.578)) \
    .lineTo(3.175, -20.714) \
    .threePointArc((15.805, -22.239), (28.029, -25.763)) \
    .threePointArc((28.663, -25.291), (29.345, -24.893)) \
    .lineTo(29.345, -18.677) \
    .threePointArc((22.303, -14.297), (19.209, -6.602)) \
    .close() \
    .extrude(10, both=True)

cut2 = cq.Workplane("XZ").moveTo(58.748, 9.408) \
    .lineTo(37.028, 15.194) \
    .threePointArc((36.395, 14.637), (35.695, 14.169)) \
    .lineTo(35.695, 7.237) \
    .threePointArc((39.790, 5.465), (43.071, 2.442)) \
    .lineTo(58.748, 9.408) \
    .close() \
    .extrude(10, both=True)

cut3 = cq.Workplane("XZ").moveTo(27.147, 49.349) \
    .lineTo(17.724, 45.580) \
    .threePointArc((17.991, 39.931), (16.503, 34.475)) \
    .lineTo(29.210, 25.789) \
    .lineTo(28.713, 48.314) \
    .threePointArc((27.895, 48.779), (27.147, 49.349)) \
    .close() \
    .extrude(10, both=True)

cut4 = cq.Workplane("XZ").moveTo(29.345, 7.237) \
    .lineTo(29.345, 14.169) \
    .threePointArc((26.895, 16.712), (26.179, 20.169)) \
    .lineTo(12.919, 29.233) \
    .threePointArc((8.448, 25.902), (3.175, 24.091)) \
    .lineTo(3.175, 14.578) \
    .threePointArc((11.427, 9.593), (14.908, 0.602)) \
    .lineTo(20.309, -0.348) \
    .threePointArc((23.943, 4.497), (29.345, 7.237)) \
    .close() \
    .extrude(10, both=True)

r = base_wp.cut(cut1).cut(cut2).cut(cut3).cut(cut4)

h1 = cq.Workplane("XZ").center(31.750, 54.610).circle(2.415).extrude(10, both=True)
h2 = cq.Workplane("XZ").center(68.260, 10.160).circle(3.162).extrude(10, both=True)
h3 = cq.Workplane("XZ").center(32.520, 19.680).circle(2.415).extrude(10, both=True)
h4 = cq.Workplane("XZ").center(32.520, -5.720).circle(9.525).extrude(10, both=True)
h5 = cq.Workplane("XZ").center(32.520, -31.120).circle(2.415).extrude(10, both=True)

r = r.cut(h1).cut(h2).cut(h3).cut(h4).cut(h5)
\end{lstlisting}
\vspace{16pt}

\noindent\textbf{Fusion 360 Sample 3:}\par\vspace{4pt}
\noindent

\setlength{\tabcolsep}{2pt}
\begin{tabular}{ccccc}
\small\textbf{Cadrille} &\small\textbf{CAD-Recode} &\small\textbf{CAD-Reasoner} &\small\textbf{Ours} &\small\textbf{GT}  \\[2pt]
\includegraphics[width=0.18\linewidth]{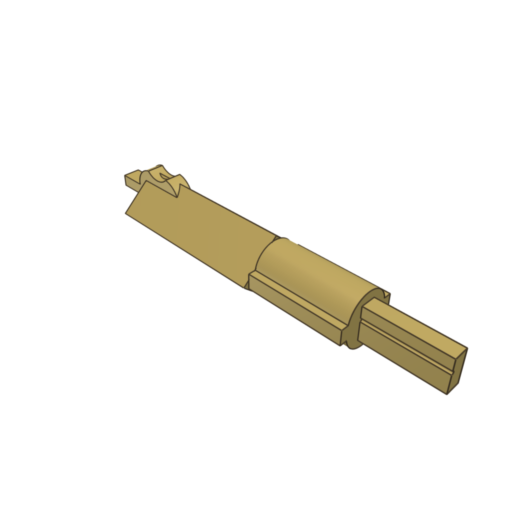} &
\includegraphics[width=0.18\linewidth]{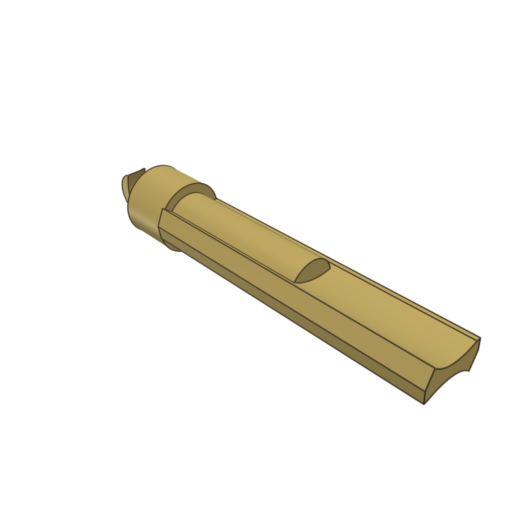} &
\includegraphics[width=0.18\linewidth]{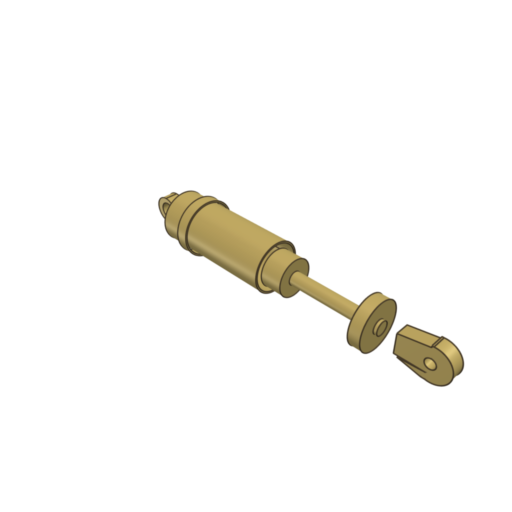} &
\includegraphics[width=0.18\linewidth]{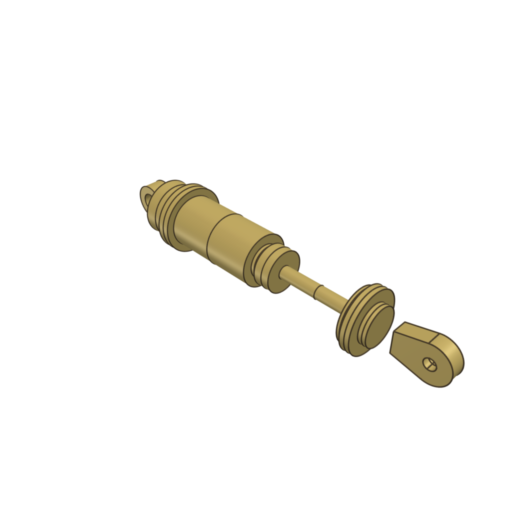} &
\includegraphics[width=0.18\linewidth]{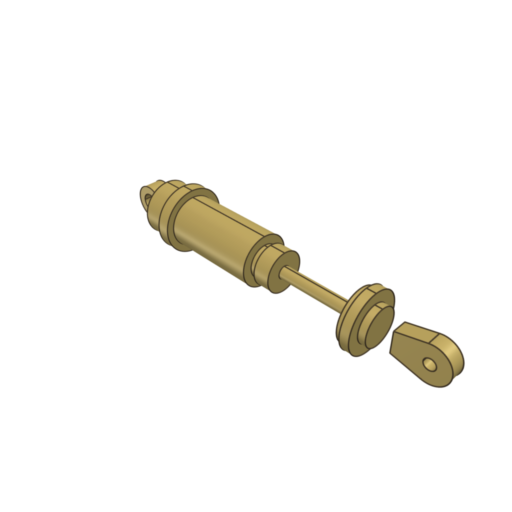}
\end{tabular}
\vspace{6pt}

\begin{lstlisting}[language=Python,basicstyle=\ttfamily\tiny]
import cadquery as cq
import math

eyelet_sketch = (
    cq.Sketch()
    .circle(4.75)
    .polygon([(0, 3), (5.25, 3), (5.25, -3), (0, -3)])
    .circle(2.5, mode='s')
)

eyelet = cq.Workplane("XZ").placeSketch(eyelet_sketch).extrude(2.5, both=True)

cyls = [
    (8.75, 7.5, 7),
    (14.0, 9.0, 3.5),
    (28.75, 7.0, 26),
    (42.75, 4.5, 2),
    (46.0, 5.5, 4.5),
    (58.95, 1.75, 21.4),
    (70.4, 7.0, 1.5),
    (72.4, 8.0, 2.5),
    (74.65, 5.0, 2)
]

main_body = eyelet
for cx_val, r_val, L in cyls:
    cyl = cq.Workplane("YZ").workplane(offset=cx_val).circle(r_val).extrude(L/2.0, both=True)
    main_body = main_body.union(cyl)

cx, cy = 88.9, 0
r_circ = 5.0

px1, py1 = 80.0, 3.0
dx1, dy1 = cx - px1, cy - py1
dist1 = math.hypot(dx1, dy1)
alpha1 = math.atan2(dy1, dx1)
theta1 = math.asin(r_circ / dist1)
angle_t1 = alpha1 + theta1
tx1 = px1 + math.cos(angle_t1) * math.sqrt(dist1**2 - r_circ**2)
ty1 = py1 + math.sin(angle_t1) * math.sqrt(dist1**2 - r_circ**2)

px2, py2 = 80.0, -3.0
dx2, dy2 = cx - px2, cy - py2
dist2 = math.hypot(dx2, dy2)
alpha2 = math.atan2(dy2, dx2)
theta2 = math.asin(r_circ / dist2)
angle_t2 = alpha2 - theta2
tx2 = px2 + math.cos(angle_t2) * math.sqrt(dist2**2 - r_circ**2)
ty2 = py2 + math.sin(angle_t2) * math.sqrt(dist2**2 - r_circ**2)

sk1 = (
    cq.Sketch()
    .polygon([(80.0, 3.0), (tx1, ty1), (cx, cy), (tx2, ty2), (80.0, -3.0)])
    .push([(cx, cy)])
    .circle(r_circ)
    .clean()
    .push([(cx, cy)])
    .circle(1.5, mode='s')
)

end_attach = cq.Workplane("XZ").placeSketch(sk1).extrude(2.0, both=True)

r = cq.Compound.makeCompound([main_body.val(), end_attach.val()])
\end{lstlisting}
\vspace{16pt}

\noindent\textbf{Fusion 360 Sample 4:}\par\vspace{4pt}
\noindent

\setlength{\tabcolsep}{2pt}
\begin{tabular}{ccccc}
\small\textbf{Cadrille} &\small\textbf{CAD-Recode} &\small\textbf{CAD-Reasoner} &\small\textbf{Ours} &\small\textbf{GT}  \\[2pt]
\includegraphics[width=0.18\linewidth]{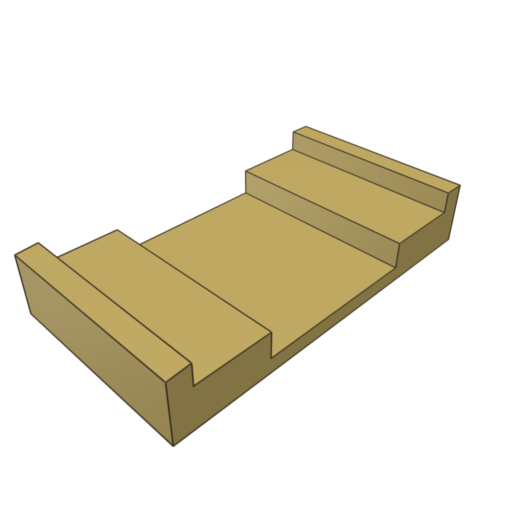} &
\includegraphics[width=0.18\linewidth]{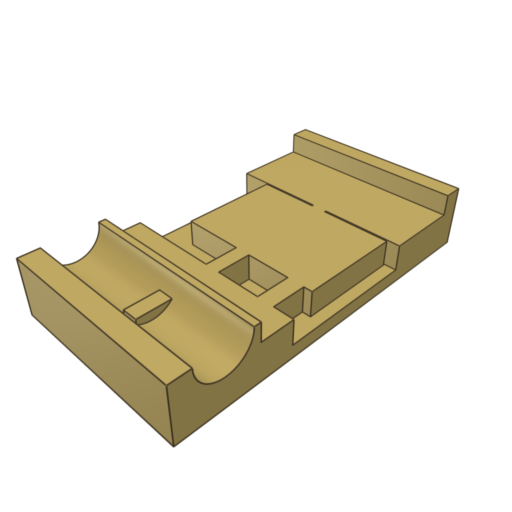} &
\includegraphics[width=0.18\linewidth]{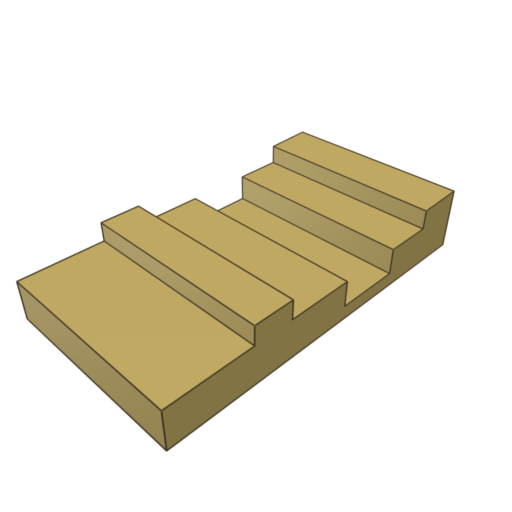} &
\includegraphics[width=0.18\linewidth]{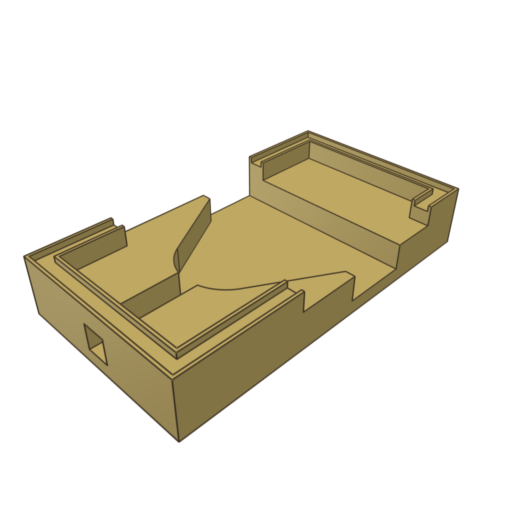} &
\includegraphics[width=0.18\linewidth]{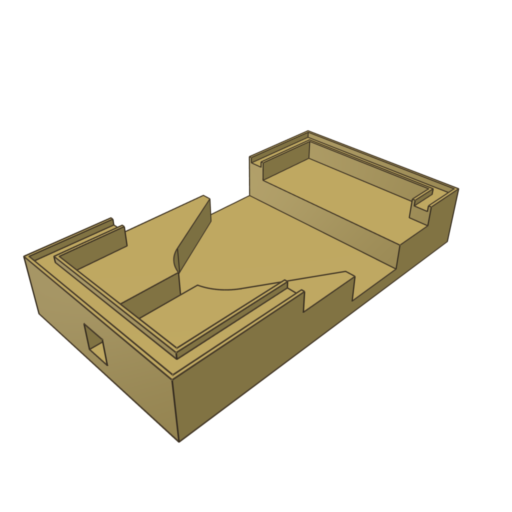}
\end{tabular}
\vspace{6pt}

\begin{lstlisting}[language=Python,basicstyle=\ttfamily\tiny]
import cadquery as cq

r = cq.Workplane("XY").box(94, 172, 30).translate((0, -5, -5))

profile_pts = [
    (6, -81),
    (6, -46.203603),
]

r_prof = cq.Workplane("XY", origin=(0, 0, 10)).moveTo(6, -81).lineTo(6, -46.203603)
r_prof = r_prof.radiusArc((19.918584, -35.5), -23)
r_prof = r_prof.lineTo(42.14657, 3).lineTo(47, 3).lineTo(47, 35).lineTo(-47, 35).lineTo(-47, 3).lineTo(-42.14657, 3)
r_prof = r_prof.lineTo(-19.918584, -35.5)
r_prof = r_prof.radiusArc((-6, -46.203603), -23)
r_prof = r_prof.lineTo(-6, -81).close().extrude(-23)

r = r.cut(r_prof)

# Gap in walls: Right missing from -28.78 to 57.28
r = r.cut(cq.Workplane("XY").box(10, 57.28 - (-28.78), 10).translate((42, (-28.78 + 57.28)/2, 5)))
# Left missing from -49.78 to 35
r = r.cut(cq.Workplane("XY").box(10, 35 - (-49.78), 10).translate((-42, (-49.78 + 35)/2, 5)))

inner_box = cq.Workplane("XY").box(74, 152, 10).translate((0, -5, 5))
r = r.cut(inner_box)

groove_front = cq.Workplane("XY", origin=(0, 0, 10)).moveTo(-38.5, -49.78).lineTo(-45.5, -49.78).lineTo(-45.5, -89.5).lineTo(45.5, -89.5).lineTo(45.5, -28.78).lineTo(38.5, -28.78).lineTo(38.5, -82.5).lineTo(-38.5, -82.5).close().extrude(-3)
r = r.cut(groove_front)

groove_back = cq.Workplane("XY", origin=(0, 0, 10)).moveTo(-38.5, 35).lineTo(-45.5, 35).lineTo(-45.5, 79.5).lineTo(45.5, 79.5).lineTo(45.5, 57.28).lineTo(38.5, 57.28).lineTo(38.5, 72.5).lineTo(-38.5, 72.5).close().extrude(-3)
r = r.cut(groove_back)

# Front tunnel hole translated from XY
r = r.cut(cq.Workplane("XY").box(12, 20, 13).translate((0, -91, -6.5)))
\end{lstlisting}
\vspace{16pt}

\noindent\textbf{Fusion 360 Sample 5:}\par\vspace{4pt}
\noindent

\setlength{\tabcolsep}{2pt}
\begin{tabular}{ccccc}
\small\textbf{Cadrille} &\small\textbf{CAD-Recode} &\small\textbf{CAD-Reasoner} &\small\textbf{Ours} &\small\textbf{GT}  \\[2pt]
\includegraphics[width=0.18\linewidth]{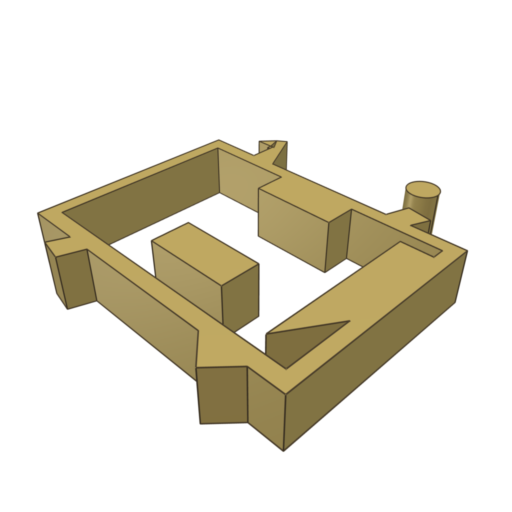} &
\includegraphics[width=0.18\linewidth]{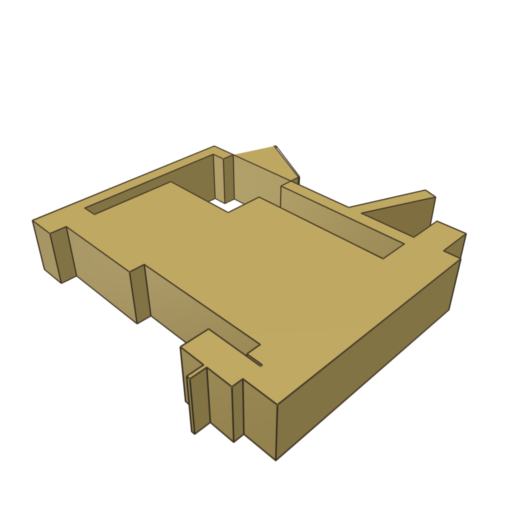} &
\includegraphics[width=0.18\linewidth]{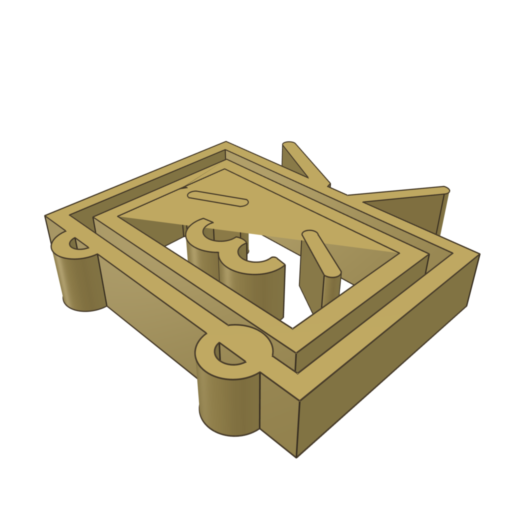} &
\includegraphics[width=0.18\linewidth]{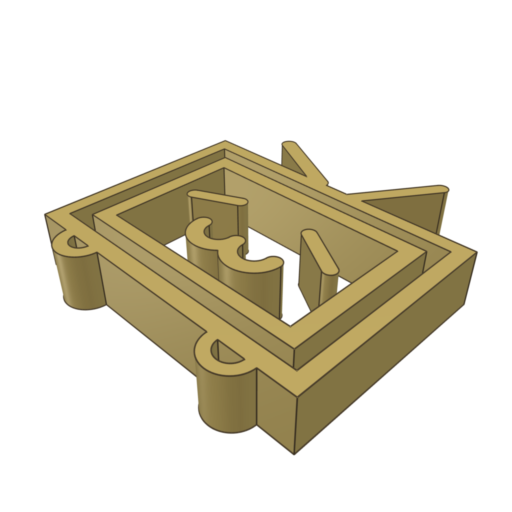} &
\includegraphics[width=0.18\linewidth]{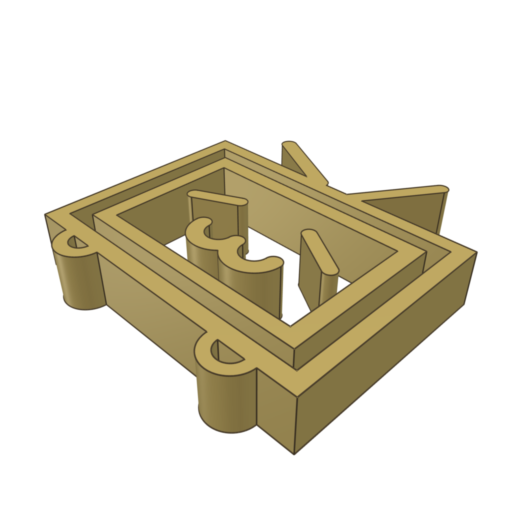}
\end{tabular}
\vspace{6pt}

\begin{lstlisting}[language=Python,basicstyle=\ttfamily\tiny]
import cadquery as cq

outer_tv = (
    cq.Workplane("XY")
    .moveTo(0.539, 1.686)
    .lineTo(2.491, 1.686)
    .threePointArc((3.780, 0.397), (5.069, 1.686))
    .lineTo(12.407, 1.686)
    .threePointArc((13.723, 0.370), (15.038, 1.686))
    .lineTo(16.939, 1.686)
    .lineTo(16.939, 13.573)
    .lineTo(10.606, 13.573)
    .lineTo(13.089, 17.248)
    .threePointArc((12.984, 17.789), (12.444, 17.684))
    .lineTo(9.667, 13.573)
    .lineTo(8.318, 13.573)
    .threePointArc((8.257, 13.795), (8.090, 13.955))
    .lineTo(3.792, 16.258)
    .threePointArc((3.205, 16.081), (3.382, 15.494))
    .lineTo(6.967, 13.573)
    .lineTo(0.539, 13.573)
    .close()
)

outer_tv = (
    outer_tv
    .moveTo(1.336, 2.586)
    .lineTo(16.113, 2.586)
    .lineTo(16.113, 12.770)
    .lineTo(1.336, 12.770)
    .close()
    
    .moveTo(4.365, 1.686)
    .threePointArc((3.780, 1.101), (3.196, 1.686))
    .close()
    
    .moveTo(14.435, 1.686)
    .threePointArc((13.723, 0.974), (13.010, 1.686))
    .close()
    .extrude(3.0)
)

inner_frame = (
    cq.Workplane("XY")
    .moveTo(2.185, 3.310)
    .lineTo(15.339, 3.310)
    .lineTo(15.339, 12.042)
    .lineTo(2.185, 12.042)
    .close()
    .moveTo(3.058, 4.109)
    .lineTo(14.415, 4.109)
    .lineTo(14.415, 11.147)
    .lineTo(3.058, 11.147)
    .close()
    .extrude(3.0)
)

left_eye = (
    cq.Workplane("XY")
    .moveTo(3.957, 8.476)
    .lineTo(6.214, 9.554)
    .threePointArc((6.719, 9.375), (6.540, 8.870))
    .lineTo(4.283, 7.792)
    .threePointArc((3.778, 7.971), (3.957, 8.476))
    .close()
    .extrude(3.0)
)

right_eye = (
    cq.Workplane("XY")
    .moveTo(10.916, 9.775)
    .lineTo(13.388, 8.271)
    .threePointArc((13.515, 7.750), (12.994, 7.623))
    .lineTo(10.522, 9.127)
    .threePointArc((10.395, 9.648), (10.916, 9.775))
    .close()
    .extrude(3.0)
)

mouth = (
    cq.Workplane("XY")
    .moveTo(6.918, 6.652)
    .threePointArc((6.482, 7.084), (6.051, 6.647))
    .threePointArc((7.030, 5.204), (8.737, 5.559))
    .threePointArc((10.517, 5.143), (11.549, 6.650))
    .threePointArc((11.110, 7.089), (10.672, 6.650))
    .threePointArc((9.931, 5.910), (9.190, 6.650))
    .threePointArc((8.752, 7.089), (8.314, 6.650))
    .threePointArc((8.314, 6.619), (8.315, 6.587))
    .threePointArc((7.586, 5.957), (6.918, 6.652))
    .close()
    .extrude(3.0)
)

r = outer_tv.union(inner_frame).union(left_eye).union(right_eye).union(mouth)
\end{lstlisting}
\vspace{16pt}

\noindent\textbf{ABC Sample 1:}\par\vspace{4pt}
\noindent

\setlength{\tabcolsep}{2pt}
\begin{tabular}{ccccc}
\small\textbf{Cadrille} &\small\textbf{CAD-Recode} &\small\textbf{CAD-Reasoner} &\small\textbf{Ours} &\small\textbf{GT}  \\[2pt]
\includegraphics[width=0.18\linewidth]{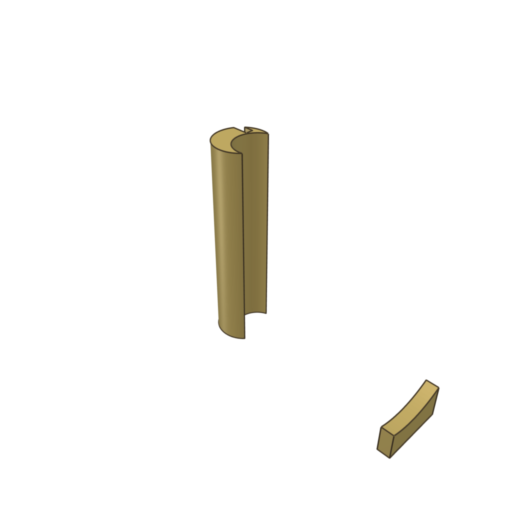} &
\failedbaseline &
\includegraphics[width=0.18\linewidth]{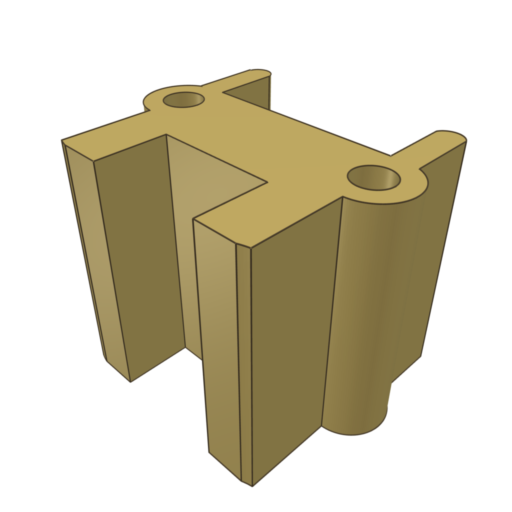} &
\includegraphics[width=0.18\linewidth]{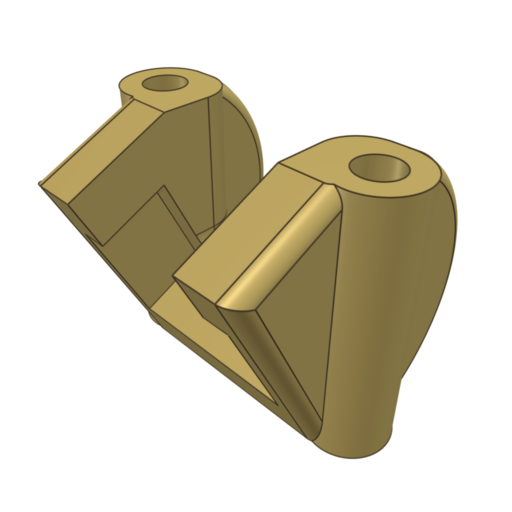} &
\includegraphics[width=0.18\linewidth]{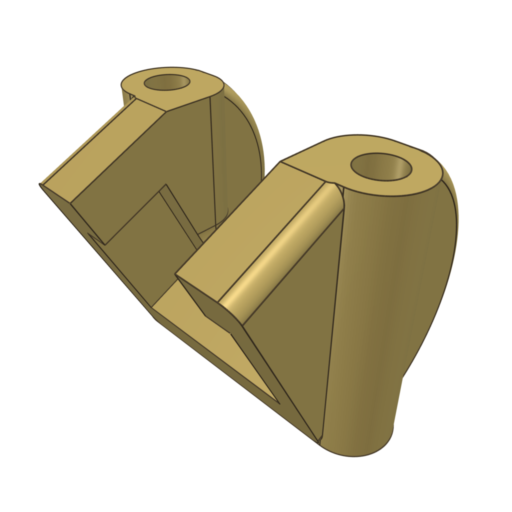}
\end{tabular}
\vspace{6pt}

\begin{lstlisting}[language=Python,basicstyle=\ttfamily\tiny]
import cadquery as cq

class CustomSelector(cq.Selector):
    def __init__(self, filter_func):
        self.filter_func = filter_func
    def filter(self, objectList):
        return [o for o in objectList if self.filter_func(o)]

def is_wedge_side_pre(e):
    bb = e.BoundingBox()
    return abs(bb.xmax - bb.xmin) < 0.1 and abs(abs(bb.xmin) - 16.0) < 0.1 and bb.ymin < -5.4 and (bb.zmax - bb.zmin) > 5.0

def is_u_cut_front(e):
    bb = e.BoundingBox()
    # Edges at front face of the body (which is Y=5.5 since the front ribs haven't been added yet? Wait, the body front face is Y=5.5 before adding ribs? Yes.)
    return abs(bb.ymin - 5.5) < 0.1 and abs(bb.ymax - 5.5) < 0.1 and bb.xmin >= -8.6 and bb.xmax <= 8.6 and bb.zmin < 34.9

def is_rib_curve(e):
    bb = e.BoundingBox()
    return bb.ymax > 10.0 and bb.ymin >= 5.4 and ((bb.xmin >= 13.9 and bb.xmax <= 18.1) or (bb.xmin >= -18.1 and bb.xmax <= -13.9))

# 1. Base Wedge & Pre-Fillet
wedge_profile = (cq.Workplane("YZ")
                 .moveTo(-5.83, 35)
                 .lineTo(-18.96, 28.88)
                 .lineTo(-5.5, 0)
                 .lineTo(5.5, 0)
                 .lineTo(5.5, 35)
                 .close())
wedge = wedge_profile.extrude(16, both=True)

try:
    wedge = wedge.edges(CustomSelector(is_wedge_side_pre)).fillet(2.0)
except Exception as e:
    pass

# 2. Union with Columns
cols = (cq.Workplane("XY")
        .pushPoints([(-15.75, 0), (15.75, 0)])
        .circle(5.5)
        .extrude(35))
body = wedge.union(cols)

# 3. Cuts (Back Pocket, Column Holes, U-cut)
back_pocket_profile = (cq.Workplane("YZ")
                       .moveTo(-15.86, 22.21)
                       .lineTo(-6.79, 26.43)
                       .lineTo(0.39, 11.03) 
                       .lineTo(-8.67, 6.80)
                       .close())
back_pocket = back_pocket_profile.extrude(12, both=True)
body = body.cut(back_pocket)

col_holes = (cq.Workplane("XY")
             .pushPoints([(-15.75, 0), (15.75, 0)])
             .circle(2.75)
             .extrude(35))
body = body.cut(col_holes)

u_cut_profile = (cq.Workplane("XZ")
                 .moveTo(-8.5, 35)
                 .lineTo(-8.5, 17.5)
                 .radiusArc((8.5, 17.5), -8.5)
                 .lineTo(8.5, 35)
                 .close())
u_cut = u_cut_profile.extrude(100, both=True)
body = body.cut(u_cut)

# 4. U-cut Front Fillet
try:
    body = body.edges(CustomSelector(is_u_cut_front)).fillet(5.0)
except Exception as e:
    pass

# 5. Corrected Front Ribs
rib_profile = (cq.Workplane("YZ")
               .moveTo(5.5, 0)
               .radiusArc((5.5, 35), -19.511)
               .close())
rib_base = rib_profile.extrude(4.0)
rib_right = rib_base.translate((14.0, 0, 0))
rib_left = rib_base.translate((-18.0, 0, 0))
body = body.union(rib_right).union(rib_left)

# 6. Rib Fillets
try:
    body = body.edges(CustomSelector(is_rib_curve)).fillet(1.75)
except Exception as e:
    pass

r = body
\end{lstlisting}
\vspace{16pt}

\noindent\textbf{ABC Sample 2:}\par\vspace{4pt}
\noindent

\setlength{\tabcolsep}{2pt}
\begin{tabular}{ccccc}
\small\textbf{Cadrille} &\small\textbf{CAD-Recode} &\small\textbf{CAD-Reasoner} &\small\textbf{Ours} &\small\textbf{GT}  \\[2pt]
\includegraphics[width=0.18\linewidth]{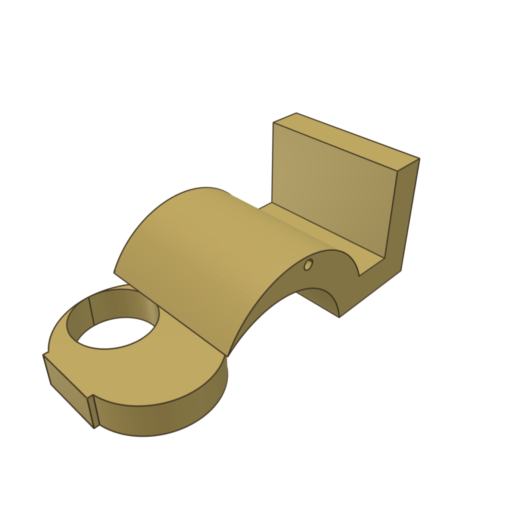} &
\includegraphics[width=0.18\linewidth]{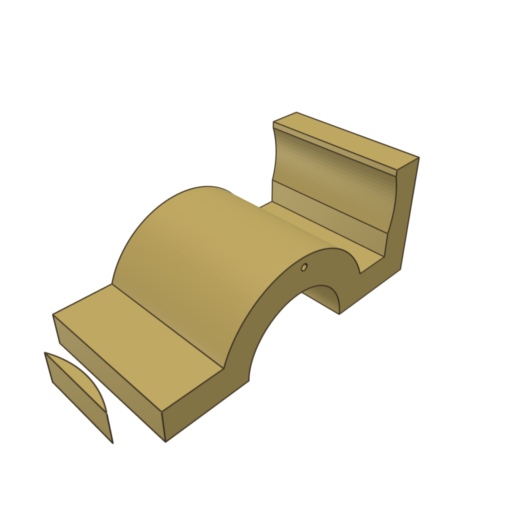} &
\includegraphics[width=0.18\linewidth]{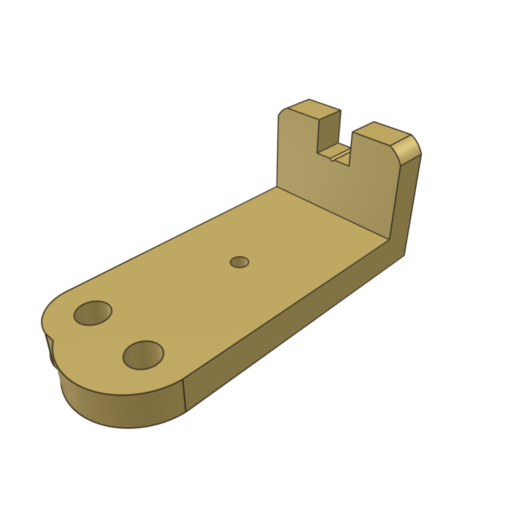} &
\includegraphics[width=0.18\linewidth]{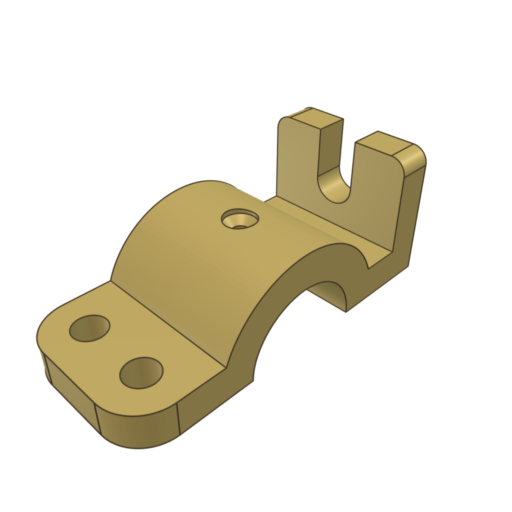} &
\includegraphics[width=0.18\linewidth]{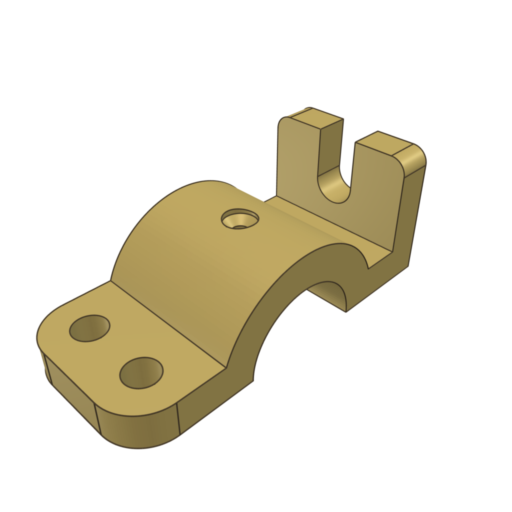}
\end{tabular}
\vspace{6pt}

\begin{lstlisting}[language=Python,basicstyle=\ttfamily\tiny]
import cadquery as cq

# 1. Base Plate
# Y spans from -56 to 51 -> length = 107
base = cq.Workplane("XY").box(48, 107, 11, centered=(True, False, False)).translate((0, -56, 0))

# Round front corners (Y=-56)
base = base.edges(cq.selectors.NearestToPointSelector((24, -56, 5.5))).add(
       base.edges(cq.selectors.NearestToPointSelector((-24, -56, 5.5)))).fillet(13)

# Cut mounting holes concentric with the rounded corners
holes = cq.Workplane("XY").pushPoints([(11, -43), (-11, -43)]).circle(5).extrude(20)
base = base.cut(holes)

# 2. Arch
# Outer radius 30, spans along X-axis
arch = cq.Workplane("YZ").cylinder(48, 30)

# 3. Flange
# Spans Y from 40 to 51, total height Z=41
flange = cq.Workplane("XY").box(48, 11, 41, centered=(True, False, False)).translate((0, 40, 0))

# 4. Combine parts and slice off anything below Z=0
r = base.union(arch).union(flange)
bbox_cut = cq.Workplane("XY").box(100, 200, 50, centered=(True, True, False)).translate((0,0,-50))
r = r.cut(bbox_cut)

# 5. Fillet top flange corners
# Before cutting the U-slot, the top face is a clean rectangle.
r = r.edges(">Z").edges("|Y").fillet(5)

# 6. Tunnel cut (hollows out the arch and the base below it)
tunnel = cq.Workplane("YZ").cylinder(100, 19)
r = r.cut(tunnel)

# 7. U-Slot in flange
slot_prof = cq.Workplane("XZ", origin=(0, 40, 0)).moveTo(-6.5, 50).lineTo(-6.5, 25) \
                              .threePointArc((0, 18.5), (6.5, 25)) \
                              .lineTo(6.5, 50).close().extrude(-20)
r = r.cut(slot_prof)

# 8. Top Hole
# 10mm diameter top recess
top_hole = cq.Workplane("XY", origin=(0,0,30)).circle(5).extrude(-1.57)
# 45-deg conical section
cone = cq.Solid.makeCone(2.5, 5, 2.5).locate(cq.Location(cq.Vector(0,0,25.93)))
top_hole = top_hole.add(cone)
# 5mm diameter through hole
top_hole = top_hole.add(cq.Workplane("XY", origin=(0,0,25.93)).circle(2.5).extrude(-15))

r = r.cut(top_hole)
\end{lstlisting}
\vspace{16pt}

\noindent\textbf{ABC Sample 3:}\par\vspace{4pt}
\noindent

\setlength{\tabcolsep}{2pt}
\begin{tabular}{ccccc}
\small\textbf{Cadrille} &\small\textbf{CAD-Recode} &\small\textbf{CAD-Reasoner} &\small\textbf{Ours} &\small\textbf{GT}  \\[2pt]
\includegraphics[width=0.18\linewidth]{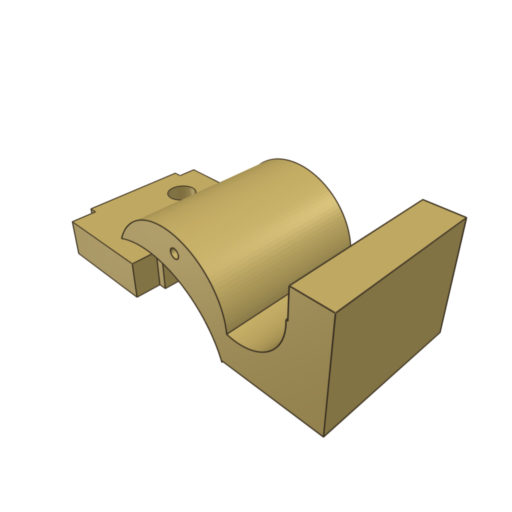} &
\includegraphics[width=0.18\linewidth]{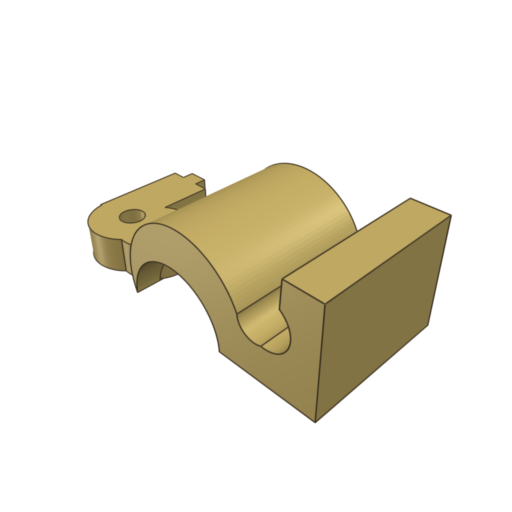} &
\includegraphics[width=0.18\linewidth]{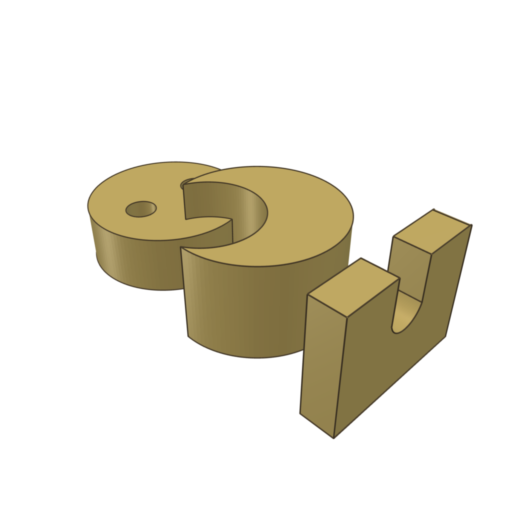} &
\includegraphics[width=0.18\linewidth]{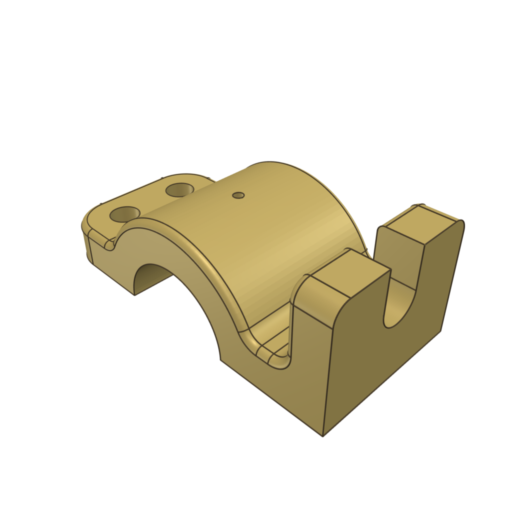} &
\includegraphics[width=0.18\linewidth]{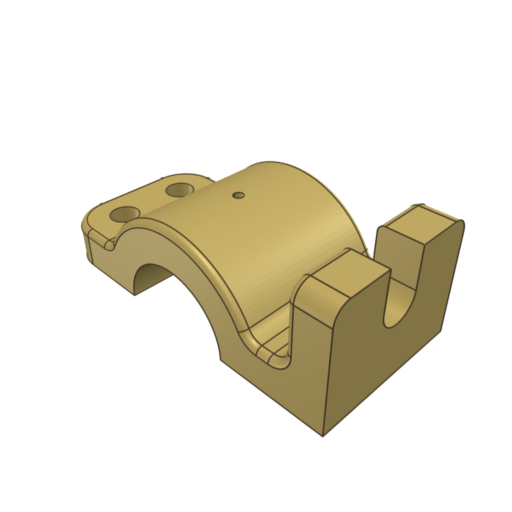}
\end{tabular}
\vspace{6pt}

\begin{lstlisting}[language=Python,basicstyle=\ttfamily\tiny]
import cadquery as cq
import math

x_arc = math.sqrt(31.75**2 - 12.7**2)

profile = (
    cq.Workplane("XZ")
    .moveTo(-53.975, 0)
    .lineTo(-19.05, 0)
    .threePointArc((0, 19.05), (19.05, 0))
    .lineTo(53.975, 0)
    .lineTo(53.975, 38.1)
    .lineTo(41.275, 38.1)
    .lineTo(41.275, 12.7)
    .lineTo(x_arc, 12.7)
    .threePointArc((0, 31.75), (-x_arc, 12.7))
    .lineTo(-53.975, 12.7)
    .close()
)

r = profile.extrude(50.8/2, both=True)

# 1. Left flange rounded corners
r = r.newObject([e for e in r.edges().vals() if e.BoundingBox().xmin < -53.9 and e.BoundingBox().zlen > 10]).fillet(12.7)

# 2. U-slot
u_slot_profile = (
    cq.Workplane("YZ").workplane(offset=41.275)
    .moveTo(-6.5, 40).lineTo(-6.5, 25.0).threePointArc((0, 18.5), (6.5, 25.0)).lineTo(6.5, 40).close()
)
r = r.cut(u_slot_profile.extrude(20))

# 3. 5.08 Fillets
edges_5_08 = []
for e in r.edges().vals():
    bb = e.BoundingBox()
    if abs(bb.zmax - 12.7) < 1e-2 and abs(bb.zmin - 12.7) < 1e-2 and abs(bb.xmax - 41.275) < 1e-2 and bb.xlen < 1e-2:
        edges_5_08.append(e)
    if abs(bb.zmax - 12.7) < 1e-2 and abs(bb.zmin - 12.7) < 1e-2 and abs(bb.xmax - x_arc) < 1e-2 and bb.xlen < 1e-2:
        edges_5_08.append(e)
    if abs(bb.zmax - 12.7) < 1e-2 and abs(bb.zmin - 12.7) < 1e-2 and abs(bb.xmin - (-x_arc)) < 1e-2 and bb.xlen < 1e-2:
        edges_5_08.append(e)
    if abs(bb.zmax - 38.1) < 1e-2 and abs(bb.zmin - 38.1) < 1e-2 and bb.ylen < 1e-2 and (abs(bb.ymax - 25.4) < 1e-2 or abs(bb.ymin - (-25.4)) < 1e-2):
        edges_5_08.append(e)
r = r.newObject(edges_5_08).fillet(5.08)

# 4. 2.032 Fillets
edges_2_032 = []
for e in r.edges().vals():
    bb = e.BoundingBox()
    if abs(bb.zmax - 38.1) < 1e-2 and abs(bb.zmin - 38.1) < 1e-2 and bb.xlen < 1e-2 and abs(bb.xmax - 41.275) < 1e-2:
        edges_2_032.append(e)
        continue
    if abs(bb.zmax - 12.7) < 1e-2 and abs(bb.zmin - 12.7) < 1e-2 and abs(bb.xmin - (-53.975)) < 1e-2 and bb.xlen < 1e-2:
        edges_2_032.append(e)
        continue
    if (abs(bb.ymax - 25.4) < 1e-2 or abs(bb.ymin - (-25.4)) < 1e-2) and bb.zmin >= 12.6 and bb.xmax < 41.28:
        edges_2_032.append(e)
        continue
    if abs(bb.zmax - 12.7) < 1e-2 and abs(bb.zmin - 12.7) < 1e-2 and bb.xmax <= -41.275 + 1e-2 and bb.xmin >= -53.975 - 1e-2:
        if bb.ylen > 10 and bb.xlen > 10:
            edges_2_032.append(e)
            continue
r = r.newObject(edges_2_032).fillet(2.032)

# 5. Holes (no extra holes!)
r = r.cut(cq.Workplane("XY", origin=(0,0,12.7)).pushPoints([(-41.275, 11.3), (-41.275, -11.3)]).circle(4.7625).extrude(-20))
r = r.cut(cq.Workplane("XY").workplane(offset=35.0).pushPoints([(0, 0)]).circle(1.5875).extrude(-20.0))
\end{lstlisting}
\vspace{16pt}

\noindent\textbf{ABC Sample 4:}\par\vspace{4pt}
\noindent

\setlength{\tabcolsep}{2pt}
\begin{tabular}{ccccc}
\small\textbf{Cadrille} &\small\textbf{CAD-Recode} &\small\textbf{CAD-Reasoner} &\small\textbf{Ours} &\small\textbf{GT}  \\[2pt]
\includegraphics[width=0.18\linewidth]{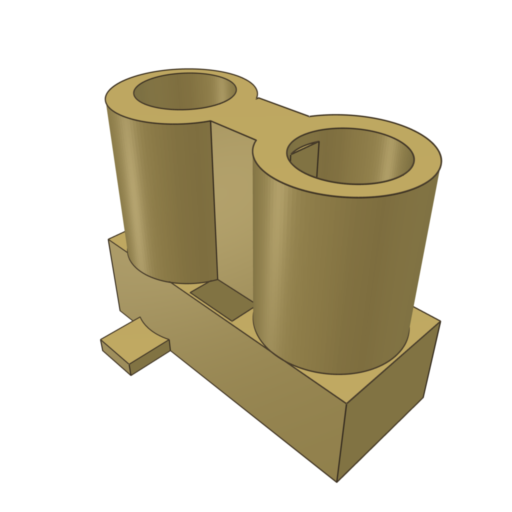} &
\includegraphics[width=0.18\linewidth]{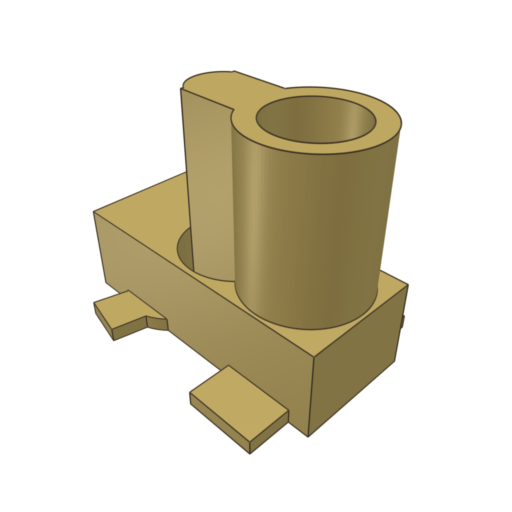} &
\includegraphics[width=0.18\linewidth]{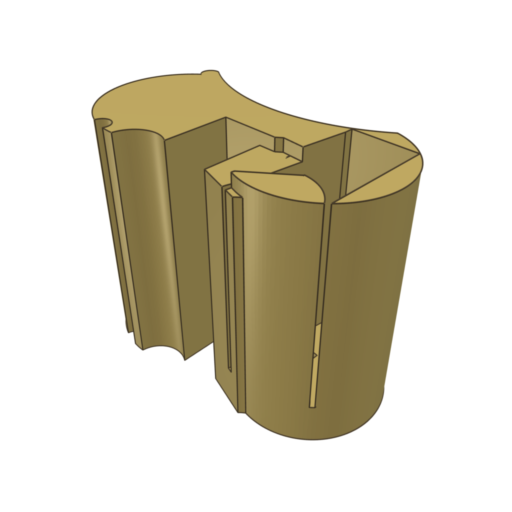} &
\includegraphics[width=0.18\linewidth]{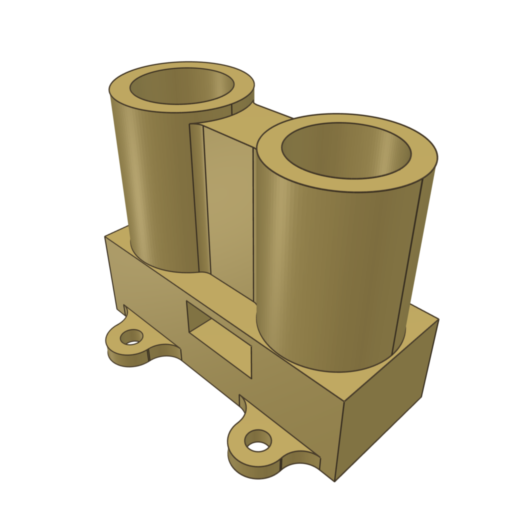} &
\includegraphics[width=0.18\linewidth]{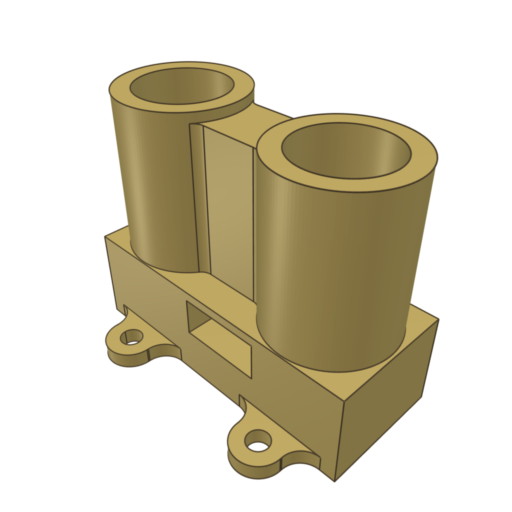}
\end{tabular}
\vspace{6pt}

\begin{lstlisting}[language=Python,basicstyle=\ttfamily\tiny]
import cadquery as cq

class TabEdgeSelector(cq.Selector):
    def filter(self, objectList):
        res = []
        for o in objectList:
            if o.ShapeType() == 'Edge':
                if abs(o.Length() - 2.5) < 1e-2:
                    cy = o.Center().y
                    if abs(cy - 10.88) < 1e-2 or abs(cy - 30.88) < 1e-2:
                        res.append(o)
        return res

class WebEdgeSelector(cq.Selector):
    def filter(self, objectList):
        res = []
        for o in objectList:
            if o.ShapeType() == 'Edge':
                if abs(o.Length() - 23.0) < 1e-2:
                    res.append(o)
        return res

# Base Block
base_block = cq.Workplane("XY").box(48.0, 20.0, 15.0).translate((-50.65, 20.88, 7.5))

# Tabs
tab_pts = [(-64.65, 7.13), (-36.65, 7.13), (-64.65, 34.63), (-36.65, 34.63)]
tabs_sketch = (cq.Sketch()
               .push(tab_pts)
               .circle(4.0)
               .push([(-64.65, 20.88), (-36.65, 20.88)])
               .rect(8.0, 27.5)
               .clean()
              )
tabs_body = cq.Workplane("XY").placeSketch(tabs_sketch).extrude(2.5)

base_with_tabs = base_block.union(tabs_body)
base_with_tabs = base_with_tabs.edges(TabEdgeSelector()).fillet(3.5)

tab_holes = (cq.Workplane("XY", origin=(0,0,0))
             .pushPoints(tab_pts)
             .circle(1.75)
             .extrude(5.0)
            )
base_with_tabs = base_with_tabs.cut(tab_holes)

# Pocket cutout
# Original depth 10.0, starting from Y=10.88 to 20.88.
# To ensure clean cut at the front face (Y=10.88), we extend depth to 11.0, Y from 9.88 to 20.88 (center 15.38).
pocket = cq.Workplane("XY").box(13.0, 11.0, 6.0).translate((-48.15, 15.38, 10.5))
base_with_tabs = base_with_tabs.cut(pocket)

# Upper Bosses
bosses = (cq.Workplane("XY", origin=(0,0,15.0))
          .center(-50.90, 20.88)
          .pushPoints([(-14.0, 0), (14.0, 0)])
          .circle(9.75)
          .extrude(24.5)
         )

# Connecting Web
web = (cq.Workplane("XY", origin=(0,0,15.0))
       .center(-50.90, 20.88)
       .rect(28.0, 9.5)
       .extrude(23.0)
      )

upper_part = bosses.union(web)

# Fillet the web to boss internal corners.
upper_part = upper_part.edges(WebEdgeSelector()).fillet(2.0)

# Boss holes (blind down to Z=15.0)
# Extrude up to 25.0 to ensure a clean cut through the top face (at height 24.5)
boss_holes = (cq.Workplane("XY", origin=(0,0,15.0))
              .center(-50.90, 20.88)
              .pushPoints([(-14.0, 0), (14.0, 0)])
              .circle(7.0)
              .extrude(25.0)
             )
upper_part = upper_part.cut(boss_holes)

# Combine all
r = base_with_tabs.union(upper_part)
\end{lstlisting}
\vspace{16pt}

\noindent\textbf{ABC Sample 5:}\par\vspace{4pt}
\noindent

\setlength{\tabcolsep}{2pt}
\begin{tabular}{ccccc}
\small\textbf{Cadrille} &\small\textbf{CAD-Recode} &\small\textbf{CAD-Reasoner} &\small\textbf{Ours} &\small\textbf{GT}  \\[2pt]
\includegraphics[width=0.18\linewidth]{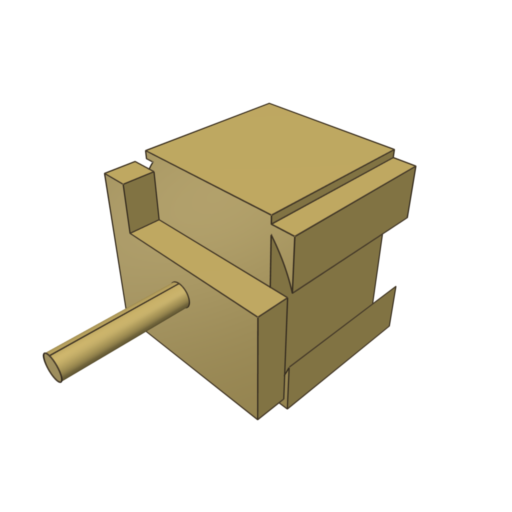} &
\includegraphics[width=0.18\linewidth]{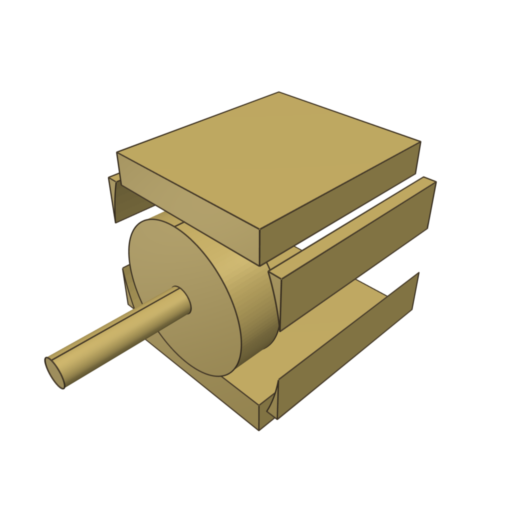} &
\includegraphics[width=0.18\linewidth]{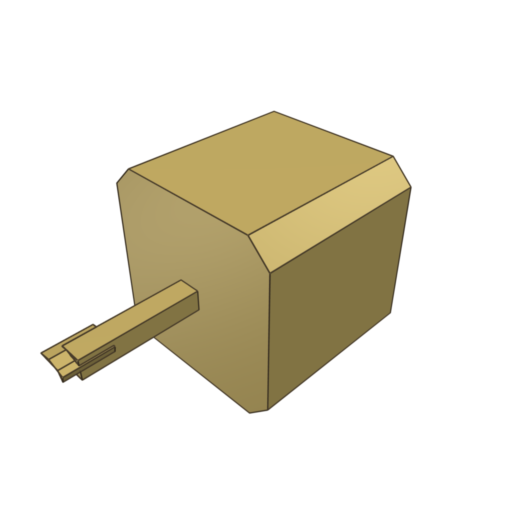} &
\includegraphics[width=0.18\linewidth]{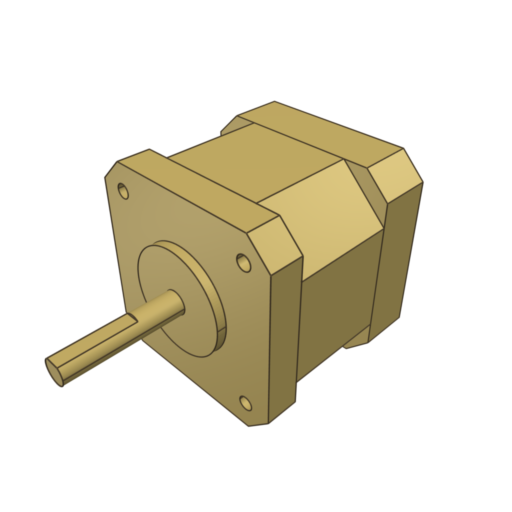} &
\includegraphics[width=0.18\linewidth]{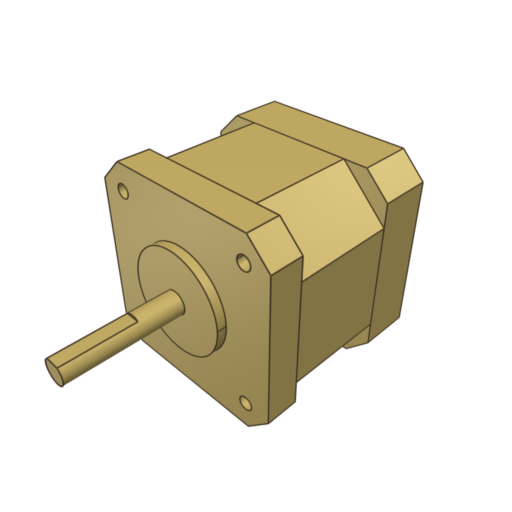}
\end{tabular}
\vspace{6pt}

\begin{lstlisting}[language=Python,basicstyle=\ttfamily\tiny]
import cadquery as cq

# Base plane normal to Y
wp = cq.Workplane("XZ")

# Stator Stack
stator = (
    wp.workplane(offset=0.0)
    .center(-18.450, 13.432)
    .rect(42.3, 42.3)
    .extrude(-21.8)
    .edges("|Y")
    .chamfer(10.0)
)

# Rear Endbell
rear = (
    wp.workplane(offset=-21.8)
    .center(-18.450, 13.432)
    .rect(42.3, 42.3)
    .extrude(-11.0)
    .edges("|Y")
    .chamfer(5.0)
)
rear = (
    rear.faces(">Y")
    .workplane()
    .rect(31.0, 31.0, forConstruction=True)
    .vertices()
    .hole(diameter=3.0, depth=4.5)
)

# Front Endbell
front = (
    wp.workplane(offset=7.0)
    .center(-18.450, 13.432)
    .rect(42.3, 42.3)
    .extrude(-7.0)
    .edges("|Y")
    .chamfer(5.0)
)
front = (
    front.faces("<Y")
    .workplane()
    .rect(31.0, 31.0, forConstruction=True)
    .vertices()
    .hole(diameter=3.0, depth=4.5)
)
front = (
    front.faces("<Y")
    .workplane()
    .circle(11.0)
    .extrude(2.0)
)

# Motor Shaft
shaft = (
    wp.workplane(offset=33.0)
    .center(-18.450, 13.432)
    .circle(2.5)
    .extrude(-24.0)
)
cut_box = (
    cq.Workplane("XZ")
    .workplane(offset=25.5)
    .center(-18.450, 17.932)
    .box(10.0, 5.0, 15.0)
)
shaft = shaft.cut(cut_box)

res = [front.val(), stator.val(), rear.val(), shaft.val()]
r = cq.Compound.makeCompound(res)
\end{lstlisting}
\vspace{16pt}

\end{document}